\pdfoutput=1

\documentclass[10pt,a4paper,logo]{paper}

\usepackage[all]{hypcap}

\usepackage[authoryear, round]{natbib}

\usepackage{nicefrac}       %
\usepackage{multirow}
\usepackage{cleveref}
\usepackage{dsfont}
\usepackage{makecell}
\usepackage{subcaption}
\usepackage{bbm}
\usepackage{wrapfig}
\usepackage{mathtools,xparse}
\usepackage{array}
\usepackage{scalerel}
\usepackage{tablefootnote}
\usepackage{tocloft}
\usepackage{adjustbox}
\usepackage{setspace}
\usepackage[most,skins,theorems]{tcolorbox}

\newtcolorbox{promptbox}{
  colback=gray!5,
  colframe=gray!70,
  boxrule=0.8pt,
  arc=2mm,
  left=10pt,
  right=10pt,
  top=10pt,
  bottom=10pt,
  width=\linewidth,
  fontupper=\ttfamily\footnotesize,
  enhanced,
}

\newboolean{showsection}
\setboolean{showsection}{true}
\makeatletter
\@namedef{ver@everyshi.sty}{}
\makeatother

\definecolor{custom_green}{rgb}{0.0, 0.5, 0.0}
\definecolor{custom_red}{rgb}{1.0, 0.01, 0.24}
\definecolor{custom_blue}{HTML}{C9DAF7}
\definecolor{custom_purple}{HTML}{D9D1E9}
\definecolor{title_blue}{HTML}{204899}
\definecolor{cite_blue}{HTML}{044dc1}
\definecolor{cite_purple}{HTML}{7406a7}

\hypersetup{
    pdftitle = {Functional Martingale Coherence and Amortized Uncertainty for Frozen Forecasters},
    pdfauthor = {Deukhwan Cho and Juho Lee},
    colorlinks = true,
    citecolor = {cite_blue},
    linkcolor = {cite_purple},
    urlcolor = {cite_purple},
}

\usepackage{amsmath,amsfonts,bm}

\def\eqref#1{equation~\ref{#1}}

\def\1{\bm{1}}

\DeclareMathAlphabet{\mathsfit}{\encodingdefault}{\sfdefault}{m}{sl}
\SetMathAlphabet{\mathsfit}{bold}{\encodingdefault}{\sfdefault}{bx}{n}

\def\gB{{\mathcal{B}}}
\def\gC{{\mathcal{C}}}

\def\gK{{\mathcal{K}}}

\def\gN{{\mathcal{N}}}

\def\gQ{{\mathcal{Q}}}

\def\gZ{{\mathcal{Z}}}

\def\sS{{\mathbb{S}}}

\newcommand{\E}{\mathbb{E}}

\newcommand{\KL}{D_{\mathrm{KL}}}
\newcommand{\Var}{\mathrm{Var}}

\newcommand{\Cov}{\mathrm{Cov}}

\DeclareMathOperator*{\argmin}{arg\,min}

\def\[#1\]{\begin{equation}
\begin{aligned}#1
\end{aligned}
\end{equation}}

\definecolor{myellow}{RGB}{194, 125, 47}
\definecolor{mgreen}{RGB}{48, 160, 111}

\definecolor{mteal}{RGB}{221, 254, 242}
\definecolor{bgteal}{RGB}{236, 245, 245}
\definecolor{mpurple}{RGB}{120, 111, 177}
\definecolor{citationcolor}{RGB}{80, 90, 180}

\usepackage{url}
\usepackage{comment}

\usepackage{amsmath,amssymb,amsthm,mathtools}
\usepackage{enumitem}
\usepackage{xcolor}
\usepackage{placeins}
\usepackage{booktabs}
\usepackage{wrapfig}
\usepackage{subcaption}

\newtheorem{theorem}{Theorem}[section]
\newtheorem{lemma}{Lemma}[section]
\newtheorem{proposition}{Proposition}[section]
\newtheorem{corollary}{Corollary}[section]

\theoremstyle{definition}
\newtheorem{definition}{Definition}[section]

\theoremstyle{remark}

\newcommand{\cF}{\mathcal{F}}

\newcommand{\given}{\,\vert\,}
\newcommand{\dd}{\,\mathrm{d}}

\newcommand{\wZ}{\widetilde{Z}}
\newcommand{\wz}{\tilde{z}}

\newcommand{\fc}{\mathsf{F}}

\makeatletter
\def\mathcolor#1#{\@mathcolor{#1}}
\def\@mathcolor#1#2#3{%
  \protect\leavevmode
  \begingroup
    \color#1{#2}#3%
  \endgroup
}
\makeatother

\Crefname{assumption}{Assumption}{Assumptions}

\usepackage{crossreftools}
\makeatletter
\renewcommand\footnoterule{%
  \kern 15\p@
  \hrule \@width 2in \kern 2.6\p@
  \vspace{4pt}
}
\makeatother

\title{Functional Martingale Coherence and \\Amortized Uncertainty for Frozen Forecasters}

\reportnumber{}

\author[1]{Deukhwan Cho}
\author[1,\footnotesize{$\dagger$}]{Juho Lee}

\affil[1]{KAIST}

\correspondingauthor{Correspondence to: \{macro\_boomin, juholee\}@kaist.ac.kr.}

\begin{abstract}
Predictive resampling quantifies uncertainty over a quantity of interest by recursively imputing future observations from a forecaster, thereby inducing a distribution over that quantity.
However, a generic pretrained forecaster can systematically shift the quantity under its own imputations, conflating stochastic future variation with self-induced drift.
We develop a coherence repair that preserves the forecaster's responses to augmented contexts and instead reweights the imputation law.
At each context, we measure how each candidate imputation changes the quantity of interest and use these changes to reweight the imputation law.
The same construction extends to controlling the local covariance of one-step changes.
Local covariance, however, does not determine the uncertainty over an entire continuation.
Directly estimating this quantity requires repeated future rollouts, while the current local covariance alone is insufficient to determine it.
We therefore introduce \emph{Amortized Covariance Estimation} (ACE), which predicts the finite-horizon covariance correction from current response information.
At inference, ACE requires only current candidate responses and repair, avoiding future sequential rollouts while keeping the forecaster fixed.
Across TabPFN and LLM forecasters, coherence repair substantially reduces self-induced drift, while ACE improves prediction of future variation beyond local covariance.
Repair also preserves predictive accuracy while improving uncertainty quality, and ACE-based uncertainty estimates are comparable to explicit predictive resampling with about four rollouts at roughly 300--500 times lower inference cost per query, making repeated uncertainty quantification with frozen forecasters practical.
\end{abstract}

\begin{document}

\maketitle

\section{Introduction}
\label{sec:introduction}

Many pretrained models, including Prior-data Fitted Networks (PFNs)~\citep{muller2022transformers}, TabPFNs~\citep{hollmann2023tabpfn}, and autoregressive language models (LMs), map an observed context to a distribution over possible next outcomes.
We refer to such a fixed model as a \emph{forecaster}, and to its distribution over possible next outcomes as a \emph{predictive distribution}.
Given such a predictive distribution, a natural way to quantify uncertainty over a quantity of interest is \emph{predictive resampling}~\citep{fong2023martingale,fortini2025exchangeability}.
Starting from the observed context, predictive resampling repeatedly samples an imputation, appends it to the current context, and queries the forecaster again.
Repeating this procedure generates many continuation paths, and collecting the corresponding values provides an empirical approximation to the distribution induced over the quantity of interest.
Under suitable coherence and convergence conditions, the limiting distribution is called a \emph{martingale posterior distribution}~\citep{fong2023martingale}.

Predictive resampling is particularly attractive for pretrained forecasters because it requires only their predictions at augmented contexts, without an explicit likelihood--prior specification.
For example, PFNs can condition on synthetic input-label pairs~\citep{muller2022transformers,hollmann2023tabpfn,hollmann2025accurate}, while autoregressive LMs can condition on generated tokens or reasoning blocks.
However, the uncertainty induced by predictive resampling depends on how the forecaster responds to its own imputations.
Each imputation changes the context and can therefore change the quantity of interest itself.
Ideally, these changes should reflect variation across plausible continuations, but generic pretrained forecasters can induce systematic drift in the quantity of interest instead~\citep{kim2026from}.
As a result, the uncertainty induced by predictive resampling may conflate stochastic variation across future continuations with systematic self-induced drift.

Recent work has sought to diagnose and address these issues through several complementary approaches.
TabMGP directly applies predictive resampling to TabPFN to obtain uncertainty over loss-defined parameters~\citep{ng2026tabmgp}, whereas \citet{nagler2026uncertainty} initialize predictive resampling from a PFN predictive distribution while replacing subsequent PFN updates with a separately designed coherent predictive recursion.
For Bayes-filtered transformers, \citet{fortini2026uncertainty} infer uncertainty about the limiting predictive distribution from the sequence of predictive updates, without explicitly representing a posterior.
For LMs, predictive drift under self-generated continuations has been directly diagnosed~\citep{falck2024is}, while it is also reported that this drift is reducible via a special prompting strategy~\citep{kim2026from}.

We study how to make predictive resampling from a pretrained forecaster coherent for a chosen quantity of interest, without retraining the model or altering its responses. At each context, we quantify the effect of each candidate imputation by the change it induces in the quantity of interest. Rather than modifying these responses, we \emph{repair} the imputation law itself, reweighting the candidate probabilities so that the expected change vanishes while remaining as close as possible to the original law. We characterize when such an exact repair is feasible and, when it is not, develop an approximate repair scheme with a bounded drift guarantee. This residual drift also bounds the Wasserstein distance between the finite-horizon distribution of the quantity of interest and the corresponding distribution with this drift removed. The same framework further extends to controlling the local covariance of the one-step changes induced by the next imputation.

Controlling local covariance, however, does not determine uncertainty over an entire continuation.
We therefore characterize the finite-horizon covariance accumulated across future imputations, which coincides with the endpoint covariance when exact mean repair is applied at every step and continues to represent the accumulated centered variation under approximate repair.
Importantly, this future spread is not determined by the current local covariance alone, since identical current responses can evolve differently after subsequent imputations.
This motivates \emph{Amortized Covariance Estimation} (ACE), which learns to predict the finite-horizon correction from current response information.
Predictive resampling supplies finite-horizon training targets, while inference requires only current candidate responses and repair, without future sequential rollouts or updates to the forecaster.

We evaluate both components on frozen TabPFN classifiers and reasoning large language models (LLMs), in the same order: drift reduction, predictive quality, future-uncertainty estimation, and practical cost.
Repair reduces self-induced drift in both settings, and for reasoning LLMs it preserves final-answer accuracy while improving answer negative log-likelihood and calibration.
On synthetic TabPFN tasks with known ground truth, repair improves uncertainty quality when resampling under the original law would increase the initial bias, whereas the original continuation is preferable when it corrects that bias.
ACE predicts its centered-variation target more accurately than the current local covariance, and its endpoint extension yields uncertainty estimates comparable to explicit predictive resampling with about four rollouts at roughly 300--500 times lower inference cost per query.
When exact repair is infeasible, adaptive candidate expansion further reduces residual drift and its distributional effect, at roughly twice the candidate generation cost.

Our contributions can be summarized as follows: (i) We first develop a coherence repair for frozen forecasters that reweights the imputation law while preserving the forecaster's responses, with exact and approximate variants, distributional bounds under residual drift, and an extension to local covariance control (\Cref{sec:repair}).
(ii) We characterize finite-horizon uncertainty beyond the current local covariance and introduce ACE to predict the resulting future covariance correction without sequential future rollouts (\Cref{sec:uncertainty}).
(iii) We evaluate the framework on frozen TabPFN and LLM forecasters, demonstrating substantial reductions in self-induced drift and improved prediction of future variation, identifying when repair improves uncertainty quality, and quantifying the quality--cost benefits of amortization (\Cref{sec:tabpfn,sec:llm}).

\section{Martingale Posterior and Functional Coherence}
\label{sec:setup}

\subsection{Predictive resampling and martingale posterior distributions}
\label{sec:mp-background}

Let $(\gZ,\mathcal B(\gZ))$ be a standard Borel observation space.
Let $(\wZ_i)_{i\ge1}$ be a $\gZ$-valued stochastic process with data-generating law $\mathbb P_{\rm data}$.
Fix $n\in\mathbb N$ and let $\wZ_{1:n}=\wz_{1:n}$ denote the observed context, where $\wz_{1:n}\coloneqq(\wz_1,\ldots,\wz_n)$.
Separately, let $(P_k)_{k\ge1}$ be probability kernels $P_k:\gZ^k\times\gB(\gZ)\to[0,1]$, where $P_k(\cdot\given z_{1:k})$ denotes the supplied one-step predictive distribution after a context of length $k$.
These predictive kernels need not coincide with the conditional distributions induced by $\mathbb P_{\rm data}$.

Conditioning on the observed context $\wz_{1:n}$, predictive resampling~\citep{fong2023martingale} recursively generates a continuation according to
\begin{equation}
Z_1\sim P_n(\cdot\given\wz_{1:n}),
\qquad
Z_2\sim P_{n+1}(\cdot\given\wz_{1:n},Z_1),
\qquad
\dots .
\label{eq:predictive-resampling}
\end{equation}
By the Ionescu--Tulcea theorem~\citep{ionescu-tulcea1949}, these kernels define a unique conditional law $\mathbb P^P_{\wz_{1:n}}$ over the continuation $Z_{1:\infty}$.
Throughout, we denote $D_t := (\wz_{1:n}, Z_{1:t})$ and $\cF_t \coloneqq \sigma(D_t)$ for $t \geq 0$ with $D_0=\wz_{1:n}$.
Thus $\mathbb P_{\rm data}$ describes the source of the observed context, whereas $\mathbb P^P_{\wz_{1:n}}$ governs its predictive continuation.

For an imputation horizon $t\ge0$, let $\smash{F_t\coloneqq\frac{1}{n+t}(\sum_{i=1}^n\delta_{\wz_i}+\sum_{s=1}^t\delta_{Z_s})}$ denote the random empirical distribution.
Let $\theta:\mathcal P(\gZ)\to\mathbb R^d$ be a measurable target functional, where $\mathcal P(\gZ)$ denotes a space of probability measures on $(\gZ,\gB(\gZ))$.
If, under suitable coherence and regularity conditions, $F_t\to P_\infty$ and $\theta(F_t)\to\theta(P_\infty)$ almost surely, define $\theta_\infty\coloneqq\theta(P_\infty)$.
For any measurable set $A\subseteq\mathbb R^d$, the induced law
\begin{equation}
\Pi_\infty^\theta(A\given\wz_{1:n})
\coloneqq
\mathbb P^P_{\wz_{1:n}}\!\left(\theta_\infty\in A\right)
\label{eq:martingale-posterior}
\end{equation}
is the \emph{martingale posterior distribution} for $\theta$~\citep{fong2023martingale}.
Thus $\Pi_\infty^\theta(\cdot\given\wz_{1:n})$ is the pushforward of the predictive-resampling law on $Z_{1:\infty}$ through the limiting target $\theta_\infty$.

For the martingale posterior construction, \citet{fong2023martingale} impose \emph{predictive coherence}, for which the conditionally identically distributed (c.i.d.) condition provides a sufficient condition~\citep{berti2004limit}.
Under the c.i.d.\ condition, for every $A\in\gB(\gZ)$, the predictive probabilities form a martingale with respect to $(\cF_t)_{t\ge0}$:
\begin{equation}
\E\left[
P_{n+t+1}(
Z_{t+2} \in A
\given D_{t+1})
\given
\mathcal{F}_t
\right]
=
P_{n+t}(Z_{t+1}\in A \given D_t),
\qquad
t\ge0.
\label{eq:martingale_condition}
\end{equation}
Intuitively, although the predictive distribution changes as future observations are imputed, these changes have no systematic conditional drift.
Thus, for each $A\in\gB(\gZ)$, the bounded martingale $P_{n+t}(A\given D_t)$ converges almost surely by the martingale convergence theorem~\citep{doob1953}.
Under suitable c.i.d.\ regularity conditions, these limits define a random probability measure $P_\infty$, and the completed empirical distributions $F_t$ converge to the same limit, yielding the martingale-posterior construction above~\citep{berti2004limit,fong2023martingale}.
For Bayesian posterior predictive kernels and the corresponding target, this recovers the conventional Bayesian posterior~\citep{fong2023martingale}.

All expectations in the remainder of this subsection are under $\mathbb P^P_{\wz_{1:n}}$.
For integrable $\theta_\infty$, define the posterior-mean process $m_t\coloneqq\E[\theta_\infty\mid\cF_t]$.
By the tower property, $(m_t)_{t\ge0}$ is a martingale: $\E[m_{t+1}\mid\cF_t]=m_t$.
A finite-context target that coincides with $m_t$ therefore inherits this martingale property.
However, predictive coherence does not imply that every finite-context target is a martingale.
In particular, a nonlinear plug-in target computed from the current predictive distribution or context need not coincide with the posterior-mean process $m_t$.
We therefore impose the martingale condition directly on the chosen finite-context target by adjusting the imputation law.

\subsection{Frozen forecasters and target readouts}
\label{sec:readouts}

We assume access to a fixed pretrained predictive model $\fc$, which we call a \emph{frozen forecaster}, or simply a forecaster. Examples include PFNs and LLMs implemented with transformers~\citep{vaswani2017attention}.
When the forecaster predicts the next observation, it induces the predictive kernels
\begin{equation}
P_{n+t}(A\given D_t)
=
\fc(D_t)(A),
\qquad
A\in\gB(\gZ).
\label{eq:forecaster-full}
\end{equation}

We also allow the forecaster to predict only part of the next observation.
For example, in supervised learning, let $\gZ=\mathcal X\times\mathcal Y$ and write an observation as $z=(x,y)$, where $x$ is a covariate and $y$ its response.
Given a query $x^\star\in\mathcal X$, the forecaster may return the conditional predictive distribution
$\fc(D_t,x^\star)\in\mathcal P(\mathcal Y)$, from which $Y^\star\sim\fc(D_t,x^\star)$.
PFNs typically operate in this conditional form: they predict the response conditional on a query, but do not themselves generate the query.
To define a joint continuation, write $Z_{t+1}=(X_{t+1},Y_{t+1})$ and let $G_t(\cdot\given D_t)$ be a prescribed imputation law for the next covariate.
Then
\[
X_{t+1}\sim G_t(\cdot\given D_t),
\qquad
Y_{t+1}\mid X_{t+1}=x,D_t\sim\fc(D_t,x),
\]
\begin{equation}
P_{n+t}(A\times B\given D_t)
=
\int_A
\fc(D_t,x)(B)\,
G_t(\dd x\given D_t),
\label{eq:conditional-joint-kernel}
\end{equation}
for measurable $A\subseteq\mathcal X$ and $B\subseteq\mathcal Y$.
The covariate law $G_t$ may, for example, be the empirical distribution over available covariates, a Bayesian-bootstrap distribution, or any predefined design law over the covariate space~\citep{rubin1981bayesian,fong2023martingale,ng2026tabmgp}.

For an LLM, the continuation variable $Z_t$ may represent a single token or a larger token sequence generated autoregressively from the current context $D_t$.
The frozen forecaster $\fc(D_t)$ may induce a distribution over the entire sequence through its token-level conditionals, so the continuation unit may be a sentence, reasoning step, or other structured block rather than a single token.
This allows the same framework to operate at different granularities without changing the underlying model.

\citet{fong2023martingale} primarily consider target functionals defined from the predictive distribution $P_{n+t}$ or the empirical distribution $F_t$.
We use a slightly broader interface that maps the current context directly to a target quantity of interest, which we call a \emph{readout}.
Formally, for a fixed evaluation rule, let $\theta_t\coloneqq\Theta(D_t)\in\mathbb R^d$, where $\Theta$ is measurable and any auxiliary quantities defining the target are held fixed throughout the continuation.
For example, for a classification PFN and a fixed query $x^\star$, a readout may be the predictive class-probability vector $\Theta(D_t)=\fc(D_t,x^\star)$ or a scalar component corresponding to a fixed class.
The completed-data target $\theta(F_t)$ is the special case $\Theta(D_t)=\theta(F_t)$.
Readouts may also include loss-defined parameters such as $\Theta(D_t)=\arg\min_\beta\int\ell(z,\beta)\,\dd F_t(z)$, assuming a uniquely specified minimizer.
Thus, the readout specifies the finite-context target whose coherence we study, rather than a parameter of the pretrained forecaster.

\subsection{Exact responses and functional coherence}
\label{sec:response}

From here onward, let $q_t$ denote the ``base'' imputation law induced by the forecaster,
$q_t=P_{n+t}(\cdot\given D_t)$, and let $Q_t$ denote an arbitrary imputation law for $Z_{t+1}$, not necessarily equal to $q_t$, with $Z_{t+1}\mid\cF_t\sim Q_t$.
For $z\in\gZ$, write $D_t\oplus z$ for the context obtained by appending $z$ to $D_t$.

For a chosen integrable readout $\theta_t=\Theta(D_t)$, we say that the process $(\theta_t)_{t\geq0}$ is \emph{functionally coherent} if
$\E_{Q_t}[\theta_{t+1}\given\cF_t]=\theta_t$
for all $t\geq0$, so that $(\theta_t)_{t\geq0}$ is a martingale with respect to $(\cF_t)_{t\geq0}$.
Unlike predictive coherence in \cref{eq:martingale_condition}, which directly imposes a condition on the predictive law, functional coherence is defined for a specific readout $\Theta$.
This perspective relates to parametric martingale posteriors~\citep{walker2022,holmes2023}, which directly construct a martingale sequence. %

We now characterize a condition on the imputation law $Q_t$ that ensures functional coherence.
To this end, we first define the \emph{in-context influence}, which quantifies the change in the readout induced by appending a candidate observation $z$ to the current context $D_t$.

\begin{definition}[In-context influence]
\label{def:in-context-influence}
For $t\geq0$ and a candidate imputation $z\in\gZ$ for $Z_{t+1}$, define the \emph{in-context influence} as
$\psi_t(z)=(n+t+1)\{\Theta(D_t\oplus z)-\Theta(D_t)\}$.
\end{definition}

Thus, the in-context influence is simply a scaled one-step change in the readout.
The following identity makes its connection to functional coherence explicit.

\begin{lemma}[Response identity and coherence]
\label{lem:response}
For the readout process $(\theta_t)_{t\geq0}$,
\begin{equation}
\theta_{t+1}-\theta_t
=
\frac{\psi_t(Z_{t+1})}{n+t+1},
\qquad
\E_{Q_t}[\theta_{t+1}-\theta_t\given\cF_t]
=
\frac{\E_{Q_t}[\psi_t(Z_{t+1})\given\cF_t]}{n+t+1}.
\end{equation}
In particular, $(\theta_t)_{t\geq0}$ is functionally coherent if and only if
$\E_{Q_t}[\psi_t(Z_{t+1})\given\cF_t]=0$
for every $t\geq0$.
\end{lemma}

See Appendix~\ref{app:proof-response} for the proof.
Hence functional coherence is exactly a zero-mean condition on the in-context influence, without requiring differentiability of $\Theta$ or a one-step response approximation.

\section{Repairing Forecasters for Coherence}
\label{sec:repair}

\subsection{KL-Minimal Moment Repair}
\label{sec:moment-control}

\paragraph{Mean repair.}
\Cref{lem:response} shows that functional coherence at a given context can be enforced by choosing an imputation law $Q_t$ such that $\E_{Q_t}[\psi_t]=0$.
In general, the base imputation law $q_t$ need not satisfy this condition.
We therefore seek a repaired imputation law that removes the conditional drift while deviating as little as possible from $q_t$.
Specifically, we consider
\begin{equation}
Q_t^\star
=
\argmin_{Q\ll q_t}\KL[Q\Vert q_t]
\qquad
\text{subject to}
\qquad
\E_Q[\psi_t]=0.
\label{eq:mean-repair}
\end{equation}
Here, we restrict ourselves to the case where $q_t$ has finite support, i.e., $\operatorname{supp}(q_t)=\{w_1,\ldots,w_K\}$.
This setting naturally covers the finite candidate imputation laws used with the frozen forecasters of primary interest to us, including PFNs and LLMs.
For imputation laws with more general support, an analogous repair can be considered under additional regularity conditions. See Appendix~\ref{app:general-support}.

Under the finite-support assumption, the repair problem above becomes a finite-dimensional information projection onto the set of distributions satisfying the coherence constraint~\citep{csiszar1975divergence}. The feasibility of \cref{eq:mean-repair} is determined by the geometry of the candidate responses $\{\psi_t(w_k)\}_{k=1}^K$.

\begin{theorem}[KL-minimal functional coherence repair]
\label{thm:mean-repair}
Let $\gC_t := \mathrm{conv}\{\psi_t(w_k)\}_{k=1}^K$ be the set of mean responses attainable by imputation laws supported on $\mathrm{supp}(q_t)$. The repair problem \cref{eq:mean-repair} has a solution $Q_t^\star$ if and only if $0 \in \gC_t$. When it exists, $Q_t^\star$ is unique. Furthermore, if $0 \in \mathrm{ri}(\gC_t)$, then $Q_t^\star$ assigns positive probability to every $w_k \in \mathrm{supp}(q_t)$ and admits the exponentially tilted form
\[\label{eq:mean-exp-tilt}
    Q_t^\star(w_k) = q_t(w_k)\exp\{\langle \eta_t,\psi_t(w_k)\rangle-\Lambda_t(\eta_t)\},
    \quad\text{where}\quad
    \Lambda_t(\eta)
    :=
    \log \sum_{k=1}^K q_t(w_k)e^{\langle \eta,\psi_t(w_k)\rangle},
    \nonumber
\]
where $\eta_t \in \mathrm{span}\{\psi_t(w_k)-\psi_t(w_l)\}_{k,l=1}^K$ is the unique solution to $\nabla \Lambda_t(\eta_t)=0$.
Conversely, a finite full-support exponential tilt satisfying $\E_Q[\psi_t]=0$ exists only if $0 \in \mathrm{ri}(\gC_t)$.
\end{theorem}

See Appendix~\ref{app:proof-mean-repair} for the proof.
We say that $q_t$ is \emph{mean repairable} if $0 \in \mathrm{ri}(\gC_t)$, and call a sequence $(q_t)_{t=0}^{H-1}$ mean repairable if each $q_t$ is mean repairable.
When $q_t$ is mean repairable and $Q_t^\star$ is its mean repair, $Q_t^\star$ eliminates the one-step conditional drift while retaining full support on $\mathrm{supp}(q_t)$.

\paragraph{Mean-covariance repair.}
Mean repair removes conditional drift but does not control the covariance of the resulting response, which can grow rapidly along the continuation.
We therefore extend the repair problem in \cref{eq:mean-repair} with an additional constraint on the step-wise local covariance. Specifically, let $\Gamma_t^\star \in \sS_+^d$ be an $\cF_t$-measurable target covariance.
Then we consider
\begin{equation}
Q_t^\star=
\argmin_{Q\ll q_t}\KL[Q\Vert q_t]
\quad\text{subject to}\quad
\E_Q[\psi_t]=0,\quad
\E_Q[\psi_t\psi_t^\top]=\Gamma_t^\star.
\label{eq:mean-cov-repair}
\end{equation}
The same information-projection argument naturally extends to the augmented moment statistic
$\Psi_t(z)\coloneqq(\psi_t(z),\psi_t(z)\psi_t(z)^\top)$,
yielding the following analogue of \Cref{thm:mean-repair}.

\begin{theorem}[KL-minimal mean-covariance repair]
\label{thm:mean-cov-repair}
Let $\gC'_t \coloneqq \operatorname{conv}\{\Psi_t(w_k)\}_{k=1}^K$ be the augmented moment set. The repair problem \cref{eq:mean-cov-repair} has a solution $Q_t^\star$ if and only if $(0, \Gamma_t^\star) \in \gC'_t$. When it exists, $Q_t^\star$ is unique. If $(0, \Gamma_t^\star) \in \operatorname{ri}(\gC'_t)$, $Q_t^\star$ assigns positive probability to every $w_k \in \mathrm{supp}(q_t)$ and admits the exponentially tilted form
\[\label{eq:mean-cov-exp-tilt}
&Q_t^\star(w_k) = q_t(w_k) \exp \left\{
\langle \lambda_t, \psi_t(w_k) \rangle + \langle B_t, \psi_t(w_k)\psi_t(w_k)^\top \rangle
- \Lambda_t'(\lambda_t, B_t)
\right\} \\
&\text{ where } \Lambda_t'(\lambda, B) \coloneqq \log \sum_{k=1}^K q_t(w_k)
\exp \left\{
\langle \lambda, \psi_t(w_k) \rangle + \langle B, \psi_t(w_k)\psi_t(w_k)^\top \rangle
\right\}.
\]
The natural parameter $(\lambda_t, B_t) \in \mathrm{span}\{ \Psi_t(w_k) - \Psi_t(w_l) \}_{k,l=1}^K$ is the unique solution of
\[
\nabla_\lambda \Lambda_t'(\lambda_t, B_t) = 0, \quad \nabla_B\Lambda_t'(\lambda_t, B_t) = \Gamma_t^\star.
\]
Under $Z_{t+1}\given \cF_t \sim Q_t^\star$, $\mathrm{Cov}(\theta_{t+1}-\theta_t\given \cF_t) = \Gamma_t^\star/(n+t+1)^2$. Conversely, a finite full-support exponential tilt satisfying \cref{eq:mean-cov-repair} exists only if $(0, \Gamma_t^\star) \in \mathrm{ri}(\gC_t')$.
\end{theorem}

See Appendix~\ref{app:proof-mean-cov} for the proof.
We say that $q_t$ is \emph{mean-covariance repairable} if $(0,\Gamma_t^\star)\in\operatorname{ri}(\gC_t')$, and a sequence $(q_t)_{t=0}^{H-1}$ is mean-covariance repairable if each $q_t$ is mean-covariance repairable.

The target covariance can be chosen in several ways.
We use $\Gamma_t^\star=\mathrm{Cov}_{q_t}(\psi_t)$ as the default to preserve the response scale of the base imputation law.
This target can be computed directly from the current responses under $q_t$ before repair.
If zero mean is feasible but this reference covariance is not jointly attainable, we project it onto the attainable covariance set. If the resulting target lies on or near the boundary of the augmented moment set and a finite full-support tilt is required, we apply the interior adjustment described in Appendix~\ref{app:projection}.
For PFN-like forecasters, the repair can preserve the prescribed covariate marginal $G_t(\cdot\given D_t)$ while reweighting only the conditional response law.
We call this \emph{conditional repair}. See Appendix~\ref{app:fixed-design} for the formulation.

\subsection{Approximate Repair}
\label{sec:approximate-repair}

Exact moment constraints can be infeasible or attainable only on the boundary.
When the zero-mean constraint itself is infeasible, no imputation law $Q\ll q_t$ can eliminate the conditional drift completely.
We therefore relax the moment condition in \cref{eq:mean-repair} to control the trade-off between drift and deviation from the base imputation law.
Specifically, for $\alpha>0$, define
\begin{equation}
Q_{t,\alpha} = \argmin_{Q\ll q_t}\left\{
\frac{1}{2}\left\Vert\E_Q[\psi_t]\right\Vert^2
+ \alpha\KL[Q\Vert q_t]
\right\}.
\label{eq:approximate-repair}
\end{equation}
The first term penalizes the drift, while the KL term regularizes the repaired law toward the base imputation law.
Thus, larger $\alpha$ favors staying closer to $q_t$, whereas smaller $\alpha$ favors reducing the drift.
For mean-covariance repair, we additionally penalize the second-moment residual,
\begin{equation}
Q_{t,\alpha,\beta}
=
\argmin_{Q\ll q_t}
\left\{
\frac{1}{2}\left\Vert\E_Q[\psi_t]\right\Vert^2
+
\frac{\beta}{2}
\left\Vert
\E_Q[\psi_t\psi_t^\top]-\Gamma_t^\star
\right\Vert_{\mathrm F}^2
+
\alpha\KL[Q\Vert q_t]
\right\}.
\label{eq:approximate-mean-cov-repair}
\end{equation}
Here, $\beta>0$ weights the second-moment residual.
For conditional repair, the same objectives are minimized over laws of the form $Q_t(u_a,y)=g_{t,a}R_t(y\given u_a)$, with covariate masses $g_{t,a}=G_t(u_a\given D_t)$ and response law $R_t$, so that the covariate marginal $G_t$ remains unchanged.
The following proposition quantifies the drift under approximate mean repair and shows that the relaxed solution approaches the best achievable repair as $\alpha\downarrow 0$.

\begin{proposition}
\label{prop:approximate-repair}
Define $d_t\coloneqq\min_{Q\ll q_t}\Vert\E_Q[\psi_t]\Vert$, where under conditional repair the minimization is restricted to laws preserving $G_t$.
Let $Q_t^\dagger$ denote the KL-minimizing law among all laws attaining the minimum residual $d_t$.
Then $Q_{t,\alpha}$ is unique and satisfies
\begin{equation}
d_t^2
\le
\Vert
\E_{Q_{t,\alpha}}[\psi_t]
\Vert^2
\le
d_t^2
+
2\alpha\KL[Q_t^\dagger\Vert q_t].
\label{eq:approximate-residual-bound}
\end{equation}
Moreover, $Q_{t,\alpha}\to Q_t^\dagger$ as $\alpha\downarrow 0$.
\end{proposition}
See Appendix~\ref{app:proof-approximate} for the proof and Appendix~\ref{app:regularization} for the mean-covariance and conditional extensions.
For any selected law $Q_t$, define its achieved moments by $b_t=\E_{Q_t}[\psi_t]$ and $\Gamma_t=\Cov_{Q_t}(\psi_t)=\E_{Q_t}[\psi_t\psi_t^\top]-b_tb_t^\top$.
The following proposition relates the step-wise drifts to the total drift accumulated over the imputations.

\begin{proposition}
\label{prop:residual-accumulation}
Suppose $\theta_t\to\theta_\infty^Q$ in $L^1$ and $\sum_{t=0}^\infty\frac{\E[\|b_{t}\|\mid\cF_0]}{n+t+1}<\infty$.
Then,
\begin{equation}
\E[\theta_\infty^Q-\theta_0\given\cF_0]
=
\sum_{t=0}^\infty
\frac{\E[b_{t}\given\cF_0]}{n+t+1},
\qquad
\left\|
\E[\theta_\infty^Q-\theta_0\given\cF_0]
\right\|
\le
\sum_{t=0}^\infty
\frac{\E[\|b_{t}\|\given\cF_0]}{n+t+1}.
\label{eq:accumulated-residual-bound}
\end{equation}
\end{proposition}
See Appendix~\ref{app:proof-drift} for the proof.
Under approximate repair, the step-wise drifts accumulate along the continuation, weighted by $ (n+t+1)^{-1}$.
The same accumulation also bounds how far approximate repair can move the finite-horizon distribution of the readout.

\begin{corollary}
\label{cor:drift-wasserstein}
Let $A_{n,H}\coloneqq\sum_{t=0}^{H-1}b_t/(n+t+1)$ denote the accumulated drift over the first $H$ imputations, and let $\Pi_H\coloneqq\mathcal L(\theta_H\given\cF_0)$ and $\widetilde\Pi_H\coloneqq\mathcal L(\theta_H-A_{n,H}\given\cF_0)$.
Suppose that $\theta_H$ and $A_{n,H}$ have finite conditional second moments.
Then, for the $p$-Wasserstein distance $W_p$,
\begin{equation}
W_2(\Pi_H,\widetilde\Pi_H)
\le
\bigl\{\E[\|A_{n,H}\|^2\given\cF_0]\bigr\}^{1/2},
\qquad
W_1(\Pi_H,\widetilde\Pi_H)
\le
\sum_{t=0}^{H-1}
\frac{\E[\|b_{t}\|\given\cF_0]}{n+t+1}.
\label{eq:drift-wasserstein}
\end{equation}
\end{corollary}
See Appendix~\ref{app:distributional} for the proof.
The drift-compensated readout $\theta_H-A_{n,H}$ is a martingale in $H$ with conditional mean $\theta_0$.
Hence, even when exact repair is infeasible, the finite-horizon distribution remains close to that of this martingale whenever the accumulated drift is small.
In particular, call a step a \emph{fallback step} if exact mean repair is infeasible there, so that the selected law retains a nonzero drift.
If exact mean repair is applied at every other step, each fallback step contributes at most $\varepsilon$ to $\|A_{n,H}\|$, and $N_{\mathrm{fb},H}$ counts the fallback steps among the first $H$, then $W_1(\Pi_H,\widetilde\Pi_H)\le\varepsilon\,\E[N_{\mathrm{fb},H}\given\cF_0]$, with an analogous bound for $W_2$ (\Cref{cor:fallback-count}).
Reducing the number of fallback steps therefore tightens the bound directly, which we examine through adaptive candidate expansion in \Cref{sec:llm-adaptive}.

\section{Gaussian Limits and Finite-Horizon Uncertainty}
\label{sec:uncertainty}

\subsection{Finite-Horizon Covariance and Gaussian Limits}

Let $H \geq 1$ be a finite horizon length.
Define the finite-horizon centered covariance and horizon scaling factor
\begin{equation}
S_{n,H}\coloneqq
\sum_{t=0}^{H-1} \frac{\E[\Gamma_{t}\mid\cF_0]}{(n+t+1)^2},
\qquad
r_{n,H}^2 \coloneqq
\sum_{t=0}^{H-1} (n+t+1)^{-2}.
\label{eq:future-spread}
\end{equation}
Thus, $S_{n,H}$ accumulates the achieved conditional covariances along the continuation.

\begin{proposition}[Finite-horizon covariance identity]
\label{prop:finite-horizon}
Assume that $\theta_0$ and $(\psi_t(Z_{t+1}))_{t=0}^{H-1}$ are square integrable and exact mean repair is applied for $t=0,\ldots,H-1$.
Then $\E[\theta_H\mid\cF_0]=\theta_0$ and $\Cov(\theta_H\mid\cF_0)=S_{n,H}$.
\end{proposition}
See Appendix~\ref{app:proof-finite} for the proof.
Under approximate repair, $S_{n,H}$ still aggregates the centered conditional covariances, but need not coincide with the endpoint covariance $\Cov(\theta_H\mid\cF_0)$.
The endpoint covariance additionally contains contributions from the accumulated residual drift and its cross-covariance with the centered component.
\Cref{prop:app-residual-covariance} describes the decomposition.

If exact mean repair is applied at every step and the process $(\theta_t)_{t\ge0}$ is $L^2$-bounded, then $\theta_t\to\theta_\infty^Q$ almost surely and in $L^2$ for some random limit satisfying $\E[\theta_\infty^Q\mid\cF_t]=\theta_t$.
The conditional law of $\theta_\infty^Q$ therefore admits a readout-level martingale posterior interpretation under the selected continuation.
Moreover, $\Cov(\theta_\infty^Q\mid\cF_0)=S_{n,H}+\E\!\left[\Cov(\theta_\infty^Q\mid\cF_H)\mid\cF_0\right]$.
Thus, $S_{n,H}$ is the contribution of the first $H$ updates to the covariance of $\theta_\infty^Q$.
See \Cref{prop:app-terminal-covariance} for the full decomposition.
More generally, write $\theta_H=\theta_0+M_{n,H}+A_{n,H}$ with the accumulated drift $A_{n,H}$ of \Cref{cor:drift-wasserstein} and the centered martingale component $M_{n,H}$. If both converge conditionally in $L^2$ to $M_{n,\infty}$ and $A_{n,\infty}$, the readout distribution approaches $\mathcal L(\theta_0+M_{n,\infty}+A_{n,\infty}\mid\cF_0)$, with finite-horizon Wasserstein error bounded by the remaining drift and centered-variation tails (Appendix~\ref{app:distributional}).

We also study how the readout process $(\theta_t)_{t \geq 0}$ behaves as the observed context size $n$ grows. Gaussian limits for related martingale posterior and predictive processes have been studied in prior works~\citep{fong2026asymptotics,fortini2026uncertainty}.
The following result shows that, under suitable regularity conditions, the normalized fluctuation of the limit $\theta_\infty^Q$ around $\theta_0$ is asymptotically Gaussian.
\begin{theorem}
\label{thm:martingale-clt}
Consider a sequence of observed contexts with $n\to\infty$, and define $r_n^2\coloneqq\sum_{t=0}^\infty (n+t+1)^{-2}$.
Suppose that, for each $n$, exact mean repair is applied at every step, $\theta_t\to\theta_\infty^Q$ in $L^2$, and for a deterministic positive-semidefinite matrix $\Omega_\infty$,
\begin{equation}
r_n^{-2} \sum_{t=0}^\infty \frac{\Gamma_t}{(n+t+1)^2}
\xrightarrow{p}
\Omega_\infty.
\label{eq:asymptotic-quadratic-variation}
\end{equation}
If the corresponding martingale difference array satisfies the conditional Lindeberg condition, then
\begin{equation}
r_n^{-1}
\bigl(
\theta_\infty^Q-\theta_0
\bigr)
\xrightarrow{d}
\mathcal N(0,\Omega_\infty).
\label{eq:martingale-clt}
\end{equation}
\end{theorem}
See Appendix~\ref{app:proof-gaussian} for the proof and the precise Lindeberg argument.

\subsection{From current to future covariance}
\label{sec:localization}

\Cref{thm:martingale-clt} is encouraging: for sufficiently large context size $n$, the uncertainty of the limiting readout can be characterized through its Gaussian limit.
Turning this asymptotic result into a practical uncertainty estimate, however, requires addressing two bottlenecks.

First, predictive resampling can only be carried out to a finite horizon $H$, so the practical endpoint is $\theta_H$ rather than the limiting readout $\theta_\infty^Q$.
We therefore consider a scalar-valued readout and a deterministic horizon $H_n$ that grows with $n$.
Under suitable martingale CLT conditions,
\[
S_{n,H_n}^{-1/2}(\theta_{H_n}-\theta_0)
\xrightarrow{d}
\gN(0,1),
\]
so $S_{n,H_n}$ provides the asymptotic variance scale for the finite-horizon readout $\theta_{H_n}$ by capturing the accumulated covariance of future martingale increments. See \Cref{prop:app-finite-clt} for precise conditions.

Second, evaluating $S_{n,H_n}$ requires the step-wise covariances $(\Gamma_t)_{t=0}^{H_n-1}$ along the continuation, and hence requires future rollouts.
At the initial context, only $\Gamma_0$ is immediately available.
We therefore use $r_{n,H_n}^2\Gamma_0$ as a plug-in approximation.
For $\Gamma_0>0$, write the discrepancy from the true finite-horizon variance in terms of the correction factor
\begin{equation}
\kappa_{n,H_n}
\coloneqq
\frac{S_{n,H_n}}{r_{n,H_n}^2\Gamma_0}
=
\sum_{t=0}^{H_n-1}
\frac{\E[\Gamma_t\given\cF_0]}
{r_{n,H_n}^2\Gamma_0(n+t+1)^2}.
\label{eq:kappa}
\end{equation}
The value $\kappa_{n,H_n}=1$ means that the weighted average future covariance agrees with the plug-in approximation, while values above or below one quantify the corresponding underestimation or overestimation. Our goal is therefore to estimate $\kappa_{n,H_n}$ directly from information available at the initial context.
In the following sections, we demonstrate that future covariance estimation can be amortized by learning a neural predictor of $\kappa_{n,H_n}$ from rollouts of a pretrained forecaster.
We refer to this strategy as \emph{Amortized Covariance Estimation} (ACE).

Let $\widehat{\kappa}_{n,H_n}$ denote the ACE prediction of the correction factor.
Under the finite-horizon CLT conditions, if
$\smash{\widehat{\kappa}_{n,H_n}/\kappa_{n,H_n}\xrightarrow{p}1}$,
Slutsky's theorem justifies the plug-in Gaussian approximation
\begin{equation}
\theta_{H_n}
\approx
\gN\left(
\theta_0,\,
\widehat{\kappa}_{n,H_n} r_{n,H_n}^2 \Gamma_0
\right),
\end{equation}
without explicit predictive-resampling rollouts at inference time.
See Appendix~\ref{app:finite-clt} for details.

Our primary ACE analysis targets $S_{n,H}$ as it is the finite-horizon variation singled out by the martingale formulation and equals the endpoint covariance under exact repair.
For downstream distributional prediction under approximate repair, the endpoint mean and variance can additionally depend on accumulated residual drift.
In \Cref{sec:tabpfn}, we study a practical extension that amortizes the endpoint mean and variance to construct a Gaussian approximation to the readout distribution.

\section{Experiments with TabPFN Classifiers}
\label{sec:tabpfn}

We instantiate our framework with frozen TabPFN classifiers~\citep{hollmann2023tabpfn,hollmann2025accurate}.
\Cref{sec:tabpfn,sec:llm} address the same four questions in the same order:
(1) whether coherence repair reduces self-induced drift,
(2) how repair affects predictive and inferential quality,
(3) whether ACE predicts future centered variation beyond the current local covariance, and
(4) what benefits and costs arise in practice.
Questions (1) and (2) evaluate coherence repair, question (3) evaluates ACE, and question (4) examines practical applicability.

\subsection{Coherence Repair and Drift Reduction}
\label{sec:tabpfn-drift}

We evaluate coherence repair under the same loss-defined functional considered in TabMGP~\citep{ng2026tabmgp}.
For the completed empirical distribution $F_t$, we use $\theta_t=\argmin_{\vartheta}\E_{F_t}[\ell(Z,\vartheta)]$, with logistic loss for binary classification.
The base imputation law $q_t$ generates the continuation, whereas the logistic fit defines only the readout $\theta_t$.
We use the same empirical covariate law $G_t$ as TabMGP and compare the continuation under $q_t$ with its repaired $Q_t$.
Repair reweights the candidate imputation law while keeping the forecaster frozen.

\begin{figure}[t]
\centering
\begin{subfigure}{0.43\textwidth}
    \centering
    \includegraphics[width=\linewidth]{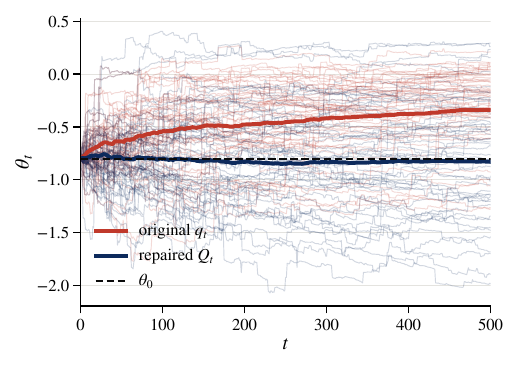}
\end{subfigure}
\begin{subfigure}{0.43\textwidth}
    \centering
    \includegraphics[width=\linewidth]{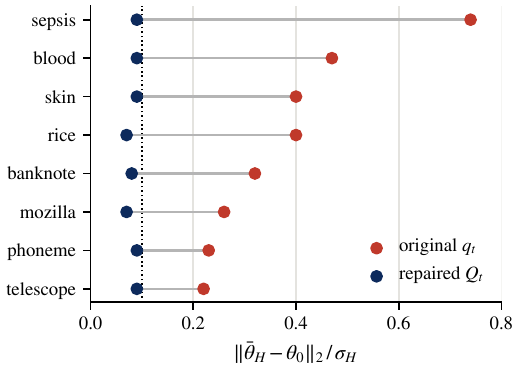}
\end{subfigure}
\vspace{-0.5em}
\caption{
TabMGP-aligned coherence repair on eight binary datasets.
Left: representative dataset (sepsis) trajectories showing reduced systematic drift after repair.
Right: endpoint drift of the base $q_t$ and repaired $Q_t$ laws on each dataset, normalized by the terminal target standard deviation $\sigma_H$.
The dotted line indicates the Monte Carlo noise level, $\smash{1/\sqrt{100}}$, for 100 paths.
See \Cref{fig:tabpfn-paths-all} and \Cref{tab:tabmgp-real} for all trajectories and per-dataset results.
}
\label{fig:tabmgp-aligned}
\end{figure}

\begin{table}[t]
\centering
\caption{
Results on the eight real-data loss-defined comparisons.
Rate denotes 95\% joint coverage, the frequency with which the 95\% joint credible set contains the logistic-loss minimizer on the full dataset, Size the variance trace of the induced distribution, and Drift the normalized endpoint displacement.
Bold marks the smaller Size among methods with Rate at least $0.95$, and the smaller Drift.
}
\label{tab:tabmgp-real}
\small
\renewcommand{\arraystretch}{1.0}
\begin{tabular*}{\linewidth}{@{\extracolsep{\fill}}lccc@{\hspace{6pt}}ccc@{}}
\toprule
& \multicolumn{3}{c}{TabMGP $q_t$}
& \multicolumn{3}{c}{Repaired $Q_t$} \\
\cmidrule(lr){2-4}
\cmidrule(lr){5-7}
Dataset & Rate & Size & Drift & Rate & Size & Drift \\
\midrule
rice
& 0.83 & 4.91 & 0.40
& \textbf{0.97} & \textbf{4.82} & \textbf{0.07} \\
sepsis
& \textbf{0.98} & \textbf{1.21} & 0.74
& 1.00 & 1.91 & \textbf{0.09} \\
banknote
& \textbf{1.00} & \textbf{1.19} & 0.32
& 1.00 & 1.22 & \textbf{0.08} \\
mozilla
& \textbf{0.98} & \textbf{1.33} & 0.26
& 0.96 & 1.38 & \textbf{0.07} \\
skin
& 1.00 & 1.45 & 0.40
& \textbf{1.00} & \textbf{1.23} & \textbf{0.09} \\
blood
& 0.93 & 1.08 & 0.47
& \textbf{0.98} & \textbf{1.29} & \textbf{0.09} \\
phoneme
& 0.96 & 1.53 & 0.23
& \textbf{0.95} & \textbf{1.37} & \textbf{0.09} \\
telescope
& 1.00 & 7.86 & 0.22
& \textbf{0.97} & \textbf{6.38} & \textbf{0.09} \\
\midrule
Mean
& 0.96 & 2.57 & 0.38
& \textbf{0.98} & \textbf{2.45} & \textbf{0.08} \\
\bottomrule
\end{tabular*}
\end{table}

\paragraph{Results.}
Under the base imputation law $q_t$, the TabMGP-aligned loss-defined readout exhibits substantial accumulated displacement.
The repaired law $Q_t$ reduces the mean normalized endpoint drift from $0.38$ to $0.08$, with the reduction observed across all eight datasets (\Cref{fig:tabmgp-aligned} and \Cref{tab:tabmgp-real}).
At the same time, $95\%$ joint coverage ($0.96$ versus $0.98$) and the variance trace of the induced distribution ($2.57$ versus $2.45$) remain broadly comparable between $q_t$ and $Q_t$.
Thus, repair reduces self-induced movement of the chosen readout while largely preserving the overall scale of the induced uncertainty.

\subsection{When Does Coherence Repair Improve Uncertainty Quality?}
\label{sec:tabpfn-quality}

Reduced drift does not by itself imply better uncertainty about the true conditional probability $p^\star$.
We therefore evaluate synthetic classification tasks with known $p^\star$, tracking the forecaster's predictive probability $\theta_t=\fc(D_t,x^\star)(\{1\})$ at a held-out query $x^\star$, and call a context together with its query a state.
Native continuations under the base imputation law $q_t$ and repaired continuations under $Q_t$ use the same frozen forecaster, target readout, and evaluation states, and only the imputation law changes.
We score each endpoint distribution as uncertainty about $p^\star$, using 95\% coverage and the continuous ranked probability score (CRPS).

\begin{table}[t]
\centering
\caption{
Uncertainty quality on synthetic tasks with known ground-truth probabilities ($H=32$).
Coverage is the 95\% coverage of $p^\star$, and $\Delta$CRPS is repaired minus native with paired 95\% confidence intervals.
For the nine tasks, states are grouped by whether native resampling increases or reduces the initial squared bias.
}
\label{tab:tabpfn-quality}
\small
\renewcommand{\arraystretch}{1.05}
\begin{tabular*}{\linewidth}{@{\extracolsep{\fill}}llccc@{}}
\toprule
Tasks & Setting & Native coverage & Repaired coverage & $\Delta$CRPS [95\% CI] \\
\midrule
Three logistic & All states & $0.722$ & $0.778$ & $-0.012\;[-0.019,-0.005]$ \\
\midrule
\multirow{2}{*}{Nine synthetic} & Native increases bias & $0.531$ & $0.577$ & $-0.010\;[-0.014,-0.006]$ \\
 & Native reduces bias & $0.578$ & $0.528$ & $+0.014\;[+0.010,+0.018]$ \\
\bottomrule
\end{tabular*}
\end{table}

\paragraph{Results.}
On three logistic tasks, repair improves coverage of $p^\star$ from $0.722$ to $0.778$ while reducing interval width by $0.090$ and lowering CRPS (\Cref{tab:tabpfn-quality}).
Exact repair preserves $\E_Q[\theta_H\mid D_0]=\theta_0$, which prevents harmful mean shifts but also suppresses any useful native bias correction.
Accordingly, repair improves CRPS and coverage when native resampling increases the initial squared bias, whereas the results differ when it reduces that bias.
When the initial readout is accurate ($|\theta_0-p^\star|\le0.15$) and native resampling increases its squared bias, repair still lowers CRPS ($\Delta$CRPS $-0.0082\;[-0.0116,-0.0049]$) and improves coverage from $0.733$ to $0.815$, whereas for inaccurate initial readouts $\Delta$CRPS is not significant ($+0.0004\;[-0.0023,+0.0031]$).
Repair also differs from post-hoc endpoint re-centering, which shifts completed native endpoints without changing the continuation.
In a separate nonlinear evaluation, repair reduces the average one-step conditional drift from $0.0100$ to $0.0030$, whereas re-centering leaves it at $0.0099$, and repair lowers CRPS by a further $0.007$.
See Appendix~\ref{app:tabpfn-quality} for the task definitions, subgroup analyses, and the re-centering comparison.

\subsection{ACE for Finite-Horizon Uncertainty Estimation}
\label{sec:tabpfn-ace}

We evaluate fixed-query class probabilities across 30 classification datasets, tracking
the probability $\theta_t=\fc(D_t,x^\star)(\{c^\star\})$ of the initially most probable class $c^\star$ at a fixed query $x^\star$ over repaired continuations.
Along these continuations, mean repair is feasible on $93.6\%$ of visited states.
Exact mean-covariance repair with the reference covariance target $\Gamma_t^\star=\Cov_{q_t}(\psi_t)$ is feasible on $71.6\%$ of states, and projection onto the attainable zero-mean covariance set (Appendix~\ref{app:projection}) raises this to $93.5\%$, with both constraints satisfied to numerical precision.
Projection typically shrinks this reference variance target (median ratio $0.706$ on projected steps), but the covariance accumulated under repair remains almost perfectly rank-correlated with that implied by the reference targets (Spearman $0.996$).
See Appendix~\ref{app:tabpfn-protocol} for these diagnostics.

ACE predicts the finite-horizon variation $S_{n,H}$ from current prediction, candidate-response, repair, and horizon information.
We compare ACE with Margin, the best output-only heuristic (the top-two class-probability gap); Hidden-only, a learned predictor from TabPFN's final-layer representation; and Local covariance, the one-step baseline $r_{n,H}^2\Gamma_0$.
Hidden + Local is a learned predictor using both the hidden representation and the local covariance, while the rollout reference requires future resampling and is not an inference-time competitor.
We score each prediction against independent rollout estimates of the ACE target $S_{n,32}$ and of the endpoint variance $V_{32}$.
The two targets coincide under exact repair, but accumulated residual drift can make them differ under approximate repair (\Cref{prop:app-residual-covariance}).

\begin{table}[t]
\centering
\caption{
Prediction of future centered variation and endpoint instability at $H=32$ across 30 datasets.
The left block evaluates the ACE target $S_{n,32}$ and the right block the endpoint variance $V_{32}$, each against independent rollout estimates.
The rollout reference is a separate Monte Carlo estimate of $S_{n,32}$.
AUROC identifies high-variation states.
}
\label{tab:tabpfn-ace-main}
\small
\renewcommand{\arraystretch}{1.05}
\begin{tabular*}{\linewidth}{@{\extracolsep{\fill}}lcccc@{}}
\toprule
& \multicolumn{2}{c}{Centered variation $S_{n,32}$} & \multicolumn{2}{c}{Endpoint variance $V_{32}$} \\
\cmidrule(lr){2-3}\cmidrule(lr){4-5}
Method & Spearman $\uparrow$ & AUROC $\uparrow$ & Spearman $\uparrow$ & AUROC $\uparrow$ \\
\midrule
Margin & .660 & .793 & .558 & .757 \\
Hidden-only & .770 & .855 & .699 & .828 \\
Local covariance & .826 & .910 & .789 & .892 \\
Hidden + Local & .854 & .916 & .792 & .890 \\
ACE & \textbf{.901} & \textbf{.955} & \textbf{.844} & \textbf{.931} \\
\midrule
$S_{n,32}$ rollout reference & .978 & .993 & .890 & .955 \\
\bottomrule
\end{tabular*}
\end{table}

\paragraph{Results.}
Against its own target $S_{n,32}$, ACE improves macro (dataset-averaged) Spearman correlation over local covariance by $+0.075$ (95\% CI $[0.052,0.099]$, 27 of 30 datasets) and over Hidden + Local by $+0.046$ (95\% CI $[0.025,0.070]$) (\Cref{tab:tabpfn-ace-main}).
For endpoint instability ($V_{32}$), ACE outperforms heuristic, current local covariance, and learned hidden-state baselines, improving macro Spearman from $0.789$ to $0.844$ and AUROC from $0.892$ to $0.931$.
This indicates ACE captures predictive signal about future uncertainty beyond both local covariance and hidden representations.
See Appendix~\ref{app:tabpfn-ace} for details and per-dataset results.

\subsection{Endpoint Approximation and Computational Efficiency}
\label{sec:tabpfn-endpoint}

Under approximate repair, accumulated residual drift can shift the endpoint mean and variance away from $(\theta_0,S_{n,H})$. We therefore consider an extension that predicts the finite-horizon endpoint mean and variance from current-state information and forms $\smash{\widehat P_{n,H}=\mathcal N(\widehat\mu_{n,H},\widehat V_{n,H})}$.
The Gaussian family is CLT-motivated, but we evaluate it as a finite-horizon approximation rather than a test of the terminal martingale CLT. Centered ACE uses $\smash{\mathcal N(\theta_0,\widehat S_{n,H})}$, while Amortized endpoint uses $\smash{\mathcal N(\widehat\mu_{n,H},\widehat V_{n,H})}$.
At $H=128$, we report CRPS, the 90\% interval score (IS90), and empirical 90\% coverage (Cover90) against independent evaluation endpoints, and compare with explicit predictive-resampling distributions built from different numbers of rollout paths.

\begin{table}[t]
\centering
\caption{
Finite-horizon distribution approximation at $H=128$ across 12 datasets.
Rollout-free approximations are compared with endpoint Gaussian and empirical references from explicit rollouts, scored against independent evaluation endpoints.
Time is per-state inference time, excluding offline training.
Bold indicates the best rollout-free method.
}
\label{tab:tabpfn-endpoint}
\small
\renewcommand{\arraystretch}{1.05}
\begin{tabular*}{\linewidth}{@{\extracolsep{\fill}}lcccc@{}}
\toprule
Method & CRPS $\downarrow$ & IS90 $\downarrow$ & Cover90 & Time \\
\midrule
Centered ACE & 0.0603 & 0.558 & 0.931 & $\sim$0.7 s \\
Amortized endpoint & \textbf{0.0441} & \textbf{0.369} & 0.841 & 0.74 s \\
\midrule
8-path endpoint Gaussian & 0.0416 & 0.348 & 0.841 & 500 s \\
32-path endpoint Gaussian & 0.0391 & 0.302 & 0.903 & 1,693 s \\
32-path empirical distribution & 0.0388 & 0.297 & 0.853 & 1,693 s \\
\bottomrule
\end{tabular*}
\end{table}

\begin{figure}[t]
\centering
\includegraphics[width=\linewidth]{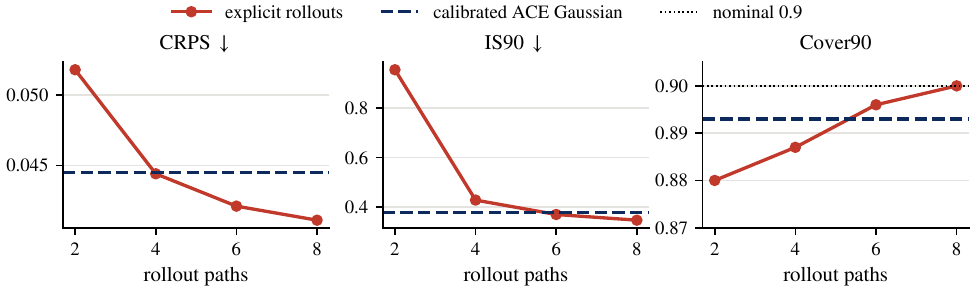}
\vspace{-1.5em}
\caption{
Quality--cost comparison at $H=128$ on 480 new held-out states from 12 datasets.
The calibrated amortized endpoint Gaussian (dashed) requires no future rollouts at inference, whereas explicit predictive resampling uses 2--8 rollout paths.
The dotted line marks the nominal 90\% coverage.
}
\label{fig:tabpfn-quality-cost}
\end{figure}

\paragraph{Results.}
The endpoint extension of ACE reduces CRPS from $0.0603$ for centered ACE to $0.0441$ (\Cref{tab:tabpfn-endpoint}), improving on all 12 datasets and approaching the 32-path empirical reference at $0.0388$ without future sequential rollouts.
This is consistent with the martingale-CLT intuition that the accumulated repaired increments admit a useful finite-horizon Gaussian approximation based on their first two moments.
Matched comparisons with direct endpoint-moment regression, which uses the same probes without the ACE covariance anchor, also favor ACE at $H=8$, $32$, and $128$.
ACE's nominal 90\% intervals cover $84.1\%$ of evaluation endpoints, and on separate held-out states, a validation-selected standard-deviation scale $c=1.25$ improves this coverage from $83.7\%$ to $89.3\%$ without a statistically significant change in CRPS or IS90.
As shown in \Cref{fig:tabpfn-quality-cost}, the calibrated predictor matches the CRPS of approximately $4.0$ explicit rollout paths and the IS90 of approximately $5.5$ paths, at roughly $300$--$500$ times lower measured inference cost.
These gains concern repeated queries under the same frozen forecaster, since ACE still requires offline rollout supervision and training.
The estimated break-even against four-path rollouts is about $4{,}000$ queries.
See Appendix~\ref{app:tabpfn-endpoint-distribution} for controls, moment ablations, and per-dataset results.
Appendix~\ref{app:tabpfn-computation} gives computational details.

\vspace{-0.7em}
\section{Experiments with Reasoning LLMs}
\label{sec:llm}

\paragraph{Experimental setting.}
We now instantiate our framework for reasoning LLMs on multiple-choice question answering (MCQA) tasks.
Following the model setting of \citet{kim2026from}, we use frozen Llama-3.1-8B-Instruct~\citep{grattafiori2024llama} and OLMo-3-7B-Instruct~\citep{olmo2025olmo}.
We treat each generated reasoning block as an imputation $Z_t$ and set $n=0$, writing $S_H$, $A_H$, and $r_H$ for $S_{0,H}$, $A_{0,H}$, and $r_{0,H}$.
{Starting from an initial reasoning prefix $D_0$, we sample a reasoning block, append it to the prefix, and repeat this procedure for up to $H$ steps.}
At each step, a separate answer branch produces the distribution $\pi_t$ over answer options without modifying the reasoning prefix.
We fix the initially most probable answer $a^\star := \arg\max_a \pi_0(a)$ and use its probability $\theta_t := \pi_t(a^\star)$ as the scalar readout.
At each active step, where the path has not yet produced its final answer, we sample $M=16$ candidate reasoning blocks and evaluate their effects on the readout.
{We compare native continuations with coherence-repaired continuations, applying KL-minimal mean repair when feasible and retaining the empirical candidate law as fallback otherwise.}
{We also evaluate adaptive candidate expansion to $M=32$ and then $64$ when exact repair is infeasible.}
{See Appendix~\ref{app:llm-setup} for the full experimental protocol.}
We address the same four questions as in \Cref{sec:tabpfn}: \Cref{sec:llm-repair} covers drift, answer quality, and ACE at $H\in\{2,4\}$, and \Cref{sec:llm-adaptive} examines fallback and its cost at $H=8$.

\newpage
\subsection{Coherence Repair, Answer Quality, and Future Uncertainty}
\label{sec:llm-repair}

We compare native and repaired continuations on the same initial reasoning prefixes, using answer-option probabilities averaged over independent continuations to compute true-answer NLL and expected calibration error (ECE).
For uncertainty estimation, we compare ACE with the local covariance, with its scale calibrated on development data, under the same 16-candidate probing budget.
Both estimators predict the centered second moment along repaired continuations, scored against centered fluctuations of independent continuations after removing the accumulated residual drift.

\begin{table}[t]
\centering
\caption{
Coherence repair and ACE on reasoning continuations with $M=16$ candidates.
Drift reduction and answer-quality differences compare repaired with native continuations, with paired 95\% confidence intervals for repaired minus native.
ACE error reduction is the relative decrease in squared second-moment error compared with the calibrated local covariance.
}
\label{tab:llm-main}
\small
\renewcommand{\arraystretch}{1.05}
\begin{tabular*}{\linewidth}{@{\extracolsep{\fill}}llccccc@{}}
\toprule
& & Coherence & \multicolumn{3}{c}{Answer quality} & Uncertainty \\
\cmidrule(lr){3-3}\cmidrule(lr){4-6}\cmidrule(lr){7-7}
Model & $H$ & Drift red.\ $\uparrow$ & $\Delta$Acc.\ (pp) & $\Delta$NLL $\downarrow$ & $\Delta$ECE $\downarrow$ & ACE error red.\ $\uparrow$ \\
\midrule
Llama & 2 & 50\% & $-0.3\;[-1.5,+0.9]$ & $-0.13\;[-0.16,-0.10]$ & $-0.033\;[-0.040,-0.022]$ & 3.5\% \\
& 4 & 44\% & $-0.6\;[-1.8,+0.5]$ & $-0.14\;[-0.20,-0.09]$ & $-0.031\;[-0.046,-0.022]$ & 4.1\% \\
\midrule
OLMo & 2 & 33\% & $-0.5\;[-1.6,+0.5]$ & $-0.18\;[-0.23,-0.13]$ & $-0.042\;[-0.053,-0.030]$ & 3.0\% \\
& 4 & 25\% & $-0.8\;[-1.6,+0.1]$ & $-0.26\;[-0.40,-0.12]$ & $-0.030\;[-0.053,-0.020]$ & 4.4\% \\
\bottomrule
\end{tabular*}
\end{table}

\paragraph{Drift reduction.}
Repair reduces the squared conditional mean drift by $25$--$50\%$ relative to native continuation (\Cref{tab:llm-main}).
This reduction holds even though exact repair is not always feasible, as $56$--$71\%$ of paths encounter at least one fallback step.
Residual drift arises only at fallback steps, motivating adaptive expansion in \Cref{sec:llm-adaptive}.

\paragraph{Answer quality.}
Final-answer accuracy differences are not statistically significant, with all confidence intervals including zero.
Repaired continuations improve continuation-averaged answer NLL by $0.13$--$0.26$ and ECE by $0.030$--$0.042$, with all paired $95\%$ confidence intervals excluding zero.
At $H=2$, the rate at which initially correct top answers become incorrect decreases from $13.8\%$ to $10.9\%$ for Llama and from $15.8\%$ to $11.7\%$ for OLMo.
Incorrect-to-correct transitions also decrease, reflecting fewer answer changes in both directions.

\paragraph{Uncertainty estimation.}
ACE reduces squared prediction error by $3.0$--$4.4\%$ relative to local covariance under the same probing budget, without future rollouts at inference.
The $H=4$ prediction reuses the $H=2$ predictor through the horizon rescaling $\widehat S_4=(r_4^2/r_2^2)\widehat S_2$, without retraining.
The realized centered endpoint second moments closely match the accumulated centered variation $S_H$ at $H=2,4$, with ratios between $0.94$ and $1.02$.
See Appendix~\ref{app:llm-uncertainty} for the protocol and additional comparisons.

\subsection{Residual Drift and Adaptive Candidate Expansion}
\label{sec:llm-adaptive}

All observed fallback steps arise from one-sided candidate influences, where the realized candidate pool does not bracket a zero conditional mean increment.
Under fixed $M=16$, fallback affects approximately $31$--$40\%$ of active steps for Llama and $35$--$45\%$ for OLMo over $H=2$--$8$.
By \Cref{cor:drift-wasserstein}, the $W_2$ distance between the endpoint law $\Pi_H$ and its drift-compensated law $\widetilde\Pi_H$ is at most $\{\E[A_H^2\mid\cF_0]\}^{1/2}$, so fewer fallback steps should also reduce this distributional discrepancy.
We test this at $H=8$ on 240 initial reasoning prefixes per model, expanding the candidate pool from 16 to 32 and then 64 only while exact mean repair remains infeasible.

\begin{table}[t]
\centering
\caption{
Fixed $M=16$ versus adaptive $16\to32\to64$ candidate expansion at $H=8$.
Drift reduction is relative to native continuation, and empirical $W_2$ is the distance to the drift-compensated law.
The accuracy difference is adaptive minus fixed, in percentage points.
}
\label{tab:llm-adaptive-main}
\small
\renewcommand{\arraystretch}{1.05}
\begin{tabular*}{\linewidth}{@{\extracolsep{\fill}}lcc@{}}
\toprule
Metric & Llama (fixed $\to$ adaptive) & OLMo (fixed $\to$ adaptive) \\
\midrule
Fallback-step rate $\downarrow$ & $0.400\to0.311$ & $0.448\to0.344$ \\
Squared drift reduction $\uparrow$ & $54\%\to75\%$ & $24\%\to40\%$ \\
Residual-drift second moment $\E[A_H^2]$ $\downarrow$ & $0.0772\to0.0548$ & $0.1816\to0.1473$ \\
Empirical $W_2$ $\downarrow$ & $0.162\to0.134$ & $0.280\to0.239$ \\
Generated candidates per path & $49.7\to102.2$ & $63.6\to136.0$ \\
$\Delta$Acc.\ (pp) [95\% CI] & $-0.8\;[-2.1,+0.5]$ & $-0.8\;[-2.5,+0.8]$ \\
\bottomrule
\end{tabular*}
\end{table}

\paragraph{Results.}
Adaptive expansion lowers the fallback-step rate and raises the squared drift reduction from $54\%$ to $75\%$ for Llama and from $24\%$ to $40\%$ for OLMo (\Cref{tab:llm-adaptive-main}).
The residual-drift second moment decreases by $29\%$ and $19\%$, with adaptive-to-fixed ratios $0.71\;[0.65,0.78]$ and $0.81\;[0.76,0.86]$ (95\% CI), and the empirical $W_2$ distance decreases accordingly.
Accuracy differences are not statistically significant.
These reductions require approximately twice as many generated candidates per path, and exact repair remains infeasible when the expanded support is still one-sided.
See Appendix~\ref{app:llm-evaluations} for the fixed-$M$ comparison at $H=8$ and further diagnostics, and Appendix~\ref{app:llm-computation} for computational comparisons.

\section{Conclusion and Limitations}

We introduced a framework for coherent predictive resampling of a chosen quantity of interest while keeping the forecaster fixed.
Mean repair reweights the imputation law using exact in-context responses to control self-induced drift, with a natural extension to local covariance.
When exact repair is infeasible, the accumulated drift also bounds the Wasserstein distance to the drift-compensated law.
We further characterized finite-horizon covariance and introduced \emph{Amortized Covariance Estimation} (ACE) to predict future variation from current responses without future rollouts.
Across frozen TabPFN and LLM forecasters, repair reduces drift and ACE improves uncertainty estimation.
Repair preserves predictive accuracy while improving uncertainty quality, and ACE-based estimates are comparable to about four explicit rollouts at substantially lower cost.

\paragraph{Limitations.}
Functional coherence is readout-specific and support-dependent, and does not imply distribution-level coherence or external calibration.
Repair can be less favorable when native continuation corrects an initial bias, and one-sided candidate influences leave residual drift.
{ACE still requires candidate probing and offline training, while broader candidate supports, larger models, and transferable amortization remain future work.}

\bibliographystyle{plainnat}
\bibliography{references}

\clearpage
\appendix
\section{Related Work}
\label{app:related}

\subsection{Predictive resampling and martingale posterior uncertainty}
\label{app:related-mp}

Predictive resampling provides a general framework for uncertainty quantification by repeatedly imputing future observations from a predictive distribution and evaluating the resulting variation of a quantity of interest.
Martingale posterior distributions provide a theoretical framework for predictive-resampling uncertainty by defining a distribution over limiting functionals under coherent predictive sequences~\citep{fong2023martingale}.
Martingale posterior neural processes~\citep{lee2023martingale} extend this perspective to neural processes by learning predictive mechanisms for functional uncertainty.
Parametric martingale posterior theory further studies centered parameter updates and their asymptotic properties~\citep{fong2026asymptotics}.
Variational predictive resampling combines predictive resampling with variational predictive distributions to obtain scalable approximations of the Bayesian posterior~\citep{battaglia2026variational}.

These works provide principled uncertainty constructions from predictive continuations, typically under coherent predictive mechanisms or conditions such as the conditionally identically distributed (c.i.d.) condition that enable martingale interpretations.
In contrast, we consider a generic frozen forecaster whose own imputations may systematically move a chosen readout, without assuming that the original continuation law is coherent.
Our work instead focuses on repairing the continuation law of a frozen forecaster to enforce functional coherence while preserving its responses.

\subsection{Coherence and uncertainty in frozen forecasters}
\label{app:related-coherence}

Recent works have studied uncertainty and coherence issues arising from predictive resampling with pretrained forecasters.
For tabular foundation models, TabMGP~\citep{ng2026tabmgp} applies martingale posterior ideas to TabPFN~\citep{hollmann2023tabpfn} by using predictive resampling to infer uncertainty over loss-defined parameters.
Related work has also explored uncertainty quantification for prior-data fitted networks through martingale posterior constructions~\citep{nagler2026uncertainty}.
These approaches demonstrate that uncertainty induced by predictive resampling can be meaningfully studied in pretrained models, while focusing on specific parameterizations or predictive targets.

Similar questions about predictive stability and uncertainty have recently been investigated in language models.
\citet{falck2024is} analyze in-context learning from a martingale perspective, while \citet{kim2026from} study predictive drift in LLM answer resampling and propose stabilization strategies for sequential belief updates.
\citet{fortini2026uncertainty} further investigate uncertainty decomposition in transformer models through Bayesian predictive inference.
In contrast to approaches that stabilize or interpret predictive behavior through prompting, sampling strategies, or model-specific constructions, we keep the frozen forecaster unchanged and repair the continuation law associated with a chosen readout to enforce functional coherence.

\subsection{Amortized uncertainty estimation and calibration}
\label{app:related-amortization}

Amortized inference reduces the cost of repeated uncertainty estimation by learning mappings from observations to approximate inference quantities.
Neural posterior estimation and simulation-based inference learn approximate posterior quantities from simulated observations, avoiding repeated inference procedures at deployment~\citep{greenberg2019automatic}.
Amortized variational inference similarly replaces repeated optimization with learned inference networks that approximate posterior distributions~\citep{kingma2013auto}.
In contrast, ACE does not amortize a posterior approximation, but learns the finite-horizon covariance correction induced by repaired predictive continuations from current response information.

Calibration methods address a complementary problem of aligning predictive confidence with empirical reliability.
Temperature scaling calibrates neural network confidence through global logit rescaling~\citep{guo2017calibration}, while adaptive temperature methods extend this idea by predicting input-dependent scaling factors for individual examples or language models~\citep{joy2023sample,xie2024calibrating}.
These approaches improve confidence calibration but preserve prediction rankings because they only rescale logits.
Our directional LLM experiments (Appendix~\ref{app:llm-direction}) instead use signed local responses to capture option-specific belief changes, enabling corrections beyond confidence rescaling.

\section{Proofs}
\label{app:proofs}
\label{app:kl}

We use the notation of \Cref{sec:setup,sec:repair,sec:uncertainty}.
All statements about conditional expectations hold almost surely.
We use the Euclidean norm for vectors and the Frobenius inner product $\langle A,B\rangle_{\mathrm F}=\operatorname{tr}(A^\top B)$ for matrices.
The selected laws are assumed to be measurable probability kernels.

\subsection{Proof of Lemma~\ref{lem:response}}
\label{app:proof-response}

\begin{proof}
Since $D_{t+1}=D_t\oplus Z_{t+1}$, Definition~\ref{def:in-context-influence} gives
\[
\psi_t(Z_{t+1})
=
(n+t+1)\{\Theta(D_t\oplus Z_{t+1})-\Theta(D_t)\}
=
(n+t+1)(\theta_{t+1}-\theta_t).
\]
This proves the pathwise identity.
By integrability of the readout process,
\[
\E[\theta_{t+1}-\theta_t\mid\cF_t]
=
\frac{\E[\psi_t(Z_{t+1})\mid\cF_t]}{n+t+1}
=
\frac{\E_{Q_t}[\psi_t]}{n+t+1}.
\]
Because $\theta_t$ is $\cF_t$-measurable, this drift vanishes exactly when
$\E[\theta_{t+1}\mid\cF_t]=\theta_t$.
Imposing this condition at every step therefore makes $(\theta_t)_{t\ge0}$ an integrable martingale.
\end{proof}

\subsection{Proof of Theorem~\ref{thm:mean-repair}: Mean Repair}
\label{app:proof-mean-repair}

\begin{proof}

\emph{(1) Feasibility and uniqueness.}

A law $Q\ll q_t$ is identified with its probability vector $(Q(w_k))_{k=1}^K$.
Its mean response is $\E_Q[\psi_t]=\sum_{k=1}^K Q(w_k)\psi_t(w_k)$, so the attainable mean set is exactly $\gC_t=\operatorname{conv}\{\psi_t(w_k)\}_{k=1}^K$.
Hence the zero-mean constraint is feasible if and only if $0\in\gC_t$.

When feasible, the constraint set is a nonempty compact convex subset of the finite probability simplex.
Since $q_t(w_k)>0$ on its support, $\KL[Q\Vert q_t]$ is continuous and strictly convex on this simplex, with the usual convention $0\log 0=0$.
Therefore, the constrained KL problem has a unique minimizer $Q_t^\star$.

\emph{(2) Relative interior and full support.}

We first note that $u\in\gC_t$ admits a representation
$u=\sum_{k=1}^K p_k\psi_t(w_k)$ with $p_k>0$ and $\sum_{k=1}^K p_k=1$
if and only if $u\in\operatorname{ri}(\gC_t)$.
For the forward direction, a strictly positive convex combination cannot lie on a proper supporting face of $\gC_t$.

For the reverse direction, let $\bar\psi=K^{-1}\sum_{k=1}^K\psi_t(w_k)$.
Since $u\in\operatorname{ri}(\gC_t)$ and $\bar\psi\in\gC_t$, for sufficiently small $\varepsilon>0$,
\[
u'
=
\frac{u-\varepsilon\bar\psi}{1-\varepsilon}
\in\gC_t.
\]
If $p'$ is any probability vector attaining $u'$, then
\[
p
=
(1-\varepsilon)p'
+
\frac{\varepsilon}{K}\mathbf 1
\]
has strictly positive entries and attains $u$.

Now suppose $0\in\operatorname{ri}(\gC_t)$ and let $R$ be a strictly positive feasible law.
The KL minimizer $Q_t^\star$ must also have full support.
Otherwise, for $Q_\varepsilon=(1-\varepsilon)Q_t^\star+\varepsilon R$, feasibility is preserved and
\[
\KL[Q_\varepsilon\Vert q_t]
-
\KL[Q_t^\star\Vert q_t]
=
\varepsilon\log\varepsilon
\sum_{k:Q_t^\star(w_k)=0}R(w_k)
+
O(\varepsilon)
<0
\]
for sufficiently small $\varepsilon>0$, contradicting optimality.

\emph{(3) Exponential form and parameter uniqueness.}

Since $Q_t^\star$ has full support, first-order optimality under the normalization and mean constraints gives finite $c\in\mathbb R$ and $\eta_t\in\mathbb R^d$ such that
\[
\log\frac{Q_t^\star(w_k)}{q_t(w_k)}
+1
=
c+\langle\eta_t,\psi_t(w_k)\rangle
\qquad
\text{for all }k.
\]
After normalization,
\[
Q_t^\star(w_k)
=
q_t(w_k)
\exp\{\langle\eta_t,\psi_t(w_k)\rangle-\Lambda_t(\eta_t)\}.
\]

For any $\eta$, let $Q_{t,\eta}(w_k)=q_t(w_k)\exp\{\langle\eta,\psi_t(w_k)\rangle-\Lambda_t(\eta)\}$.
Differentiating $\Lambda_t$ gives
\[
\nabla\Lambda_t(\eta)
=
\E_{Q_{t,\eta}}[\psi_t],
\qquad
\nabla^2\Lambda_t(\eta)
=
\Cov_{Q_{t,\eta}}(\psi_t).
\]
Thus the zero-mean constraint for $Q_t^\star$ is equivalent to $\nabla\Lambda_t(\eta_t)=0$.

Let
$L_t=\operatorname{span}\{\psi_t(w_k)-\psi_t(w_\ell):k,\ell\in[K]\}$.
Adding any vector in $L_t^\perp$ to $\eta_t$ changes all exponents by the same constant and therefore leaves the normalized law unchanged.
Hence $\eta_t$ may be restricted to $L_t$.
For every nonzero $v\in L_t$,
\[
v^\top\nabla^2\Lambda_t(\eta)v
=
\Var_{Q_{t,\eta}}
\!\left(
\langle v,\psi_t\rangle
\right)
>0,
\]
since $Q_{t,\eta}$ has full support and $\langle v,\psi_t\rangle$ is constant on the support only if $v\in L_t^\perp$.
Therefore $\Lambda_t$ is strictly convex on the identifiable subspace $L_t$, so $\eta_t$ is unique there.
If $L_t=\{0\}$, feasibility implies $\psi_t(w_k)=0$ for every $k$, and the unique restricted parameter is $\eta_t=0$.

\emph{(4) Converse.}

Conversely, any finite exponential tilt has full support.
If it also satisfies $\E_Q[\psi_t]=0$, then zero is a strictly positive convex combination of the candidate responses.
By part (2), $0\in\operatorname{ri}(\gC_t)$.
\end{proof}

\subsection{Proof of Theorem~\ref{thm:mean-cov-repair}: Mean-Covariance Repair}
\label{app:proof-mean-cov}

\begin{proof}

\emph{(1) Feasibility and uniqueness.}

Define the augmented statistic
$\Psi_t(z)=(\psi_t(z),\psi_t(z)\psi_t(z)^\top)$ in
$\mathbb R^d\times\sS^d$, equipped with the product of the Euclidean and Frobenius inner products.
The constraints in \cref{eq:mean-cov-repair} are equivalent to $\E_Q[\Psi_t]=(0,\Gamma_t^\star)$.
Hence their attainable set is $\gC_t'=\operatorname{conv}\{\Psi_t(w_k)\}_{k=1}^K$, and feasibility is equivalent to $(0,\Gamma_t^\star)\in\gC_t'$.
As in the proof of Theorem~\ref{thm:mean-repair}, compactness of the feasible set and strict convexity of KL give a unique minimizer $Q_t^\star$ whenever the constraint is feasible.

\emph{(2) Full-support quadratic tilt.}

Suppose $(0,\Gamma_t^\star)\in\operatorname{ri}(\gC_t')$.
Applying the relative-interior and stationarity arguments of Theorem~\ref{thm:mean-repair} to the augmented statistic $\Psi_t$ shows that $Q_t^\star$ has full support and admits finite parameters
$\lambda_t\in\mathbb R^d$ and $B_t\in\sS^d$ such that
\[
Q_t^\star(w_k)
=
q_t(w_k)
\exp\!\left\{
\langle\lambda_t,\psi_t(w_k)\rangle
+
\langle B_t,\psi_t(w_k)\psi_t(w_k)^\top\rangle_{\mathrm F}
-
\Lambda_t'(\lambda_t,B_t)
\right\}.
\]

For generic $(\lambda,B)$, let $Q_{t,\lambda,B}$ denote this normalized quadratic tilt.
Differentiating $\Lambda_t'$ gives
\[
\nabla_\lambda\Lambda_t'(\lambda,B)
=
\E_{Q_{t,\lambda,B}}[\psi_t],
\qquad
\nabla_B\Lambda_t'(\lambda,B)
=
\E_{Q_{t,\lambda,B}}[\psi_t\psi_t^\top],
\]
where the matrix derivative is taken with respect to the Frobenius pairing.
Thus the two moment constraints are equivalent to
\[
\nabla_\lambda\Lambda_t'(\lambda_t,B_t)=0,
\qquad
\nabla_B\Lambda_t'(\lambda_t,B_t)=\Gamma_t^\star.
\]

\emph{(3) Parameter uniqueness.}

Let $L_t'=\operatorname{span}\{\Psi_t(w_k)-\Psi_t(w_\ell):k,\ell\in[K]\}$.
Parameters orthogonal to $L_t'$ change every exponent by the same constant and therefore leave the normalized law unchanged.
Hence $(\lambda_t,B_t)$ may be restricted to $L_t'$.
For every nonzero $(u,A)\in L_t'$,
\[
\left\langle
(u,A),
\nabla^2\Lambda_t'(\lambda,B)(u,A)
\right\rangle
=
\Var_{Q_{t,\lambda,B}}
\!\left(
\langle u,\psi_t\rangle
+
\langle A,\psi_t\psi_t^\top\rangle_{\mathrm F}
\right)
>0
\]
by the same argument.
Therefore $\Lambda_t'$ is strictly convex on the identifiable subspace $L_t'$, so the natural parameter is unique there.
If $L_t'=\{0\}$, the parameter space is the singleton $\{(0,0)\}$, so uniqueness is immediate.

\emph{(4) Converse.}

Conversely, any finite quadratic tilt has full support.
If it satisfies both moment constraints, then $(0,\Gamma_t^\star)$ is a strictly positive convex combination of the augmented support points.
By the relative-interior characterization used above, $(0,\Gamma_t^\star)\in\operatorname{ri}(\gC_t')$.

\emph{(5) Increment covariance.}

Under exact mean-covariance repair,
\[
\E_{Q_t^\star}[\psi_t]=0,
\qquad
\E_{Q_t^\star}[\psi_t\psi_t^\top]=\Gamma_t^\star.
\]
Lemma~\ref{lem:response} therefore gives
\[
\Cov(\theta_{t+1}-\theta_t\mid\cF_t)
=
\frac{\Cov_{Q_t^\star}(\psi_t)}{(n+t+1)^2}
=
\frac{\Gamma_t^\star}{(n+t+1)^2}.
\]
\end{proof}

\subsection{Proof of Proposition~\ref{prop:approximate-repair}: Approximate Repair}
\label{app:proof-approximate}

\begin{proof}
Let $\gQ_t$ be the finite simplex of laws $Q\ll q_t$.
Its attainable mean set is $\gC_t=\operatorname{conv}\{\psi_t(w_k)\}_{k=1}^K$.
Since $\gC_t$ is compact and convex, the strictly convex function
$m\mapsto\|m\|^2$ has a unique minimizer $m_t^\dagger\in\gC_t$, with
$d_t=\|m_t^\dagger\|$.
For conditional repair, replace $\gQ_t$ and $\gC_t$ by $\gQ_{t\mid G}$ and $\gC_{t\mid G}$ of Appendix~\ref{app:fixed-design}, and the argument is unchanged.
The set $\{Q\in\gQ_t:\E_Q[\psi_t]=m_t^\dagger\}$ is nonempty, compact, and convex.
Since KL is strictly convex on $\gQ_t$, it has a unique minimizer
$Q_t^\dagger$ on this set.

For $\alpha>0$, the objective in \cref{eq:approximate-repair} is continuous and strictly convex on $\gQ_t$, so it has a unique minimizer $Q_{t,\alpha}$.
Optimality relative to $Q_t^\dagger$ gives
\[
\frac12\|\E_{Q_{t,\alpha}}[\psi_t]\|^2
+\alpha\KL[Q_{t,\alpha}\Vert q_t]
\le
\frac12d_t^2+\alpha\KL[Q_t^\dagger\Vert q_t].
\]
Since $\|\E_{Q_{t,\alpha}}[\psi_t]\|\ge d_t$, this yields the two bounds in \cref{eq:approximate-residual-bound}.
It also gives
\[
\KL[Q_{t,\alpha}\Vert q_t]
\le
\KL[Q_t^\dagger\Vert q_t].
\]

For convergence, let $\alpha_j\downarrow0$ and let
$Q_{t,\alpha_{j_\ell}}\to\bar Q$ be any convergent subsequence, which exists by compactness.
The residual bound and continuity imply $\|\E_{\bar Q}[\psi_t]\|=d_t$, while continuity of KL and the KL bound give
\[
\KL[\bar Q\Vert q_t]
\le
\KL[Q_t^\dagger\Vert q_t].
\]
By uniqueness of $Q_t^\dagger$ on the minimum-residual set,
$\bar Q=Q_t^\dagger$.
Thus every subsequential limit is $Q_t^\dagger$, and hence
$Q_{t,\alpha}\longrightarrow Q_t^\dagger$ as $\alpha\downarrow0$.

Finally, $d_t=0$ if and only if $0\in\gC_t$, including when the origin lies on the boundary of $\gC_t$.
Thus, an irreducible positive residual occurs exactly when $0\notin\gC_t$.
\end{proof}

\subsection{Proof of Proposition~\ref{prop:residual-accumulation}: Residual Drift Accumulation}
\label{app:proof-drift}

\begin{proof}
For every finite $H$, Lemma~\ref{lem:response} and the tower property give
\[
\E[\theta_H-\theta_0\mid\cF_0]
=
\sum_{t=0}^{H-1}
\frac{\E[b_t\mid\cF_0]}{n+t+1}.
\]

By conditional Jensen's inequality and the assumed summability,
\[
\sum_{t=0}^{\infty}
\frac{\|\E[b_t\mid\cF_0]\|}{n+t+1}
\le
\sum_{t=0}^{\infty}
\frac{\E[\|b_t\|\mid\cF_0]}{n+t+1}
<\infty
\qquad\text{a.s.}
\]
Hence $\sum_{t\ge0}\E[b_t\mid\cF_0]/(n+t+1)$ converges absolutely almost surely.

Since $\theta_H\to\theta_\infty^Q$ in $L^1$, contractivity of conditional expectation gives
\[
\E[\theta_H-\theta_0\mid\cF_0]
\longrightarrow
\E[\theta_\infty^Q-\theta_0\mid\cF_0]
\qquad\text{in }L^1.
\]
The almost-sure convergence of the series and uniqueness of limits in probability therefore yield
\[
\E[\theta_\infty^Q-\theta_0\mid\cF_0]
=
\sum_{t=0}^{\infty}
\frac{\E[b_t\mid\cF_0]}{n+t+1}.
\]

Finally, the triangle inequality and conditional Jensen's inequality give
\[
\left\|
\E[\theta_\infty^Q-\theta_0\mid\cF_0]
\right\|
\le
\sum_{t=0}^{\infty}
\frac{\E[\|b_t\|\mid\cF_0]}{n+t+1}.
\]
\end{proof}

\subsection{Proof of Proposition~\ref{prop:finite-horizon}: Finite-Horizon Covariance Identity}
\label{app:proof-finite}

\begin{proof}
Under exact mean repair, $b_t=0$ for $t=0,\ldots,H-1$.
Define $\Delta_{t+1}=\theta_{t+1}-\theta_t=\psi_t(Z_{t+1})/(n+t+1)$.
The assumptions make these increments square integrable, and
\[
\E[\Delta_{t+1}\mid\cF_t]=0,
\qquad
\E[\Delta_{t+1}\Delta_{t+1}^\top\mid\cF_t]
=
\frac{\Gamma_t}{(n+t+1)^2}.
\]
For $0\le s<t<H$, adaptedness and the tower property imply
\[
\E[\Delta_{s+1}\Delta_{t+1}^\top\mid\cF_0]
=\E\!\left[\Delta_{s+1}\E[\Delta_{t+1}^\top\mid\cF_t]\mid\cF_0\right]
=0.
\]
Thus the increments are conditionally orthogonal given $\cF_0$.
Since $\theta_H-\theta_0=\sum_{t=0}^{H-1}\Delta_{t+1}$, $\E[\theta_H\mid\cF_0]=\theta_0$.
Since $\theta_0$ is $\cF_0$-measurable, conditional orthogonality gives
\[
\begin{aligned}
\Cov(\theta_H\mid\cF_0)
&=
\sum_{t=0}^{H-1}
\E[\Delta_{t+1}\Delta_{t+1}^\top\mid\cF_0]\\
&=
\sum_{t=0}^{H-1}
\frac{\E[\Gamma_t\mid\cF_0]}{(n+t+1)^2}\\
&=
S_{n,H}.
\end{aligned}
\]
\end{proof}

\section{Repair Extensions}
\label{app:extensions}

\subsection{Conditional Repair with Fixed Covariate Marginals}
\label{app:fixed-design}

Fix a context $D_t$.
Let $G_t(\cdot\given D_t)$ have support $\{u_a\}_{a=1}^A$ with masses $g_{t,a}>0$ summing to one, and let $\mathcal Y_{t,a}$ be the finite support of $\fc(D_t,u_a)$.
The base joint law is \[q_t(u_a,y)=g_{t,a}\fc(D_t,u_a)(y).\]
Let $\gQ_{t\mid G}$ consist of laws $Q(u_a,y)=g_{t,a}R(y\given u_a)$, where each $R(\cdot\given u_a)$ is supported on $\mathcal Y_{t,a}$.
Their KL divergence decomposes as
\begin{equation}
\KL[Q\Vert q_t]
=
\sum_{a=1}^A g_{t,a}
\KL[R(\cdot\given u_a)\Vert\fc(D_t,u_a)],
\label{eq:app-conditional-kl}
\end{equation}
and the attainable mean set is
\begin{equation}
\gC_{t\mid G}
=
\sum_{a=1}^A g_{t,a}
\operatorname{conv}\{\psi_t(u_a,y):y\in\mathcal Y_{t,a}\}.
\label{eq:app-conditional-mean-set}
\end{equation}

\begin{proposition}[Conditional mean repair]
\label{prop:app-conditional-repair}
The KL-minimal zero-mean repair over $\gQ_{t\mid G}$ exists if and only if $0\in\gC_{t\mid G}$ and is unique whenever it exists.
It has full support if and only if $0\in\operatorname{ri}(\gC_{t\mid G})$.
In that case, $Q_t^\star(u_a,y)=g_{t,a}R_t^\star(y\given u_a)$, where
\begin{equation}
R_t^\star(y\given u_a)
=
\frac{\fc(D_t,u_a)(y)\exp\{\langle\eta_t,\psi_t(u_a,y)\rangle\}}
{\sum_{y'\in\mathcal Y_{t,a}}\fc(D_t,u_a)(y')
\exp\{\langle\eta_t,\psi_t(u_a,y')\rangle\}}.
\label{eq:app-conditional-tilt}
\end{equation}
The parameter satisfies $\nabla\Lambda_{t\mid G}(\eta_t)=0$ for
\[
\Lambda_{t\mid G}(\eta)
=
\sum_{a=1}^A g_{t,a}\log
\sum_{y\in\mathcal Y_{t,a}}\fc(D_t,u_a)(y)
\exp\{\langle\eta,\psi_t(u_a,y)\rangle\},
\]
and is unique on the subspace
\[
L_{t\mid G}
=
\operatorname{span}\{\psi_t(u_a,y)-\psi_t(u_a,y'):
 a=1,\ldots,A,\ y,y'\in\mathcal Y_{t,a}\}.
\]
\end{proposition}

\begin{proof}

\emph{(1) Feasibility and uniqueness.}\nopagebreak

Each conditional probability vector ranges over a simplex, so its mean ranges over the corresponding convex hull.
Taking the weighted sum gives \cref{eq:app-conditional-mean-set}, proving the feasibility condition.
The family $\gQ_{t\mid G}$ is compact and convex.
The cancellation of $g_{t,a}$ in the joint density ratio gives \cref{eq:app-conditional-kl}, which is continuous and strictly convex because all base probabilities and weights $g_{t,a}$ are positive.
Hence the constrained problem has a unique minimizer whenever feasible.

\emph{(2) Relative interior and full support.}\nopagebreak

Let $\bar Q(u_a,y)=g_{t,a}/|\mathcal Y_{t,a}|$ and $\bar m=\E_{\bar Q}[\psi_t]$.
For $u\in\operatorname{ri}(\gC_{t\mid G})$ and sufficiently small $\varepsilon\in(0,1)$,
\[
u'
=
\frac{u-\varepsilon\bar m}{1-\varepsilon}
\in\gC_{t\mid G}.
\]
If $Q'\in\gQ_{t\mid G}$ attains $u'$, then $(1-\varepsilon)Q'+\varepsilon\bar Q$ is strictly positive and attains $u$.
Conversely, a positive conditional law can attain a supporting maximum only if every response within each covariate support attains its corresponding maximum.
The supporting functional would then be constant on $\gC_{t\mid G}$, so the supporting face cannot be proper.
Thus a strictly positive feasible law exists exactly when $0\in\operatorname{ri}(\gC_{t\mid G})$.
In that case, the boundary perturbation argument in Appendix~\ref{app:proof-mean-repair} shows that the KL minimizer is also strictly positive.

\emph{(3) Exponential form and parameter uniqueness.}\nopagebreak

First-order optimality uses a separate normalization multiplier for each covariate and a shared multiplier for the global mean constraint.
This gives \cref{eq:app-conditional-tilt}.
For generic $\eta$, let $R_{t,\eta}$ denote the corresponding conditional tilt.
Differentiation gives
\[
\begin{aligned}
\nabla\Lambda_{t\mid G}(\eta)
&=
\sum_{a=1}^A g_{t,a}
\E_{R_{t,\eta}(\cdot\given u_a)}[\psi_t(u_a,Y)],\\
\nabla^2\Lambda_{t\mid G}(\eta)
&=
\sum_{a=1}^A g_{t,a}
\Cov_{R_{t,\eta}(\cdot\given u_a)}(\psi_t(u_a,Y)).
\end{aligned}
\]
The mean constraint is therefore $\nabla\Lambda_{t\mid G}(\eta_t)=0$.
If the Hessian quadratic form vanishes for $v\in L_{t\mid G}$, then $\langle v,\psi_t(u_a,y)\rangle$ is constant over $y$ at every $u_a$.
Thus $v\in L_{t\mid G}^\perp$, forcing $v=0$.
The Hessian is therefore positive definite on $L_{t\mid G}$.
Components in $L_{t\mid G}^\perp$ cancel in the separate normalizers, so $\eta_t$ may be restricted to $L_{t\mid G}$ and is unique there.
If $L_{t\mid G}=\{0\}$, feasibility makes the mean constraint redundant and the unique restricted parameter is $\eta_t=0$.
\end{proof}

\paragraph{Conditional mean-covariance repair.}
Replace $\psi_t$ by $\Psi_t$ and the target zero by $(0,\Gamma_t^\star)$.
The attainable augmented moment set is
\[
\gC'_{t\mid G}
=
\sum_{a=1}^A g_{t,a}
\operatorname{conv}\{\Psi_t(u_a,y):y\in\mathcal Y_{t,a}\}.
\]
Feasibility and finite full-support representability correspond to membership in $\gC'_{t\mid G}$ and its relative interior, respectively.
In the latter case, the conditional law is
\[
R_t^\star(y\given u_a)
\propto
\fc(D_t,u_a)(y)
\exp\!\left\{
\langle\lambda_t,\psi_t(u_a,y)\rangle
+
\langle B_t,\psi_t(u_a,y)\psi_t(u_a,y)^\top\rangle_{\mathrm F}
\right\},
\]
with normalization over $y$ separately at each $u_a$.
The same argument applies to $\Psi_t-(0,\Gamma_t^\star)$ in $\mathbb R^d\times\sS^d$, as in Appendix~\ref{app:proof-mean-cov}.
The moment constraints are global under $G_t$, rather than imposed at every covariate separately.
A single normalizer over all pairs $(u_a,y)$ would generally change $G_t$.
Under conditional repair, mean and mean-covariance repairability in Section~\ref{sec:repair} are defined with $\gC_{t\mid G}$ and $\gC'_{t\mid G}$ in place of $\gC_t$ and $\gC_t'$.

\paragraph{Randomized candidate pools.}
\label{app:randomized-candidates}
Repair is relative to the realized candidate law, which may be an empirical law obtained from a native proposal rather than the proposal itself.
For randomized pools, let $\cF_t^+$ augment $\cF_t$ with all candidate-generation randomness revealed before drawing $Z_{t+1}$.
Conditional on $\cF_t^+$, the realized candidate law, repaired law $Q_t$, and achieved moments are fixed, so the preceding conditional identities hold with $\cF_t^+$ in place of $\cF_t$.
Under exact mean repair,
\[
\E[\psi_t(Z_{t+1})\mid\cF_t^+]=0
\quad\Longrightarrow\quad
\E[\psi_t(Z_{t+1})\mid\cF_t]=0
\]
by the tower property.
Covariance identities based on realized-pool moments should likewise be interpreted conditionally on $\cF_t^+$, including $\cF_0^+$ at the initial state.
Averaging over candidate-pool randomness is then a separate application of the law of total covariance.

\subsection{Approximate Mean-Covariance and Conditional Repair}
\label{app:regularization}
\label{app:approximate-extensions}

We extend Appendix~\ref{app:proof-approximate} to the joint objective in \cref{eq:approximate-mean-cov-repair}.
Let $\gQ_t$ be either the unrestricted finite simplex or $\gQ_{t\mid G}$, and fix $\alpha,\beta>0$.
With the Euclidean and Frobenius product norm, define
$
\chi_t(z)
\coloneqq
\bigl(\psi_t(z),\sqrt{\beta}\{\psi_t(z)\psi_t(z)^\top-\Gamma_t^\star\}\bigr).
$
Then
\[
\|\E_Q[\chi_t]\|^2
=
\|\E_Q[\psi_t]\|^2
+
\beta\|\E_Q[\psi_t\psi_t^\top]-\Gamma_t^\star\|_{\mathrm F}^2.
\]
Let $d_{t,\beta}=\min_{Q\in\gQ_t}\|\E_Q[\chi_t]\|$, and let $Q_{t,\beta}^\dagger$ minimize KL among laws attaining this residual.

\begin{proposition}[Regularized joint moment repair]
\label{prop:app-joint-regularization}
The minimizer $Q_{t,\alpha,\beta}$ exists, is unique, and is positive on the support of $q_t$.
It satisfies
\begin{equation}
d_{t,\beta}^2
\le
\|\E_{Q_{t,\alpha,\beta}}[\chi_t]\|^2
\le
 d_{t,\beta}^2+2\alpha\KL[Q_{t,\beta}^\dagger\Vert q_t],
\label{eq:app-joint-residual-bound}
\end{equation}
and $Q_{t,\alpha,\beta}\to Q_{t,\beta}^\dagger$ as $\alpha\downarrow0$ with $\beta$ fixed.
Let $m=\E_{Q_{t,\alpha,\beta}}[\psi_t]$ and $E_2=\E_{Q_{t,\alpha,\beta}}[\psi_t\psi_t^\top]-\Gamma_t^\star$.
The unrestricted optimizer has the form
\begin{equation}
Q_{t,\alpha,\beta}(w_k)
\propto
q_t(w_k)
\exp\!\left\{
-\frac{\langle m,\psi_t(w_k)\rangle
+\beta\langle E_2,\psi_t(w_k)\psi_t(w_k)^\top\rangle_{\mathrm F}}
{\alpha}
\right\}.
\label{eq:app-joint-regularized-tilt}
\end{equation}
For conditional repair, the same exponent is normalized separately over responses at each covariate, preserving $G_t$.
\end{proposition}

\begin{proof}

\emph{(1) Existence, residual bound, and convergence.}

The compactness and strict-convexity arguments in Appendix~\ref{app:proof-approximate} apply to $\chi_t$ on either family $\gQ_t$.
They give unique minimizers $Q_{t,\alpha,\beta}$ and $Q_{t,\beta}^\dagger$.
Optimality gives
\[
\frac12\|\E_{Q_{t,\alpha,\beta}}[\chi_t]\|^2
+
\alpha\KL[Q_{t,\alpha,\beta}\Vert q_t]
\le
\frac12d_{t,\beta}^2
+
\alpha\KL[Q_{t,\beta}^\dagger\Vert q_t].
\]
Since $\|\E_{Q_{t,\alpha,\beta}}[\chi_t]\|\ge d_{t,\beta}$, this proves \cref{eq:app-joint-residual-bound} and gives
\[
\KL[Q_{t,\alpha,\beta}\Vert q_t]
\le
\KL[Q_{t,\beta}^\dagger\Vert q_t].
\]
The same compactness and continuity argument proves convergence to $Q_{t,\beta}^\dagger$ as in Appendix~\ref{app:proof-approximate}.

\emph{(2) Full support.}

If the minimizer has a zero coordinate, consider $Q_\varepsilon=(1-\varepsilon)Q_{t,\alpha,\beta}+\varepsilon q_t\in\gQ_t$.
The moment penalty changes by $O(\varepsilon)$.
The total change in the objective is therefore
\[
\alpha\varepsilon\log\varepsilon
\left(\sum_{w:Q_{t,\alpha,\beta}(w)=0}q_t(w)\right)
+
O(\varepsilon)
<0
\]
for sufficiently small $\varepsilon>0$, contradicting optimality.

\emph{(3) Exponential form.}

For unrestricted repair, first-order optimality gives a scalar $c$ such that
\[
\langle m,\psi_t(w_k)\rangle
+
\beta\langle E_2,\psi_t(w_k)\psi_t(w_k)^\top\rangle_{\mathrm F}
+
\alpha\left(1+\log\frac{Q_{t,\alpha,\beta}(w_k)}{q_t(w_k)}\right)
=
 c.
\]
Rearranging and normalizing gives \cref{eq:app-joint-regularized-tilt}.
For conditional repair, differentiation with respect to $R(y\given u_a)$ multiplies both the moment and KL derivatives by $g_{t,a}$.
Dividing by $g_{t,a}>0$ gives the same exponent with a separate normalizer at each covariate.
The moments $m$ and $E_2$ remain global moments of the joint law.
\end{proof}

For mean repair alone, the same argument gives
\[
Q_{t,\alpha}(w_k)
\propto
q_t(w_k)\exp\!\left\{
-\frac{\langle\E_{Q_{t,\alpha}}[\psi_t],\psi_t(w_k)\rangle}{\alpha}
\right\}.
\]
The residual bound and convergence in Appendix~\ref{app:proof-approximate} also hold over $\gQ_{t\mid G}$, using its minimum residual and KL-minimizing law.
For joint repair, the achieved covariance satisfies
\begin{equation}
\begin{aligned}
\Cov_{Q_{t,\alpha,\beta}}(\psi_t)-\Gamma_t^\star
&=
 E_2-mm^\top,\\
\|\Cov_{Q_{t,\alpha,\beta}}(\psi_t)-\Gamma_t^\star\|_{\mathrm F}
&\le
\|E_2\|_{\mathrm F}+\|m\|^2.
\end{aligned}
\label{eq:app-centered-covariance-residual}
\end{equation}
The bound follows from $\|mm^\top\|_{\mathrm F}=\|m\|^2$.
This centered covariance, not the uncentered second moment, enters $S_{n,H}$.
In contrast, covariance projection in Appendix~\ref{app:projection} retains the zero-mean constraint and first changes the covariance target.

\subsection{A General-Support Extension}
\label{app:general-support}

The response identity of Lemma~\ref{lem:response} does not require finite support.
For the KL representation, we give a sufficient extension for bounded responses.

\begin{proposition}[General-support mean repair]
\label{prop:app-general-support}
Suppose $\psi_t$ is measurable and essentially bounded under $q_t$.
Let $\gC_t$ be the closed convex hull of its $q_t$-essential range, and let $L_t$ be the linear space parallel to its affine hull.
If $0\in\operatorname{ri}(\gC_t)$, there exists a unique $\eta_t\in L_t$ such that
\[
\frac{\dd Q_t^\star}{\dd q_t}(z)
=
\exp\{\langle\eta_t,\psi_t(z)\rangle-\Lambda_t(\eta_t)\},
\quad \text{where} \quad
\Lambda_t(\eta)
=
\log\int e^{\langle\eta,\psi_t(z)\rangle}\,q_t(\dd z),
\]
with $\E_{Q_t^\star}[\psi_t]=0$, and $Q_t^\star$ uniquely minimizes $\KL[Q\Vert q_t]$ over all $Q\ll q_t$ satisfying $\E_Q[\psi_t]=0$.
\end{proposition}

\begin{proof}

\emph{(1) Existence of a finite parameter.}

Since zero belongs to the affine hull, $\psi_t(z)\in L_t$ almost surely under $q_t$.
If $L_t=\{0\}$, then $\psi_t=0$ almost surely, $\eta_t=0$, and $Q_t^\star=q_t$.
Otherwise, choose $M>0$ with $\|\psi_t\|\le M$ almost surely and $\delta>0$ such that the radius-$\delta$ ball in $L_t$ is contained in $\gC_t$.
For each unit $v\in L_t$, $\delta v\in\gC_t$.
Hence the essential-range definition gives $q_t\{\langle v,\psi_t\rangle>\delta/2\}>0$.
Choose a finite $\delta/(4M)$-net $\{v_j\}_{j=1}^J$ of the unit sphere and set
\[
c
=
\min_{1\le j\le J}
q_t\{\langle v_j,\psi_t\rangle>\delta/2\}
>0.
\]
For any unit $v$, a net point $v_j$ satisfies $|\langle v-v_j,\psi_t\rangle|\le\delta/4$ almost surely.
Hence
\[
q_t\{\langle v,\psi_t\rangle>\delta/4\}\ge c,
\qquad
\Lambda_t(rv)\ge r\delta/4+\log c
\quad (r>0).
\]
This lower bound is uniform over unit $v$.
Thus $\Lambda_t$ is coercive on $L_t$ and, being continuous by boundedness, attains a finite minimum $\eta_t$ there.

\emph{(2) Stationarity and parameter uniqueness.}

Let $Q_{t,\eta}$ denote the normalized tilt at $\eta$.
Boundedness permits differentiation under the integral, giving
\[
\nabla\Lambda_t(\eta)=\E_{Q_{t,\eta}}[\psi_t],
\qquad
\nabla^2\Lambda_t(\eta)=\Cov_{Q_{t,\eta}}(\psi_t).
\]
The gradient belongs to $L_t$, so restricted stationarity gives $\nabla\Lambda_t(\eta_t)=0$.
For nonzero $v\in L_t$, the projection $\langle v,\psi_t\rangle$ cannot be constant on the essential range, since otherwise $v\in L_t^\perp$.
Because $Q_{t,\eta}$ and $q_t$ are equivalent, the Hessian quadratic form is therefore strictly positive along every nonzero $v\in L_t$.
Therefore $\Lambda_t$ is strictly convex on $L_t$, proving uniqueness of $\eta_t$.

\emph{(3) KL minimality.}

For any feasible $Q\ll q_t$ of finite KL, the bounded log density ratio gives
\[
\begin{aligned}
\KL[Q\Vert q_t]
&=
\KL[Q\Vert Q_t^\star]
+
\E_Q\!\left[\log\frac{\dd Q_t^\star}{\dd q_t}\right]\\
&=
\KL[Q\Vert Q_t^\star]-\Lambda_t(\eta_t)\\
&=
\KL[Q\Vert Q_t^\star]+\KL[Q_t^\star\Vert q_t].
\end{aligned}
\]
Thus $Q_t^\star$ is the unique KL minimizer.
Laws of infinite KL cannot improve its finite objective.
\end{proof}

The mean-covariance analogue follows by applying the argument to $\Psi_t-(0,\Gamma_t^\star)$ in $\mathbb R^d\times\sS^d$ under the corresponding relative-interior condition.
The finite-support boundary criterion does not extend in general.
For example, if $q_t$ is uniform on $(0,1)$ and $\psi_t(z)=z$, zero lies in the closed response hull but no law $Q\ll q_t$ has zero mean.
For unbounded responses, existence of a finite tilt requires additional exponential-integrability and dual-attainment assumptions.

\section{Gaussian Limits and Covariance Decomposition}
\label{app:gaussian}
\label{app:martingale-clt}

We use the selected continuation law and the notation of Section~\ref{sec:uncertainty}.
For asymptotic statements, $n$ indexes the initial contexts, and the dependence of $\theta_t$, $\psi_t$, $\Gamma_t$, and $\cF_t$ on $n$ is suppressed.
A CLT conditional on a fixed observed context or realized initial pool requires its assumptions under that conditional law, not merely after averaging over this information.

\subsection{Proof of Theorem~\ref{thm:martingale-clt}}
\label{app:proof-gaussian}

\begin{proof}
Let $X_{n,t+1}=\psi_t(Z_{t+1})/\{r_n(n+t+1)\}$.
Exact mean repair gives
\[
\E[X_{n,t+1}\mid\cF_t]=0,
\qquad
\E[X_{n,t+1}X_{n,t+1}^\top\mid\cF_t]
=
\frac{\Gamma_t}{r_n^2(n+t+1)^2}.
\]
The conditional Lindeberg assumption means that, for every $\varepsilon>0$,
\begin{equation}
\sum_{t=0}^{\infty}
\E\!\left[
\|X_{n,t+1}\|^2
\mathbf 1\{\|X_{n,t+1}\|>\varepsilon\}
\mid\cF_t
\right]
\xrightarrow{p}0.
\label{eq:app-infinite-lindeberg}
\end{equation}
By Lemma~\ref{lem:response} and the assumed $L^2$ convergence,
\[
\sum_{t=0}^{\infty}X_{n,t+1}
=
\frac{\theta_\infty^Q-\theta_0}{r_n}
\quad\text{in }L^2,
\qquad
\sum_{t=0}^{\infty}\E\|X_{n,t+1}\|^2
=
\frac{\E\|\theta_\infty^Q-\theta_0\|^2}{r_n^2}
<\infty.
\]
The second identity follows from martingale-increment orthogonality.

For each $n$, choose a deterministic integer $m_n\ge n$ such that
$\sum_{t=m_n}^{\infty}\E\|X_{n,t+1}\|^2\le n^{-2}$.
The preceding summability makes this possible, and orthogonality gives
\[
\E\left\|\sum_{t=m_n}^{\infty}X_{n,t+1}\right\|^2
\le n^{-2}.
\]
The omitted predictable covariance is positive semidefinite.
Its expected trace is at most $n^{-2}$, so its operator norm also converges to zero in probability.
Consequently, \cref{eq:asymptotic-quadratic-variation} implies
\[
\sum_{t=0}^{m_n-1}
\E[X_{n,t+1}X_{n,t+1}^\top\mid\cF_t]
\xrightarrow{p}\Omega_\infty.
\]
The truncated array also satisfies \cref{eq:app-infinite-lindeberg}, since its Lindeberg sum is bounded by the full sum.

For fixed $v\ne0$, the projected array has predictable variance converging to $v^\top\Omega_\infty v$.
Its Lindeberg condition follows from
\[
\begin{aligned}
&\sum_{t=0}^{m_n-1}
\E\!\left[
(v^\top X_{n,t+1})^2
\mathbf 1\{|v^\top X_{n,t+1}|>\varepsilon\}
\mid\cF_t
\right]\\
&\qquad\le
\|v\|^2\sum_{t=0}^{m_n-1}
\E\!\left[
\|X_{n,t+1}\|^2
\mathbf 1\{\|X_{n,t+1}\|>\varepsilon/\|v\|\}
\mid\cF_t
\right]
\xrightarrow{p}0.
\end{aligned}
\]
If $v^\top\Omega_\infty v>0$, the scalar martingale-array CLT gives the corresponding normal limit~\citep{hall1980martingale}.
If $v^\top\Omega_\infty v=0$, write
$V_n(v)=\sum_{t=0}^{m_n-1}\E[(v^\top X_{n,t+1})^2\mid\cF_t]$.
Retaining only increments whose accumulated predictable variance, including that increment, is at most $a>0$ gives a martingale sum with second moment at most $a$.
It agrees with the original sum when $V_n(v)\le a$, so
\[
\Pr\!\left\{\left|\sum_{t=0}^{m_n-1}v^\top X_{n,t+1}\right|>\varepsilon\right\}
\le
\Pr\{V_n(v)>a\}+\frac{a}{\varepsilon^2}.
\]
Taking $n\to\infty$ and then $a\downarrow0$ proves convergence to zero in this case.
The case $v=0$ is immediate.
Thus Cram\'er--Wold gives
\[
\sum_{t=0}^{m_n-1}X_{n,t+1}
\xrightarrow{d}\mathcal N(0,\Omega_\infty).
\]
The omitted tail converges to zero in $L^2$, so Slutsky's theorem proves \cref{eq:martingale-clt}.
\end{proof}

Integral comparison gives $(n+1)^{-1}\le r_n^2\le n^{-1}$, hence $nr_n^2\to1$.
This identifies the normalization scale but does not establish the quadratic-variation or Lindeberg assumptions.

\subsection{Finite-Horizon Gaussian Approximation and ACE}
\label{app:finite-clt}

Consider a scalar readout with deterministic finite horizons $H_n\to\infty$.
For each $n$, assume exact mean repair through $H_n$, square integrability of $\theta_0$ and increments, and $0<S_{n,H_n}<\infty$ almost surely.

\begin{proposition}[Finite-horizon martingale CLT]
\label{prop:app-finite-clt}
Suppose
\begin{equation}
\frac{1}{S_{n,H_n}}
\sum_{t=0}^{H_n-1}\frac{\Gamma_t}{(n+t+1)^2}
\xrightarrow{p}1,
\label{eq:app-finite-variation}
\end{equation}
and, for every $\varepsilon>0$,
\begin{equation}
\frac{1}{S_{n,H_n}}
\sum_{t=0}^{H_n-1}\frac{1}{(n+t+1)^2}
\E\!\left[
\psi_t(Z_{t+1})^2
\mathbf 1\!\left\{
|\psi_t(Z_{t+1})|>\varepsilon(n+t+1)\sqrt{S_{n,H_n}}
\right\}
\mid\cF_t
\right]
\xrightarrow{p}0.
\label{eq:app-finite-lindeberg}
\end{equation}
Then $S_{n,H_n}^{-1/2}(\theta_{H_n}-\theta_0)\xrightarrow{d}\mathcal N(0,1)$.
\end{proposition}

\begin{proof}
Let $X_{n,t+1}=\psi_t(Z_{t+1})/\{(n+t+1)\sqrt{S_{n,H_n}}\}$ for $0\le t<H_n$.
Since $S_{n,H_n}$ is $\cF_0$-measurable, its definition and exact repair give
\[
\E\!\left[\sum_{t=0}^{H_n-1}X_{n,t+1}^2\mid\cF_0\right]
=
\frac{1}{S_{n,H_n}}
\sum_{t=0}^{H_n-1}
\frac{\E[\Gamma_t\mid\cF_0]}{(n+t+1)^2}
=1.
\]
The normalized increments are square integrable, and exact repair gives $\E[X_{n,t+1}\mid\cF_t]=0$.
Their predictable variance and Lindeberg sums are precisely \cref{eq:app-finite-variation,eq:app-finite-lindeberg}.
The scalar martingale-array CLT~\citep{hall1980martingale} applies, and telescoping identifies their sum with $S_{n,H_n}^{-1/2}(\theta_{H_n}-\theta_0)$.
\end{proof}

The predictable variance sum in \cref{eq:app-finite-variation} is random, whereas $S_{n,H_n}$ is its conditional expectation given $\cF_0$.
This expectation identity alone does not imply the concentration or Lindeberg conditions.

\paragraph{Estimated covariance.}
Under Proposition~\ref{prop:app-finite-clt}, suppose $\Gamma_0>0$ and let $\widehat\kappa_{n,H_n}>0$ be the ACE prediction from the initial information.
Set $\kappa_{n,H_n}=S_{n,H_n}/(r_{n,H_n}^2\Gamma_0)$ and $\widehat S_{n,H_n}=r_{n,H_n}^2\Gamma_0\widehat\kappa_{n,H_n}$.
If $\widehat\kappa_{n,H_n}/\kappa_{n,H_n}\xrightarrow{p}1$, then Slutsky's theorem gives
\[
\frac{\theta_{H_n}-\theta_0}{\sqrt{\widehat S_{n,H_n}}}
=
\left(\frac{S_{n,H_n}}{\widehat S_{n,H_n}}\right)^{1/2}
\frac{\theta_{H_n}-\theta_0}{\sqrt{S_{n,H_n}}}
\xrightarrow{d}\mathcal N(0,1).
\]
The condition $\log\widehat\kappa_{n,H_n}-\log\kappa_{n,H_n}\xrightarrow{p}0$ also suffices by continuity of the exponential function.
This relative accuracy is an additional condition on ACE, not a consequence of coherence repair or rollout supervision alone.
The Gaussian approximation characterizes uncertainty under the selected continuation law rather than providing coverage guarantees under $\mathbb P_{\rm data}$.

\paragraph{Limits of current-response information.}
\label{app:current-response-separation}
For fixed $n$, let $\theta_0=0$, $Q_t=q_t=\tfrac12\delta_{\theta_t-1}+\tfrac12\delta_{\theta_t+1}$, and define the readout update by $\theta_{t+1}=\theta_t+c_t(Z_{t+1}-\theta_t)/(n+t+1)$.
The choices $c_t=1$ for all $t$, and $c_0=1$ with $c_t=2$ for $t\ge1$, define two frozen forecasters with identical initial laws and response maps.
Both are exactly coherent with $\Gamma_t=c_t^2$, but for $H\ge2$,
\[
S_{n,H}^{(1)}=r_{n,H}^2,
\qquad
S_{n,H}^{(2)}-S_{n,H}^{(1)}
=
3\sum_{t=1}^{H-1}(n+t+1)^{-2}>0.
\]
Both processes are $L^2$-bounded since $\sup_H\E[\theta_H^2]\le4r_n^2$.
Thus current responses do not identify future covariance uniformly over frozen forecasters, although they may support useful prediction within a specified model and continuation regime.

\subsection{Terminal Readout and Covariance Decomposition}
\label{app:limit}
\label{app:terminal-covariance}

\begin{proposition}[Terminal covariance under exact repair]
\label{prop:app-terminal-covariance}
Suppose exact mean repair is applied at every step and $\sup_{t\ge0}\E\|\theta_t\|^2<\infty$.
Then $\theta_t\to\theta_\infty^Q$ almost surely and in $L^2$, with $\E[\theta_\infty^Q\mid\cF_t]=\theta_t$.
For every finite $H$,
\begin{equation}
\begin{aligned}
\Cov(\theta_\infty^Q\mid\cF_0)
&=
\sum_{t=0}^{\infty}\frac{\E[\Gamma_t\mid\cF_0]}{(n+t+1)^2}\\
&=
S_{n,H}+\E[\Cov(\theta_\infty^Q\mid\cF_H)\mid\cF_0],
\end{aligned}
\label{eq:app-terminal-decomposition}
\end{equation}
and
\begin{equation}
\E[\Cov(\theta_\infty^Q\mid\cF_H)\mid\cF_0]
=
\sum_{t=H}^{\infty}\frac{\E[\Gamma_t\mid\cF_0]}{(n+t+1)^2}.
\label{eq:app-terminal-tail}
\end{equation}
\end{proposition}

\begin{proof}

Exact repair makes $(\theta_t)$ a martingale by Lemma~\ref{lem:response}.
The $L^2$ martingale convergence theorem gives almost-sure and $L^2$ convergence~\citep{doob1953}.
For fixed $t$, contractivity of conditional expectation yields
\[
\theta_t
=
\E[\theta_j\mid\cF_t]
\longrightarrow
\E[\theta_\infty^Q\mid\cF_t]
\quad\text{in }L^2
\qquad(j\to\infty).
\]
Hence $\E[\theta_\infty^Q\mid\cF_t]=\theta_t$.

For each fixed $v\in\mathbb R^d$, the orthogonality argument in Appendix~\ref{app:proof-finite} gives
\[
\begin{aligned}
\sum_{t=0}^{H-1}
\frac{\E[v^\top\Gamma_t v\mid\cF_0]}{(n+t+1)^2}
&=
\E[(v^\top(\theta_H-\theta_0))^2\mid\cF_0]\\
&\longrightarrow
\E[(v^\top(\theta_\infty^Q-\theta_0))^2\mid\cF_0]
\quad\text{in }L^1.
\end{aligned}
\]
The left side is nondecreasing in $H$, so uniqueness of limits in probability identifies its almost-sure limit with $\Var(v^\top\theta_\infty^Q\mid\cF_0)$.
Taking $v$ to be basis vectors and their pairwise sums proves the first equality in \cref{eq:app-terminal-decomposition}.
The trace series has finite expectation by $L^2$ boundedness, and positive semidefiniteness gives absolute convergence of each off-diagonal series.

Since $\E[\theta_\infty^Q\mid\cF_H]=\theta_H$, conditional total covariance gives
\[
\Cov(\theta_\infty^Q\mid\cF_0)
=
\Cov(\theta_H\mid\cF_0)
+
\E[\Cov(\theta_\infty^Q\mid\cF_H)\mid\cF_0].
\]
The finite-horizon orthogonality identity gives $\Cov(\theta_H\mid\cF_0)=S_{n,H}$.
Subtracting this finite sum proves \cref{eq:app-terminal-tail}.
\end{proof}

\paragraph{Finite-horizon and terminal approximation.}
\Cref{prop:app-terminal-covariance} gives the readout-level martingale posterior interpretation in Section~\ref{sec:uncertainty}.
For scalar readouts, the remaining variance in \cref{eq:app-terminal-tail} equals
\[
\E[(\theta_\infty^Q-\theta_H)^2\mid\cF_0]
=
\E[\Var(\theta_\infty^Q\mid\cF_H)\mid\cF_0].
\]
If $S_{n,H_n}>0$ and
\[
\frac{\E[(\theta_\infty^Q-\theta_{H_n})^2\mid\cF_0]}{S_{n,H_n}}
\xrightarrow{p}0,
\]
then conditional Markov's inequality gives, for every $\varepsilon>0$,
\[
\Pr\!\left\{
\frac{|\theta_\infty^Q-\theta_{H_n}|}{\sqrt{S_{n,H_n}}}>\varepsilon
\right\}
\le
\E\!\left[
\min\!\left\{1,
\frac{\E[(\theta_\infty^Q-\theta_{H_n})^2\mid\cF_0]}
{\varepsilon^2 S_{n,H_n}}
\right\}\right]
\longrightarrow0.
\]
The last convergence follows because the integrand is bounded and converges to zero in probability.
Thus the finite-horizon CLT also applies to $\theta_\infty^Q$ by Slutsky's theorem when its hypotheses hold.
This relative tail condition is additional to $L^2$ convergence for each fixed $n$.

\subsection{Covariance Decomposition under Approximate Repair}
\label{app:approximate-repair}
\label{app:residual-covariance}

Fix $H<\infty$ and assume $\theta_0$ and $\psi_t(Z_{t+1})$, $0\le t<H$, are square integrable under the selected law.
With the achieved moments $b_t=\E_{Q_t}[\psi_t]$ and $\Gamma_t=\Cov_{Q_t}(\psi_t)$, define
\[
A_{n,H}
=
\sum_{t=0}^{H-1}\frac{b_t}{n+t+1},
\qquad
M_{n,H}
=
\sum_{t=0}^{H-1}\frac{\psi_t(Z_{t+1})-b_t}{n+t+1}.
\]

\begin{proposition}[Finite-horizon decomposition with residual drift]
\label{prop:app-residual-covariance}
The readout satisfies $\theta_H-\theta_0=A_{n,H}+M_{n,H}$, with
\[
\E[M_{n,H}\mid\cF_0]=0,
\qquad
\Cov(M_{n,H}\mid\cF_0)=S_{n,H}.
\]
Consequently, $\E[\theta_H\mid\cF_0]=\theta_0+\E[A_{n,H}\mid\cF_0]$ and
\begin{equation}
\begin{aligned}
\Cov(\theta_H\mid\cF_0)
={}&
S_{n,H}+\Cov(A_{n,H}\mid\cF_0)\\
&+
\Cov(M_{n,H},A_{n,H}\mid\cF_0)
+
\Cov(A_{n,H},M_{n,H}\mid\cF_0).
\end{aligned}
\label{eq:app-residual-covariance}
\end{equation}
Moreover,
\begin{equation}
\begin{aligned}
\|\Cov(\theta_H\mid\cF_0)-S_{n,H}\|_{\mathrm{op}}
\le{}&
\|\Cov(A_{n,H}\mid\cF_0)\|_{\mathrm{op}}\\
&+
2\sqrt{\|S_{n,H}\|_{\mathrm{op}}
\|\Cov(A_{n,H}\mid\cF_0)\|_{\mathrm{op}}}.
\end{aligned}
\label{eq:app-covariance-perturbation}
\end{equation}
\end{proposition}

\begin{proof}

Conditional Jensen's inequality makes $b_t$ and the centered increments square integrable.
Summing Lemma~\ref{lem:response} gives $\theta_H-\theta_0=A_{n,H}+M_{n,H}$.
Each summand of $M_{n,H}$ has conditional mean zero and conditional covariance $\Gamma_t/(n+t+1)^2$.
The orthogonality argument in Appendix~\ref{app:proof-finite} gives its stated mean and covariance.
Taking the conditional mean and expanding the covariance of $A_{n,H}+M_{n,H}$ proves \cref{eq:app-residual-covariance}.

For unit vectors $u,v$, conditional Cauchy--Schwarz gives
\[
\begin{aligned}
|u^\top\Cov(M_{n,H},A_{n,H}\mid\cF_0)v|
&\le
\sqrt{u^\top S_{n,H}u}\,
\sqrt{v^\top\Cov(A_{n,H}\mid\cF_0)v}\\
&\le
\sqrt{\|S_{n,H}\|_{\mathrm{op}}
\|\Cov(A_{n,H}\mid\cF_0)\|_{\mathrm{op}}}.
\end{aligned}
\]
Taking the supremum over $u,v$ bounds either cross-covariance in operator norm.
The triangle inequality in \cref{eq:app-residual-covariance} proves \cref{eq:app-covariance-perturbation}.
\end{proof}

Later drift may depend on earlier centered increments, so the cross terms need not vanish and residual drift need not increase endpoint covariance.
Conditional Minkowski's inequality also gives
\[
\left\{\E[\|A_{n,H}\|^2\mid\cF_0]\right\}^{1/2}
\le
\sum_{t=0}^{H-1}
\frac{\{\E[\|b_t\|^2\mid\cF_0]\}^{1/2}}{n+t+1}.
\]
Its squared left side bounds both $\|\E[A_{n,H}\mid\cF_0]\|^2$ and $\|\Cov(A_{n,H}\mid\cF_0)\|_{\mathrm{op}}$.

\paragraph{Gaussian approximation with residual drift.}
For scalar readouts and horizons $H_n\to\infty$, assume the preceding square-integrability conditions for each $n$ and $S_{n,H_n}>0$.
Suppose \cref{eq:app-finite-variation,eq:app-finite-lindeberg} hold with $\psi_t(Z_{t+1})$ replaced by $\psi_t(Z_{t+1})-b_t$.
Then $M_{n,H_n}/\sqrt{S_{n,H_n}}\xrightarrow{d}\mathcal N(0,1)$ by the same martingale-array argument.
If additionally
\[
\frac{\E[A_{n,H_n}^2\mid\cF_0]}{S_{n,H_n}}
\xrightarrow{p}0,
\]
then the conditional Markov argument above gives $A_{n,H_n}/\sqrt{S_{n,H_n}}\xrightarrow{p}0$.
Slutsky's theorem yields
\[
\frac{\theta_{H_n}-\theta_0}{\sqrt{S_{n,H_n}}}
=
\frac{M_{n,H_n}+A_{n,H_n}}{\sqrt{S_{n,H_n}}}
\xrightarrow{d}\mathcal N(0,1).
\]
Relative consistency of the ACE estimate permits replacing $S_{n,H_n}$ by $\widehat S_{n,H_n}$ as in Appendix~\ref{app:finite-clt}.
A small drift covariance alone controls the variance discrepancy but not the centering error, and a small current residual $b_0$ does not control the accumulated drift.

\begingroup
\subsection{Distributional Bounds and Limiting Laws under Residual Drift}
\label{app:distributional}

\paragraph{Residual drift and finite-horizon distributional discrepancy.}
The decomposition in \Cref{prop:app-residual-covariance} also controls the distance between endpoint distributions.
For a scalar readout, write $Y_{n,H}:=\theta_H-A_{n,H}=\theta_0+M_{n,H}$ and define
$\Pi_H:=\mathcal L(\theta_H\mid\cF_0)$ and
$\widetilde\Pi_H:=\mathcal L(Y_{n,H}\mid\cF_0)$.
The latter is the law of the drift-compensated readout along the same selected-law continuations.
\Cref{prop:drift-wasserstein} proves \Cref{cor:drift-wasserstein} for a scalar readout.

\begin{proposition}[Residual-drift Wasserstein bounds]
\label{prop:drift-wasserstein}
Suppose $\theta_H$ and $A_{n,H}$ have finite conditional second moments.
Then, almost surely with respect to the initial context,
\begin{equation}
\begin{aligned}
W_2(\Pi_H,\widetilde\Pi_H)
&\le\bigl\{\E[A_{n,H}^2\mid\cF_0]\bigr\}^{1/2},\\
W_1(\Pi_H,\widetilde\Pi_H)
&\le\E[|A_{n,H}|\mid\cF_0]
\le\sum_{t=0}^{H-1}\frac{\E[|b_t|\mid\cF_0]}{n+t+1}.
\end{aligned}
\label{eq:drift-wasserstein-app}
\end{equation}
For vector readouts the same statements hold with Euclidean norms.
\end{proposition}

\begin{proof}
Conditionally on $\cF_0$, the two variables $\theta_H$ and $Y_{n,H}$ are defined on the same probability space and hence specify an admissible coupling of $\Pi_H$ and $\widetilde\Pi_H$.
Their pathwise difference is $\theta_H-Y_{n,H}=A_{n,H}$.
Consequently, for $p=1,2$,
\[
W_p^p(\Pi_H,\widetilde\Pi_H)
\le\E[|\theta_H-Y_{n,H}|^p\mid\cF_0]
=\E[|A_{n,H}|^p\mid\cF_0].
\]
The last inequality in \cref{eq:drift-wasserstein-app} follows from the triangle inequality applied to $A_{n,H}=\sum_{t<H}b_t/(n+t+1)$ and conditional expectation.
Replacing the absolute value with the Euclidean norm gives the vector case.
\end{proof}

\begin{corollary}[Fallback-count bound]
\label{cor:fallback-count}
Let $I_t$ indicate a fallback step, with $b_t=0$ whenever $I_t=0$, and let $N_{\mathrm{fb},H}=\sum_{t<H}I_t$.
If $|b_t|/(n+t+1)\le\varepsilon I_t$ almost surely for some nonnegative constant $\varepsilon$ (or an $\cF_0$-measurable bound), then
\begin{equation}
W_1(\Pi_H,\widetilde\Pi_H)
\le\varepsilon\,\E[N_{\mathrm{fb},H}\mid\cF_0],
\qquad
W_2(\Pi_H,\widetilde\Pi_H)
\le\varepsilon\bigl\{\E[N_{\mathrm{fb},H}^2\mid\cF_0]\bigr\}^{1/2}.
\label{eq:fallback-count}
\end{equation}
If each path terminates after $T$ steps and at least $K$ of them are repaired, both distances are at most $\varepsilon(T-K)$.
\end{corollary}

\begin{proof}
Since exactly repaired steps have zero achieved conditional drift,
$|A_{n,H}|\le\sum_{t<H}|b_t|/(n+t+1)\le\varepsilon N_{\mathrm{fb},H}$ pathwise.
Apply \Cref{prop:drift-wasserstein} and the corresponding $L^2$ bound.
For the last assertion use $N_{\mathrm{fb},H}\le T-K$ pathwise.
\end{proof}

The distribution $\widetilde\Pi_H$ is the associated drift-compensated law, not an independently simulated all-exact-repair continuation.
The squared conditional mean shift $\{\E[A_{n,H}\mid\cF_0]\}^2$ is in general smaller than $\E[A_{n,H}^2\mid\cF_0]$ because it excludes pathwise drift variation.
Consequently, finite-horizon mean-drift reductions cannot be used as numerical reductions in \cref{eq:drift-wasserstein-app} without estimating the residual-drift second moment itself.

\paragraph{Finite-to-terminal Wasserstein approximation.}
The same decomposition quantifies which continuation effects remain beyond a finite horizon.
Define the conditional variance of a one-step readout increment by
$g_t:=\Gamma_t/(n+t+1)^2$ in the scalar setting.

\begin{proposition}[Finite-to-terminal distributional bound]
\label{prop:terminal-wasserstein}
Suppose $A_{n,H}$ converges conditionally in $L^2$ to $A_{n,\infty}$ and
$\sum_{t\ge0}\E[g_t\mid\cF_0]<\infty$ almost surely.
Then $M_{n,H}$ converges conditionally in $L^2$ to a centered martingale limit $M_{n,\infty}$, and
\[
\theta_\infty^Q=\theta_0+M_{n,\infty}+A_{n,\infty},\qquad
\Pi_\infty^Q=\mathcal L(\theta_\infty^Q\mid\cF_0),\qquad
\E[\theta_\infty^Q\mid\cF_0]=\theta_0+\E[A_{n,\infty}\mid\cF_0].
\]
For every $H$,
\begin{equation}
\begin{aligned}
W_2(\Pi_H,\Pi_\infty^Q)
\le{}&\bigl\{\E[(A_{n,\infty}-A_{n,H})^2\mid\cF_0]\bigr\}^{1/2}\\
&+\left\{\sum_{t=H}^{\infty}\E[g_t\mid\cF_0]\right\}^{1/2}.
\end{aligned}
\label{eq:terminal-wasserstein}
\end{equation}
Under exact repair $A_{n,H}=0$ at every horizon, leaving only the centered-variation tail.
\end{proposition}

\begin{proof}
Write $\xi_{t+1}:=(\psi_t(Z_{t+1})-b_t)/(n+t+1)$, so that $M_{n,H}=\sum_{t<H}\xi_{t+1}$.
These increments have zero conditional mean given the information available before the selected draw, and hence are conditionally orthogonal at distinct steps.
Thus, for $J>H$,
\[
\E[(M_{n,J}-M_{n,H})^2\mid\cF_0]
=\sum_{t=H}^{J-1}\E[g_t\mid\cF_0].
\]
The summability assumption makes $(M_{n,H})_H$ conditionally $L^2$-Cauchy, giving its centered limit $M_{n,\infty}$ and
\[
\E[(M_{n,\infty}-M_{n,H})^2\mid\cF_0]
=\sum_{t=H}^{\infty}\E[g_t\mid\cF_0].
\]
The assumed conditional $L^2$ convergence of $A_{n,H}$ then yields the stated representation of $\theta_\infty^Q$ and its conditional mean.
Coupling $\theta_H$ and $\theta_\infty^Q$ on their common continuation gives
$W_2(\Pi_H,\Pi_\infty^Q)\le\|\theta_\infty^Q-\theta_H\|_{L^2(\cdot\mid\cF_0)}$.
The conditional Minkowski inequality applied to the drift and martingale tails proves \cref{eq:terminal-wasserstein}.
\end{proof}

The step weight in the preceding statements is $(n+t+1)^{-1}$, as defined in \Cref{def:in-context-influence}.
The LLM reasoning-block experiment of Appendix~\ref{app:llm-uncertainty} sets $n=0$, so the corresponding expressions use the weight $(t+1)^{-1}$, or equivalently the directly measured conditional readout increments and their conditional variances.
The representation of $\Pi_\infty^Q$ characterizes the selected readout law. It does not assert a universal parametric density for arbitrary frozen forecasters.

\paragraph{An exactly solvable frozen-forecaster example.}
We consider a frozen-forecaster example in which the limiting distributions under full and partial repair admit explicit characterizations.
Fix $\alpha,\beta>0$, $\tau=\alpha+\beta$, and $\lambda\in(0,1)$.
Let $S_t=\sum_{j=1}^t Z_j$ and define $m_t=(\alpha+S_t)/(\tau+t)$ and the frozen readout $\theta_t=\lambda+(1-\lambda)m_t$.
The native next-imputation probability is $\theta_t$, whereas exact mean repair makes it $m_t$.
The symbols $\alpha$, $\beta$, $\lambda$, $K$, $S_t$, $m_t$, and $r_t$ are local to this example.

\begin{proposition}[Exact limiting law and repair-schedule discrepancy]
\label{prop:beta-wasserstein}
Under all-step exact repair, the limiting readout has law
\[
\Pi_\infty^\star
=\mathcal L\{\lambda+(1-\lambda)B\},
\qquad B\sim\operatorname{Beta}(\alpha,\beta).
\]
For a deterministic repair schedule $u_t\in\{0,1\}$ at steps $0\le t<T$, let $u_t=1$ mean that the native law is used and $u_t=0$ mean exact repair. Exact repair is used at every step $t\ge T$.
Writing $p_T^{(u)}(s)=\Pr(S_T=s)$ for the partially repaired process, its terminal law is
\[
\Pi_\infty^{(u)}
=\sum_{s=0}^T p_T^{(u)}(s)\,
\mathcal L\{\lambda+(1-\lambda)B_s\},
\qquad B_s\sim\operatorname{Beta}(\alpha+s,\beta+T-s).
\]
For the 1-Wasserstein distance between these two \emph{actual} limiting laws,
\begin{equation}
W_1(\Pi_\infty^{(u)},\Pi_\infty^\star)
=(1-\theta_0)
\left[1-\prod_{t=0}^{T-1}
\left(1-\frac{\lambda u_t}{\tau+t+1}\right)\right].
\label{eq:beta-wasserstein}
\end{equation}
\end{proposition}

\begin{proof}
For any binary imputation $z$, direct calculation gives
\[
\theta_{t+1}-\theta_t
=\frac{(1-\lambda)(z-m_t)}{\tau+t+1}.
\]
Hence zero expected readout drift requires $Q_t(Z_{t+1}=1)=m_t$.
Under this choice, the predictive process is the usual Beta--Bernoulli (P\'{o}lya urn) predictive sequence, whose mixing variable has law $\operatorname{Beta}(\alpha,\beta)$. Thus the all-repaired limiting readout has the stated transformed Beta law.

At step $t<T$, the partially repaired next-imputation probability conditional on $S_t=s$ is
\[
r_t(s)=m_t(s)+\lambda u_t\{1-m_t(s)\},
\qquad m_t(s)=\frac{\alpha+s}{\tau+t}.
\]
The finite-state probabilities can be computed without Monte Carlo using the recursion
\[
p_{t+1}^{(u)}(s)
=p_t^{(u)}(s)\{1-r_t(s)\}
+p_t^{(u)}(s-1)r_t(s-1),
\]
with $p_0^{(u)}(0)=1$ and terms with invalid indices set to zero.
After time $T$, the sequence uses the Beta--Bernoulli predictive rule from the state $(\alpha+S_T,\beta+T-S_T)$.
Conditioning on $S_T=s$ and then integrating over $p_T^{(u)}$ yields the displayed transformed-Beta mixture.

To calculate its distance from $\Pi_\infty^\star$, couple the partial and all-repaired chains using the same independent uniforms to generate each binary outcome.
Both $m_t(s)$ and $r_t(s)$ are nondecreasing in $s$, and $r_t(s)\ge m_t(s)$ when $\lambda\ge0$.
Induction shows that the partial chain has $S_t^{(u)}\ge S_t^\star$ on this coupling for every $t$.
The same order holds for the limits of $m_t$, hence for the limiting readouts.
The optimal 1-Wasserstein distance between two stochastically ordered real-valued distributions equals their difference in means.
Finally,
\[
\E[1-m_{t+1}\mid\cF_t]
=(1-m_t)\left(1-\frac{\lambda u_t}{\tau+t+1}\right)
\qquad(t<T).
\]
Iteration gives
$\E[1-m_T]=(1-m_0)\prod_{t<T}(1-\lambda u_t/(\tau+t+1))$.
The all-repaired process preserves $\E[m_t]=m_0$ and both processes preserve their means after $T$.
Their limiting mean-readout difference therefore equals
$(1-\lambda)(1-m_0)[1-\prod_{t<T}(1-\lambda u_t/(\tau+t+1))]$.
Since $(1-\lambda)(1-m_0)=1-\theta_0$, this is exactly \cref{eq:beta-wasserstein}.
\end{proof}

\begin{table}[!htbp]
\centering
\caption{Distance $W_1(\Pi_\infty^{(u)},\Pi_\infty^\star)$ under early, randomly positioned, and late repairs in the controlled Beta--Bernoulli construction ($\alpha=2$, $\beta=8$, $\lambda=0.1$, $T=64$). All schedules use exact repair after $T$. The random column corresponds to the evaluated randomly positioned repair schedule.}
\label{tab:beta-repair}
\small
\setlength{\tabcolsep}{8pt}
\begin{tabular}{lccc}
\toprule
Number of repairs $K$ & Early & Random & Late \\
\midrule
$0$ & $0.128$ & $0.128$ & $0.128$ \\
$16$ & $0.071$ & $0.100$ & $0.114$ \\
$32$ & $0.039$ & $0.069$ & $0.094$ \\
$48$ & $0.017$ & $0.032$ & $0.064$ \\
$64$ & $0$ & $0$ & $0$ \\
\bottomrule
\end{tabular}
\end{table}

For the configurations in \Cref{tab:beta-repair}, the expression in \cref{eq:beta-wasserstein} matches distances computed independently from the exact finite-state mixture within $5\times10^{-16}$.
For a fixed number of repairs $K$, repairing earlier steps removes the larger drift contributions and therefore yields a smaller limiting distributional discrepancy.
At $K=32$, early and late schedules produce distances $0.039$ and $0.094$, respectively.
This construction explicitly identifies the limiting laws and the effect of repair timing, while \Cref{prop:drift-wasserstein,prop:terminal-wasserstein} apply more generally to the selected readout process under their stated assumptions.
\endgroup

\section{Covariance Target Selection}
\label{app:covariance-targets}

\subsection{The Attainable Zero-Mean Covariance Set}
\label{app:covariance-set}

Fix a context $D_t$ and its finite candidate support.
Let $\gQ_t$ be the simplex of laws $Q\ll q_t$, or the fixed-marginal family $\gQ_{t\mid G}$ in Appendix~\ref{app:fixed-design}.
Define the attainable zero-mean covariance set by
\[
\gK_t
=
\left\{
\E_Q[\psi_t\psi_t^\top]:
Q\in\gQ_t,\ \E_Q[\psi_t]=0
\right\}.
\]
Every member of $\gK_t$ is a centered covariance because its mean is zero.
The set is empty if and only if the zero-mean constraint is infeasible in $\gQ_t$.
Otherwise, the zero-mean laws form a nonempty compact convex set, and their second-moment map is linear and continuous.
Thus $\gK_t$ is compact and convex, with $\gK_t\subseteq\sS_+^d$.
Positive semidefiniteness alone does not imply attainability.

In the unrestricted case, $\Gamma\in\gK_t$ if and only if $(0,\Gamma)\in\gC_t'$.
For fixed covariate marginals, the corresponding condition is $(0,\Gamma)\in\gC'_{t\mid G}$.
A finite full-support tilt additionally requires the augmented target to lie in the relative interior of the corresponding moment set.
In particular, $\gK_t$ can be nonempty even when zero mean is attainable only by boundary laws.

\subsection{Covariance Projection and Interior Adjustment}
\label{app:projection}

We write $\Gamma_t^{\mathrm{ref}}=\Cov_{q_t}(\psi_t)$ for the reference covariance used in Section~\ref{sec:repair}.
It is computed from the current responses and base probabilities before repair.
For $\gK_t\ne\varnothing$, define
\begin{equation}
\overline\Gamma_t
=
\argmin_{C\in\gK_t}
\|C-\Gamma_t^{\mathrm{ref}}\|_{\mathrm F}^2.
\label{eq:app-covariance-projection}
\end{equation}

\begin{proposition}[Covariance projection and full-support adjustment]
\label{prop:app-covariance-projection}
If $\gK_t\ne\varnothing$, the projection $\overline\Gamma_t$ exists and is unique.
It equals $\Gamma_t^{\mathrm{ref}}$ exactly when $\Gamma_t^{\mathrm{ref}}\in\gK_t$.
Suppose additionally that a law $Q_t^0\in\gQ_t$ is positive on the support of $q_t$ and satisfies $\E_{Q_t^0}[\psi_t]=0$.
Writing $\Gamma_t^0=\E_{Q_t^0}[\psi_t\psi_t^\top]$, for any $\rho\in(0,1)$ the target
\begin{equation}
\Gamma_t^\star
=
(1-\rho)\overline\Gamma_t+\rho\Gamma_t^0
\label{eq:app-interior-covariance}
\end{equation}
admits a finite full-support KL-minimal mean-covariance repair in $\gQ_t$.
\end{proposition}

\begin{proof}

The set $\gK_t$ is compact and convex, and $C\mapsto\|C-\Gamma_t^{\mathrm{ref}}\|_{\mathrm F}^2$ is continuous and strictly convex.
Hence \cref{eq:app-covariance-projection} has a unique minimizer.
If $\Gamma_t^{\mathrm{ref}}\in\gK_t$, it attains the minimum value zero.
Conversely, equality of the projection and reference implies membership in $\gK_t$.

Choose any zero-mean law $\overline Q_t\in\gQ_t$ attaining $\overline\Gamma_t$.
The mixture $(1-\rho)\overline Q_t+\rho Q_t^0$ lies in $\gQ_t$, preserves zero mean, and is positive on the support of $q_t$.
Since both component means vanish, its covariance equals the target in \cref{eq:app-interior-covariance}:
\[
\Cov_{(1-\rho)\overline Q_t+\rho Q_t^0}(\psi_t)
=
(1-\rho)\overline\Gamma_t+\rho\Gamma_t^0
=
\Gamma_t^\star.
\]
The positive-weight characterization in Appendices~\ref{app:proof-mean-cov} and \ref{app:fixed-design} places $(0,\Gamma_t^\star)$ in the relative interior of the corresponding augmented moment set.
The joint repair result therefore gives a unique KL minimizer with a finite full-support tilt.
\end{proof}

The mixture above certifies feasibility but need not be the KL minimizer.
Projection first selects the closest attainable covariance, and KL minimization then selects a law at the chosen target.
These are separate objectives, not a joint minimization of covariance discrepancy and KL.
If $(0,\overline\Gamma_t)$ already lies in the relevant relative interior, no adjustment is needed and we take $\Gamma_t^\star=\overline\Gamma_t$.

If $\gK_t=\varnothing$, covariance projection cannot restore mean feasibility.
The TabPFN breadth experiment then uses the regularized repair in \cref{eq:approximate-mean-cov-repair} with $\Gamma_t^\star=\Gamma_t^{\mathrm{ref}}$.
If zero mean is feasible only on the boundary, changing the covariance target alone cannot yield full support on the original candidates.
One may instead use the boundary formulation, an explicitly restricted support, or approximate repair.

The reference $\Gamma_t^{\mathrm{ref}}$, projection $\overline\Gamma_t$, selected target $\Gamma_t^\star$, and achieved covariance $\Gamma_t$ are distinct.
Thus, the projection discrepancy $\|\overline\Gamma_t-\Gamma_t^{\mathrm{ref}}\|_{\mathrm F}$ and additional adjustment $\|\Gamma_t^\star-\overline\Gamma_t\|_{\mathrm F}$ quantify separate changes.
Exact mean-covariance repair gives $\Gamma_t=\Gamma_t^\star$, while approximate repair satisfies \cref{eq:app-centered-covariance-residual}.

\subsection{Scalar Covariance Bands}
\label{app:scalar-covariance-band}

For scalar responses with fixed covariate marginals, the attainable mean interval is $[m_{t,-},m_{t,+}]$,
\[
\text{where} \qquad
m_{t,-}
=
\sum_{a=1}^A g_{t,a}
\min_{y\in\mathcal Y_{t,a}}\psi_t(u_a,y),
\qquad
m_{t,+}
=
\sum_{a=1}^A g_{t,a}
\max_{y\in\mathcal Y_{t,a}}\psi_t(u_a,y).
\]
Thus $\gK_t\ne\varnothing$ if and only if $m_{t,-}\le0\le m_{t,+}$.
A strictly positive zero-mean law exists exactly when $m_{t,-}<0<m_{t,+}$ or $m_{t,-}=m_{t,+}=0$.
Both statements follow from \cref{eq:app-conditional-mean-set} and its relative-interior characterization.
When nonempty, $\gK_t$ is a closed interval $[\Gamma_{t,-},\Gamma_{t,+}]$.

\begin{proposition}[Scalar attainable covariance band]
\label{prop:app-covariance-band}
If the zero-mean constraint is feasible, the attainable covariance endpoints are
\begin{align}
\Gamma_{t,-}
&=
\sup_{\mu\in\mathbb R}
\sum_{a=1}^A g_{t,a}
\min_{y\in\mathcal Y_{t,a}}
\{\psi_t(u_a,y)^2-\mu\psi_t(u_a,y)\},
\label{eq:app-covariance-lower}\\
\Gamma_{t,+}
&=
\inf_{\mu\in\mathbb R}
\sum_{a=1}^A g_{t,a}
\max_{y\in\mathcal Y_{t,a}}
\{\psi_t(u_a,y)^2-\mu\psi_t(u_a,y)\}.
\label{eq:app-covariance-upper}
\end{align}
Both endpoints and every covariance between them are attained.
The unrestricted case is recovered with one covariate of mass one.
\end{proposition}

\begin{proof}

The extrema of $\E_Q[\psi_t^2]$ over $Q\in\gQ_{t\mid G}$ with $\E_Q[\psi_t]=0$ are feasible bounded linear programs.
For the minimum, introducing a multiplier $\mu\in\mathbb R$ for the mean constraint gives
\[
\min_{Q\in\gQ_{t\mid G}}
\{\E_Q[\psi_t^2]-\mu\E_Q[\psi_t]\}
=
\sum_{a=1}^A g_{t,a}
\min_{y\in\mathcal Y_{t,a}}
\{\psi_t(u_a,y)^2-\mu\psi_t(u_a,y)\}.
\]
For fixed $\mu$, each conditional simplex minimum is attained by a point mass.
By strong duality for finite-dimensional linear programs, taking the supremum over $\mu$ gives \cref{eq:app-covariance-lower}.
Applying the same argument to $-\E_Q[\psi_t^2]$ and replacing $\mu$ by $-\mu$ gives \cref{eq:app-covariance-upper}.
Strictly positive feasibility is not required for these finite linear programs.

Compactness of the feasible set gives laws attaining both endpoints.
Their convex mixtures preserve zero mean and the covariate marginal, while the second moment varies linearly between the endpoints.
Thus the full interval $[\Gamma_{t,-},\Gamma_{t,+}]$ is attained.
\end{proof}

\paragraph{Scalar projection and interior targets.}
Projection onto the interval is
\[
\overline\Gamma_t
=
\min\{\max\{\Gamma_t^{\mathrm{ref}},\Gamma_{t,-}\},\Gamma_{t,+}\}.
\]
If $W_t=\Gamma_{t,+}-\Gamma_{t,-}>0$ and a strictly positive zero-mean law exists, then for $0<\rho<\tfrac12$ an interior target is
\begin{equation}
\Gamma_t^\star
=
\min\!\left\{
\max\{\Gamma_t^{\mathrm{ref}},\Gamma_{t,-}+\rho W_t\},
\Gamma_{t,+}-\rho W_t
\right\}.
\label{eq:app-scalar-interior-target}
\end{equation}
This target admits a finite full-support mean-covariance tilt.
To see this, take a positive zero-mean law $Q_t^0$ with covariance $\Gamma_t^0$.
For any $\gamma\in(\Gamma_{t,-},\Gamma_{t,+})$ and sufficiently small $\varepsilon\in(0,1)$,
\[
\gamma'
=
\frac{\gamma-\varepsilon\Gamma_t^0}{1-\varepsilon}
\in[\Gamma_{t,-},\Gamma_{t,+}].
\]
Mixing a zero-mean law attaining $\gamma'$ with $Q_t^0$ gives a positive admissible law with covariance $\gamma$.
The relative-interior characterization therefore applies to the target in \cref{eq:app-scalar-interior-target}.
In the TabPFN breadth experiment, we apply this clipping at every step where it is defined, so a reference covariance that lies inside the band but within $\rho W_t$ of an endpoint is also moved to the nearer inner endpoint.

A singleton band need not imply zero variation.
For example, unrestricted responses $\{-c,c\}$ with $c>0$ force covariance $c^2$ under zero mean, so the second-moment constraint is redundant.
When a positive zero-mean law exists, a singleton covariance band needs no interior adjustment.
Otherwise, it still provides no full-support guarantee.
The reference and target-selection rule are evaluated at each visited context.
Preserving the current response scale does not require future covariances to equal $\Gamma_0$.

\clearpage
\section{TabPFN Experimental Details and Additional Results}
\suppressfloats[t]
\label{app:tabpfn}
\label{app:tabpfn-experiments}

We provide the protocols and additional results for Section~\ref{sec:tabpfn}, followed by a computational cost analysis.
The breadth, loss-defined, known-ground-truth, and endpoint-distribution studies all keep TabPFN frozen but use distinct evaluation panels.

\FloatBarrier
\subsection{Fixed-Query Continuations and Repair Diagnostics}
\label{app:tabpfn-protocol}
\label{app:tabpfn-repair-details}

\paragraph{Readout and candidate law.}
The breadth experiment uses 30 classification datasets, comprising 17 binary and 13 multiclass tasks with $K\in\{2,\ldots,10\}$.
For a context $D_0$ of size $n=50$, we fix a query $x^\star$ and its initially most probable class $c^\star$, and track $\theta_t=\fc(D_t,x^\star)(\{c^\star\})$.
Both $x^\star$ and $c^\star$ remain fixed even if the most probable class later changes.
The horizon-conditioned study uses $H\in\{8,16,32,64\}$, and the larger held-out evaluation uses $H=32$.

At a visited context, let $u_a$ be a candidate covariate with prescribed weight $g_{t,a}$.
The base joint law and exact response are
\[
\begin{aligned}
q_t(u_a,y)&=g_{t,a}\fc(D_t,u_a)(y),\\
\psi_t(u_a,y)&=(n+t+1)\{\Theta(D_t\oplus(u_a,y))-\Theta(D_t)\}.
\end{aligned}
\]
Conditional repair preserves the current covariate weights and reweights the label law, as in Appendix~\ref{app:fixed-design}.
Responses and repair are recomputed after each imputation.
For randomized candidate pools, all achieved moments are conditioned on the realized pool according to Appendix~\ref{app:randomized-candidates}.

\paragraph{Executed mean-covariance repair.}
The breadth pipeline performs joint mean-covariance repair toward $\Gamma_t^{\mathrm{ref}}=\Cov_{q_t}(\psi_t)$.
When zero mean is feasible, the target is $\Gamma_t^{\mathrm{ref}}$ clipped into the interior of the attainable covariance band by \cref{eq:app-scalar-interior-target}.
Steps without a certified exact repair use the regularized repair in \cref{eq:approximate-mean-cov-repair} with $\Gamma_t^\star=\Gamma_t^{\mathrm{ref}}$.
Consequently, the reported exact-repair rate describes the executed joint repair, not a separate mean-only continuation.
The achieved covariance $\Gamma_t=\Cov_{Q_t}(\psi_t)$ is always computed under the law actually used for sampling, including at fallback steps.

\paragraph{Evaluation units and residuals.}
The breadth evaluation contains 1,440 initial evaluation states and 64 selected-law paths per state, with depths $t=0,\ldots,31$.
Thus the feasibility statistics pool approximately 2.95 million visited path-step evaluations, rather than counting only initial states.
Reference-preserving joint feasibility additionally requires the unmodified reference covariance, whereas the target-adaptive rate allows projection when needed.
On exact steps, the residuals in \Cref{tab:tabpfn-repair-audit} are $|\E_{Q_t}[\psi_t]|$ and the relative covariance error $|\Gamma_t/\Gamma_t^\star-1|$ for positive targets.

\begin{table}[!htbp]
\centering
\caption{
Additional diagnostics for the breadth evaluation.
Feasibility and exact-solve rates use visited path steps.
Residual summaries use certified exact joint-repair steps, and the covariance residual is relative to the selected target.
}
\label{tab:tabpfn-repair-audit}
\small
\setlength{\tabcolsep}{10pt}
\renewcommand{\arraystretch}{1.1}
\begin{tabular}{lr}
\toprule
Diagnostic & Value \\
\midrule
Mean feasibility & 93.6\% \\
Joint repair preserving $\Gamma_t^{\mathrm{ref}}$ & 71.6\% \\
Certified exact joint repair, projection allowed & 93.5\% \\
Mean residual, median / maximum & $1.4\!\times\!10^{-16}$ / $9.8\!\times\!10^{-9}$ \\
Relative covariance residual, median & $4.4\times10^{-16}$ \\
Relative covariance residual, mean & $2.4\times10^{-14}$ \\
Relative covariance residual, 99th percentile / maximum & $3.4\!\times\!10^{-13}$ / $2.8\!\times\!10^{-9}$ \\
$\KL[Q_t\Vert q_t]$, median & 0.214 \\
\bottomrule
\end{tabular}
\end{table}

\begingroup
\paragraph{Covariance-projection distortion.}
\label{app:tabpfn-repair}
Of the evaluated steps, $71.6\%$ admit exact mean--covariance repair preserving the reference covariance $\Gamma_t^{\mathrm{ref}}$.
An additional $21.9\%$ admit exact repair after projecting the covariance target, while $6.5\%$ require approximate repair.
Among steps that require projection, the median projected-to-reference variance ratio is $0.706$.
On the same continuation paths, accumulated achieved covariance is $8.3\%$ below the accumulated reference covariance, whereas their Spearman rank correlation is $0.996$.
Thus projection can change individual local variance targets while largely retaining the ordering of accumulated centered variation.
The reference covariance, projected target, and achieved covariance are distinct quantities.
\endgroup

\FloatBarrier
\subsection{Loss-Defined Targets}
\label{app:tabpfn-functionals}
\label{app:tabpfn-tabmgp}

\begin{figure}[!htbp]
\centering
\includegraphics[width=0.5\linewidth]{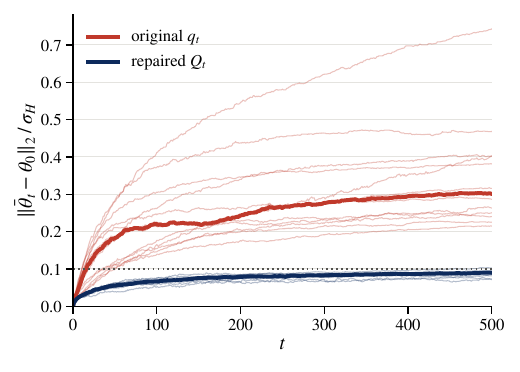}
\caption{
Cumulative drift for the base $q_t$ and repaired $Q_t$ laws on 12 loss-defined comparisons (eight in \Cref{tab:tabmgp-real}), normalized by the terminal target standard deviation $\sigma_H$.
The dotted line indicates the Monte Carlo noise level, $\smash{1/\sqrt{100}}$.
}
\label{fig:tabpfn-drift-curves}
\end{figure}

\paragraph{Matched loss-defined target.}
For the TabMGP-aligned comparison, the readout is the unpenalized logistic-loss minimizer on the completed empirical distribution, $\theta_t=\argmin_{\vartheta}\E_{F_t}[\ell(Z,\vartheta)]$.
The base imputation law $q_t$ and repaired law $Q_t$ use the same functional and empirical covariate law, with the logistic fit defining the readout after each augmentation.
The real-data results in Table~\ref{tab:tabmgp-real} follow the TabMGP benchmark~\citep{ng2026tabmgp}, using blood (OpenML 1464), banknote (OpenML 1462), phoneme (OpenML 1489), skin (OpenML 1502), mozilla (OpenML 1046), rice (UCI 545), telescope (UCI 159), and sepsis (UCI 827), originated from OpenML and UCI repositories.
We use 500 imputations and 100 paths per repetition.
We retain the baseline's joint coverage statistic and the covariance trace of the induced parameter distribution.
Drift is the endpoint displacement of the path average from the initial readout, normalized by endpoint spread and summarized over repetitions, rather than the average absolute one-step residual.
Figure~\ref{fig:tabpfn-drift-curves} shows how the normalized drift accumulates over the 500 imputations.

\begin{figure}[p]
\centering
\includegraphics[width=0.95\linewidth,height=0.85\textheight,keepaspectratio]{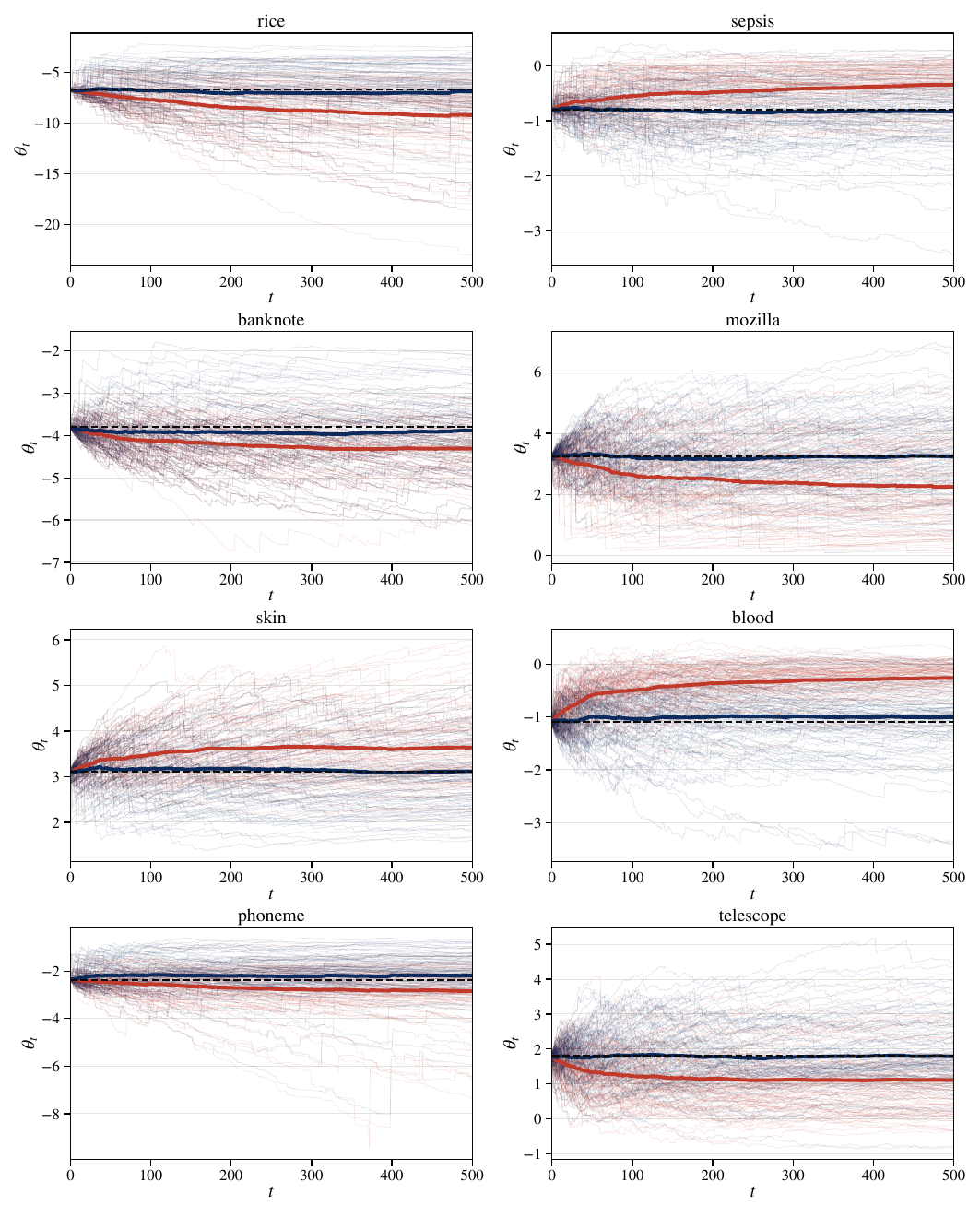}
\caption{
Predictive-resampling trajectories for the eight real-data loss-defined comparisons over 500 imputations.
Red and blue denote the base and repaired continuations, respectively.
Thin curves show individual paths, thick curves show their averages, and the dashed horizontal line marks the initial readout.
The panels show the plotted evaluation, with a separate vertical scale for each dataset.
}
\label{fig:tabpfn-paths-all}
\end{figure}

Figure~\ref{fig:tabpfn-paths-all} shows the eight-dataset trajectory panels, with repaired path averages closer to the initial readout while retaining variation across paths. It illustrates centering, not terminal convergence.

\subsection{Uncertainty Quality under Known Ground Truth}
\label{app:tabpfn-quality}

\begingroup
\paragraph{Inferential quality under known ground truth.}
We evaluate uncertainty quality on three synthetic logistic classification tasks with known ground-truth conditional probabilities.
Throughout this subsection, the readout is the predictive probability $\theta_t=\fc(D_t,x^\star)(\{1\})$ at a held-out query $x^\star$, and $H=32$ unless stated otherwise.
In each task, labels are generated as $Y\mid X=x\sim\mathrm{Bernoulli}(p^\star(x))$ with $p^\star(x)=\sigma(\beta_0+\beta^\top x)$ and task-specific logistic coefficients.
For each task, native and repaired continuations use the same frozen forecaster, target readout, and evaluation states. Only the imputation law changes.
The repair improves coverage of the ground-truth probability while reducing interval width and continuous ranked probability score (CRPS).

\begin{table}[!htbp]
\centering
\caption{Controlled logistic tasks with known ground-truth probabilities. Each entry is repaired minus native, with paired 95\% confidence intervals.}
\label{tab:logistic-inference}
\small
\begin{tabular}{lc}
\toprule
Metric & Repaired $-$ native [95\% CI] \\
\midrule
95\% coverage $\uparrow$ & $+0.056\;[+0.010,+0.129]$ \\
Interval width $\downarrow$ & $-0.090\;[-0.133,-0.050]$ \\
CRPS $\downarrow$ & $-0.012\;[-0.019,-0.005]$ \\
\bottomrule
\end{tabular}
\end{table}

Coverage rises from $0.722$ under native continuations to $0.778$ under repair, despite narrower intervals (\Cref{tab:logistic-inference}).
These results demonstrate an inferential benefit in the evaluated logistic settings, rather than a universal improvement across arbitrary forecasters or targets.

\paragraph{Comparison with endpoint re-centering.}
We also perform a separate controlled comparison on nonlinear tasks, holding the forecaster, target readout, and covariate marginal fixed.
The re-centering baseline shifts completed native endpoint samples to match the initial readout mean but does not modify intermediate continuation dynamics.
Sequential repair instead modifies the imputation law at each visited context.

\begin{table}[!htbp]
\centering
\caption{Native continuation, endpoint re-centering, and sequential repair in a separate nonlinear evaluation. Conditional step drift is the average absolute one-step conditional readout shift. CRPS differences are relative to native continuation.}
\label{tab:recentering}
\small
\setlength{\tabcolsep}{3pt}
\begin{tabular}{lccc}
\toprule
Method & Step drift $\downarrow$ & Coverage $\uparrow$ & $\Delta$CRPS vs. native [95\% CI] \\
\midrule
Native & 0.0100 & 0.494 & --- \\
Re-centering & 0.0099 & 0.512 & $-0.005\;[-0.013,+0.003]$ \\
Repaired & 0.0030 & 0.550 & $-0.012\;[-0.019,-0.005]$ \\
\bottomrule
\end{tabular}
\end{table}

Relative to post-hoc re-centering, sequential repair reduces CRPS by $0.007$ (paired difference $-0.007\;\allowbreak[-0.012,-0.003]$) and reduces conditional drift by approximately $70\%$ relative to native continuation (\Cref{tab:recentering}).
The endpoint-shift baseline does not remove the conditional drift generated at intermediate contexts.
The five-task nonlinear comparison uses the tasks defined below, 160 initial states, and 32 paths of 500 imputations per state. Its probability error is the median absolute error of the pathwise median relative to $p^\star$.
In this comparison, repair changes the $95\%$ coverage of $p^\star$ from $0.456$ to $0.450$, with a paired difference of $-0.006\;[-0.081,+0.069]$.
The corresponding paired differences in interval width and probability error are $+0.028\;[-0.010,+0.050]$ and $+0.025\;[-0.004,+0.054]$, so this comparison shows no statistically significant improvement.

\paragraph{When does repair improve ground-truth uncertainty?}
A further conditional analysis explains why aggregate performance can vary between logistic and nonlinear tasks.
For XOR-2D, labels follow $Y=\mathbf 1\{X_1X_2>0\}\oplus B$ with $B\sim\mathrm{Bernoulli}(\epsilon)$, and XOR-20D applies the same rule to $X\in\mathbb R^{20}$, with the remaining 18 coordinates as nuisance features.
For four-Gaussian XOR, we draw $S_1,S_2\overset{\mathrm{iid}}{\sim}\mathrm{Unif}\{-1,+1\}$, sample $X\mid S_1,S_2\sim\mathcal N(a(S_1,S_2)^\top,\sigma^2I_2)$, and set $Y=\mathbf 1\{S_1S_2>0\}$, so that diagonally opposite clusters share a label.
For the checkerboard task, we sample $X\sim\mathrm{Unif}([0,1]^2)$ and assign binary labels according to $(\lfloor 4X_1\rfloor+\lfloor 4X_2\rfloor)\bmod 2$, with independent label flips of probability $0.05$, yielding $p^\star(X)\in\{0.05,0.95\}$.
For the two-spirals task, we sample $Y\sim\mathrm{Bernoulli}(1/2)$ and $T\sim\mathrm{Unif}(0,1)$, set $r=0.25+0.75T$ and $\phi=3\pi T+\pi Y$, and generate $X=r(\cos\phi,\sin\phi)+\varepsilon$ with $\varepsilon\sim\mathcal N(0,0.08^2I_2)$. The reference $p^\star(X)$ is computed by $4{,}000$-point numerical quadrature.
The linear-logistic task uses the same logistic form as the three logistic tasks, with its own coefficients.
Let $p^\star$ be the true conditional probability, $\theta_0$ the initial readout, and $\mu_H^P:=\E_P[\theta_H\mid D_0]$ the mean endpoint under native continuation.
We assess how native resampling changes initial squared bias using
\[
\Delta_{\mathrm{bias}}
:=(\mu_H^P-p^\star)^2-(\theta_0-p^\star)^2.
\]
Positive $\Delta_{\mathrm{bias}}$ means that native resampling moves the endpoint mean farther from the truth, whereas negative values indicate a bias-reducing native shift.
The evaluation uses 576 new initial states from nine tasks (64 states per task) and 128 paths per continuation law.
The nine tasks comprise the three logistic tasks above, a linear-logistic task, and five nonlinear tasks: XOR-2D, XOR-20D, four-Gaussian XOR, checkerboard, and two spirals.
To limit reuse of the same native trajectories for conditioning and scoring, the bias-change classification is estimated on one half of native paths and evaluated on the other half, with the two halves then exchanged.

\begin{table}[!htbp]
\centering
\caption{Uncertainty quality conditional on the change in native squared bias on newly sampled synthetic states. Negative paired CRPS differences favor repair, and coverage is native $\to$ repaired.}
\label{tab:bias-conditional}
\small
\setlength{\tabcolsep}{3pt}
\footnotesize
\begin{tabular}{p{0.43\linewidth}cc}
\toprule
Condition & CRPS (repaired $-$ native) [95\% CI] & 95\% coverage \\
\midrule
Native increases squared bias & $-0.0100\;[-0.0141,-0.0062]$ & $0.531\to0.577$ \\
Native reduces squared bias & $+0.0140\;[+0.0098,+0.0184]$ & $0.578\to0.528$ \\
\bottomrule
\end{tabular}
\end{table}

Both paired CRPS differences in \Cref{tab:bias-conditional} remain significant after Holm correction ($p=0.0005$), as does the coverage improvement when native resampling increases squared bias ($p=0.018$).
We classify an initial readout as accurate when $|\theta_0-p^\star|\le\delta$, where $\delta=0.15$ is the prespecified threshold used in the conditional analysis.
When the initial readout is accurate and native resampling increases its squared bias, the paired CRPS difference is $-0.0082\;[-0.0116,-0.0049]$ and coverage rises from $0.733$ to $0.815$.
When initial readouts are inaccurate, the average paired CRPS change is $+0.0004\;[-0.0023,+0.0031]$ and is not statistically significant.
A post-hoc subgroup analysis of the five-task nonlinear comparison (160 states) reveals opposing effects.
Among 82 states where native resampling increases squared bias, repair improves coverage from $0.329$ to $0.427$. Among 78 states where native resampling reduces squared bias, coverage changes from $0.590$ to $0.474$.
These findings explain why aggregate nonlinear coverage can change little even when repair improves some subgroups.

The mechanism can be seen from the identity, for either continuation law $L$ and its endpoint $\theta_H^L$,
\[
\E_L[(\theta_H^L-p^\star)^2\mid D_0]
=\Var_L(\theta_H^L\mid D_0)
+\bigl\{\E_L[\theta_H^L\mid D_0]-p^\star\bigr\}^2.
\]
Exact repair preserves $\E_Q[\theta_H\mid D_0]=\theta_0$, preventing harmful mean shifts while also suppressing any useful native bias correction.
This bias--variance identity alone does not determine CRPS or coverage, which are evaluated empirically above.
Approximate repair can also leave residual drift. A post-hoc analysis finds larger-magnitude residual endpoint mean shifts in nonlinear tasks than in logistic tasks ($-0.034$ versus $-0.013$), which may partly explain their different uncertainty-quality outcomes.
The conditional analysis uses known synthetic ground truth. It does not supply a ground-truth-free rule for selecting repair on arbitrary new tasks.
\endgroup

\FloatBarrier
\subsection{ACE Supervision, Baselines, and Held-Out Evaluation}
\label{app:tabpfn-ace}
\label{app:tabpfn-training}

\paragraph{Centered-covariance supervision.}
For each initial state and horizon, independent repaired paths supply a Monte Carlo estimate of the centered covariance in \cref{eq:future-spread}:
\begin{equation}
S_{n,H}^{\mathrm{MC}}
=
\frac{1}{P}\sum_{r=1}^{P}\sum_{t=0}^{H-1}
\frac{\Gamma_t^{(r)}}{(n+t+1)^2}.
\label{eq:tabpfn-mc-covariance}
\end{equation}
The achieved $\Gamma_t^{(r)}$ is recomputed at every visited context under its selected law.
For a fixed path budget, averaging conditionally independent paths estimates $S_{n,H}$ without substituting the current covariance for future covariances.
Approximate steps are included through their centered achieved covariance, so this label is not automatically the endpoint variance.
For $\Gamma_0>0$, the regression target is $\log\{S_{n,H}^{\mathrm{MC}}/(r_{n,H}^2\Gamma_0)\}$, and inference reconstructs $\widehat S_{n,H}=r_{n,H}^2\Gamma_0\exp(\widehat{\log\kappa}_{n,H})$.

The ACE input consists of the current prediction, candidate responses and probabilities, repair summaries, and horizon information.
TabPFN stays frozen, and no future endpoint, future covariance, or future fallback frequency is supplied as an inference input.
The horizon-conditioned predictor is trained on stored rollout targets, then frozen before the fresh evaluation expansion.

\paragraph{Evaluation panel and metrics.}
Combined-64 joins 480 earlier held-out states with 1,440 fresh states from the same 30 datasets, giving 1,920 evaluation states, with 64 states per dataset.
Fresh states are not used to refit or select the frozen ACE predictor.
This is generalization to new states from the studied datasets, not an unseen-dataset evaluation.
Independently simulated endpoint paths estimate $V_{n,32}=\Var(\theta_{32}\mid\cF_0)$, denoted $V_{32}$ in Table~\ref{tab:tabpfn-ace-datasets}.
Spearman correlation is computed within each dataset against $V_{32}$, and high-instability AUROC identifies its top quartile.
Macro summaries weight datasets equally.
These ranking metrics assess prediction of future endpoint instability, rather than directly measuring log-covariance regression error or validating a Gaussian limit.

\paragraph{Baselines.}
Margin is the top-two class-probability gap, and Local uses $r_{n,H}^2\Gamma_0$.
Hidden-only (H0) predicts log spread from the 192-dimensional hidden representation entering TabPFN's prediction head at the fixed query, and Hidden + Local (H1) combines that representation with Local.
The hidden representation is extracted without changing the forecaster, and the reported hidden-control scores average three training seeds.
The $S_{n,32}$ column uses future Monte Carlo information and is a reference, not an inference-time competitor.

\begin{table*}[t]
\centering
\caption{
Per-dataset prediction of future fixed-query instability at $H=32$ on the Combined-64 held-out evaluation.
Spearman is the within-dataset rank correlation with estimated endpoint variance $V_{32}$.
AUROC identifies the top 25\% of $V_{32}$ within each dataset.
H0 (Hidden-only) uses the initial hidden representation alone, and H1 (Hidden + Local) also uses the local covariance baseline.
$S_{n,32}$ is the Monte Carlo centered-covariance reference.
Bold indicates the best result, excluding this reference.
}
\label{tab:tabpfn-ace-datasets}
\scriptsize
\setlength{\tabcolsep}{2.1pt}
\renewcommand{\arraystretch}{0.94}
\resizebox{\textwidth}{!}{%
\begin{tabular}{@{}lc@{\hspace{0.6em}}ccccc@{\hspace{1em}}ccccc@{}}
\toprule
& & \multicolumn{5}{c}{Spearman with $V_{32}$} & \multicolumn{5}{c}{High-instability AUROC} \\
\cmidrule(lr){3-7}\cmidrule(lr){8-12}
Dataset & $K$ & Local & H0 & H1 & ACE & $S_{n,32}$ & Local & H0 & H1 & ACE & $S_{n,32}$ \\
\midrule
analcatdata-authorship & 4 & \textbf{.893} & .818 & .874 & .890 & .928 & \textbf{.957} & .908 & .943 & .945 & .971 \\
analcatdata-dmft & 6 & \textbf{.689} & .552 & .624 & .680 & .725 & .780 & .768 & .747 & \textbf{.865} & .927 \\
balance-scale & 3 & .936 & .905 & .936 & \textbf{.959} & .972 & .951 & .917 & \textbf{.971} & .958 & .988 \\
banknote-authentication & 2 & .722 & \textbf{.749} & .746 & .733 & .751 & .930 & \textbf{.947} & .935 & .923 & .918 \\
blood-transfusion & 2 & \textbf{.680} & .515 & .623 & .545 & .540 & .891 & .892 & \textbf{.924} & .835 & .866 \\
breast-w & 2 & .894 & .935 & \textbf{.936} & .911 & .944 & .990 & \textbf{.991} & .988 & .983 & .983 \\
car & 4 & .892 & .757 & .925 & \textbf{.955} & .972 & .956 & .809 & .953 & \textbf{.973} & .982 \\
climate-model-simulation-crashes & 2 & .788 & \textbf{.917} & .916 & .908 & .913 & .889 & .938 & .945 & \textbf{.949} & .961 \\
cmc & 3 & \textbf{.734} & .467 & .647 & .731 & .874 & .839 & .656 & .781 & \textbf{.870} & .871 \\
credit-approval & 2 & .826 & .872 & .861 & \textbf{.888} & .932 & .874 & .879 & .872 & \textbf{.902} & .934 \\
credit-g & 2 & .610 & .717 & .678 & \textbf{.803} & .867 & .796 & .872 & .832 & \textbf{.931} & .961 \\
cylinder-bands & 2 & .671 & .408 & .593 & \textbf{.703} & .789 & .882 & .737 & .844 & \textbf{.919} & .945 \\
diabetes & 2 & .856 & .782 & .820 & \textbf{.873} & .942 & .902 & .906 & .910 & \textbf{.917} & .961 \\
dresses-sales & 2 & .514 & .580 & .483 & \textbf{.715} & .906 & .750 & .771 & .699 & \textbf{.918} & .974 \\
eucalyptus & 5 & .815 & .274 & .865 & \textbf{.897} & .941 & .910 & .573 & .936 & \textbf{.953} & .984 \\
ilpd & 2 & \textbf{.760} & .597 & .654 & .687 & .808 & .895 & .827 & .866 & \textbf{.900} & .918 \\
kc2 & 2 & .814 & \textbf{.885} & .872 & .870 & .889 & .953 & .953 & \textbf{.966} & .960 & .970 \\
mfeat-fourier & 10 & .927 & .630 & .915 & \textbf{.953} & .973 & .932 & .754 & .926 & \textbf{.973} & .988 \\
mfeat-karhunen & 10 & .813 & .687 & .830 & \textbf{.838} & .920 & .848 & .771 & \textbf{.870} & .854 & .941 \\
mfeat-morphological & 10 & .900 & .587 & .852 & \textbf{.942} & .960 & .947 & .682 & .865 & \textbf{.970} & .973 \\
mfeat-zernike & 10 & .819 & .462 & .883 & \textbf{.894} & .933 & .897 & .660 & \textbf{.923} & .919 & .978 \\
MiceProtein & 8 & .704 & .556 & .636 & \textbf{.855} & .904 & .831 & .691 & .785 & \textbf{.922} & .922 \\
pc1 & 2 & \textbf{.876} & .850 & .870 & .874 & .902 & \textbf{.947} & .900 & .901 & .939 & .958 \\
pc3 & 2 & .784 & \textbf{.933} & .897 & .920 & .927 & .908 & .973 & .953 & \textbf{.980} & .984 \\
pc4 & 2 & .907 & .948 & .952 & \textbf{.954} & .973 & .949 & .997 & .986 & \textbf{.999} & .999 \\
qsar-biodeg & 2 & .857 & .879 & \textbf{.907} & .900 & .947 & .868 & .922 & \textbf{.938} & .935 & .974 \\
steel-plates-fault & 7 & .739 & .402 & .722 & \textbf{.858} & .947 & .892 & .574 & .815 & \textbf{.934} & .974 \\
tic-tac-toe & 2 & .596 & .675 & .645 & \textbf{.749} & .814 & .757 & .840 & .832 & \textbf{.893} & .928 \\
vehicle & 4 & .794 & .716 & .697 & \textbf{.903} & .913 & .902 & .759 & .827 & \textbf{.938} & .934 \\
wdbc & 2 & .875 & \textbf{.923} & .900 & .918 & .902 & .952 & .971 & .962 & \textbf{.977} & .970 \\
\midrule
\textbf{Best / 30} & & 6 & 5 & 2 & \textbf{17} & -- & 2 & 2 & 6 & \textbf{20} & -- \\
\textbf{Macro mean} & & .789 & .699 & .792 & \textbf{.844} & .890 & .892 & .828 & .890 & \textbf{.931} & .955 \\
\textbf{Median} & & .813 & .717 & .856 & \textbf{.881} & .917 & .900 & .856 & .917 & \textbf{.934} & .965 \\
\bottomrule
\end{tabular}%
}
\end{table*}

\paragraph{Additional results.}
ACE exceeds Local on 24 of 30 datasets in Spearman correlation and 25 of 30 in AUROC, and is the best inference-time method among Local, H0, H1, and ACE on 17 and 20 datasets, respectively.
The gains are heterogeneous rather than universal.
On fresh states alone, ACE also improves over Local from $0.788$ to $0.842$ in Spearman and from $0.882$ to $0.925$ in AUROC.

\begingroup
\paragraph{Direct evaluation against accumulated centered variation.}
The primary ACE training target is $S_{n,H}$ rather than the endpoint variance when residual drift remains.
We therefore evaluate forecasts directly against independent 128-path estimates of $S_{n,32}$ across the same 30 benchmark datasets, retaining the current-state features and baseline definitions.

\begin{table}[!htbp]
\centering
\caption{Direct target-aligned evaluation against independent estimates of $S_{n,32}$ across 30 datasets. These scores are distinct from the endpoint-variance results of \Cref{tab:tabpfn-ace-datasets}.}
\label{tab:ace-centered-target}
\small
\begin{tabular}{lcc}
\toprule
Method & Spearman with $S_{n,32}$ $\uparrow$ & High-$S_{n,32}$ AUROC $\uparrow$ \\
\midrule
Margin & 0.660 & 0.793 \\
Hidden-only & 0.770 & 0.855 \\
Local covariance & 0.826 & 0.910 \\
Hidden + Local & 0.854 & 0.916 \\
ACE & \textbf{0.901} & \textbf{0.955} \\
\midrule
$S_{n,32}$ rollout reference & 0.978 & 0.993 \\
\bottomrule
\end{tabular}
\end{table}

In \Cref{tab:ace-centered-target}, ACE improves the dataset-macro Spearman correlation over Local by $+0.075\;[0.052,0.099]$ (27 of 30 datasets) and over Hidden + Local by $+0.046\;[0.025,0.070]$ (23 of 30 datasets).
These results complement the endpoint-instability ranking in \Cref{tab:tabpfn-ace-datasets}, without equating $S_{n,H}$ with endpoint variance under fallback.

\endgroup

\subsection{Endpoint-Moment Gaussian Approximation}
\label{app:tabpfn-endpoint-distribution}

\paragraph{Target and learned approximation.}
The distributional experiment uses 384 fresh states, 32 from each of 12 classification datasets, with $n=200$ and primary horizon $H=128$.
The query and initially selected class remain fixed.
Under the selected continuation law, define $\mu_{n,H}=\E[\theta_H\mid\cF_0]$ and $V_{n,H}=\Var(\theta_H\mid\cF_0)$.
By \Cref{prop:app-residual-covariance}, residual drift can make these moments differ from $(\theta_0,S_{n,H})$.
The endpoint extension therefore predicts both moments, rather than treating centered covariance alone as an endpoint distribution.

The selected model adapts a copy of the small ACE encoder and adds two output heads, while leaving TabPFN, the continuation rule, and the original ACE checkpoint unchanged.
Its decoder is
\begin{equation}
\widehat\mu_{n,H}
=
\operatorname{sigmoid}\{\operatorname{logit}(\theta_0)+u_\phi\},
\qquad
\widehat V_{n,H}
=
\widehat S_{n,H}\exp(v_\phi),
\label{eq:tabpfn-endpoint-decoder}
\end{equation}
where $u_\phi$ and $v_\phi$ use current prediction, response and repair information, and $n,H$.
The implementation uses numerical guards for probabilities and variances.
Stored empirical endpoint means and sample variances with denominator $P-1$ provide supervision.
The predictive approximation is $\widehat P_{n,H}=\mathcal N(\widehat\mu_{n,H},\widehat V_{n,H})$.
This extends moment prediction without introducing a new repair.

\paragraph{Independent references and scoring.}
Each fresh state has 32 reference paths and 128 separate evaluation paths.
Reference paths determine the rollout Gaussian's mean and variance or its empirical distribution, while evaluation paths provide the outcomes used for scoring every method.
A preselected 48-state dense panel uses 64 reference and 256 evaluation paths.
The model and primary optimization seed are selected on development data before the fresh evaluation, and no fresh evaluation state is used for fitting or selection.
Scores first average over evaluation endpoints within a state, then over states within each dataset, and finally equally over datasets.
The rollout references are finite Monte Carlo estimates, not exact oracles.

For a predictive CDF $F$ and evaluation endpoint $y$, CRPS is $\int_{\mathbb R}(F(z)-\mathbf 1\{y\le z\})^2\,\dd z$.
For its nominal 90\% interval $[l,u]$, the interval score is
\[
\operatorname{IS90}(l,u;y)
=
(u-l)+20(l-y)\mathbf 1\{y<l\}+20(y-u)\mathbf 1\{y>u\}.
\]
Lower CRPS and IS90 are better.
Coverage is the fraction of independent evaluation endpoints inside $[l,u]$ and is compared with $0.9$, not maximized.
This coverage concerns future readouts under the selected law, unlike coverage of $p^\star$ in Appendix~\ref{app:tabpfn-quality}.

\begin{table}[!htbp]
\centering
\caption{
Additional methods for the endpoint-distribution experiment at $n=200$, $H=128$.
All entries use the same 384 fresh states and independent evaluation endpoints.
The selected endpoint model adapts an encoder copy, whereas the frozen-encoder control trains only its new heads.
}
\label{tab:tabpfn-endpoint-controls}
\scriptsize
\setlength{\tabcolsep}{4pt}
\renewcommand{\arraystretch}{0.98}
\begin{tabular*}{\linewidth}{@{\extracolsep{\fill}}lccc@{}}
\toprule
Approximation & CRPS $\downarrow$ & IS90 $\downarrow$ & Cover90 \\
\midrule
Centered ACE Gaussian & .0603 & .558 & .931 \\
Frozen ACE encoder with endpoint heads & .0458 & .393 & .825 \\
Adapted ACE encoder with endpoint heads & .0441 & .369 & .841 \\
Direct endpoint-moment regression & .0446 & .378 & .824 \\
\midrule
32-path centered-covariance Gaussian & .0600 & .540 & .954 \\
8-path endpoint Gaussian & .0416 & .348 & .841 \\
32-path endpoint Gaussian & .0391 & .302 & .903 \\
8-path empirical distribution & .0426 & .389 & .711 \\
32-path empirical distribution & .0388 & .297 & .853 \\
\bottomrule
\end{tabular*}
\end{table}

\paragraph{Distributional results and moment ablations.}
The amortized endpoint Gaussian improves dataset-level mean CRPS over the centered ACE Gaussian on all 12 datasets.
Its paired macro difference is $-0.0163$, with a 95\% dataset-bootstrap interval of $[-0.0208,-0.0118]$.
Paired differences use the unrounded scores.
Relative to the improvement from centered ACE to the 32-path endpoint Gaussian, it recovers 77\% of the CRPS gap, with interval $[70\%,83\%]$.
This is a recovery fraction in scoring performance, not a fraction of a probability distribution recovered.

Mean-only correction $\mathcal N(\widehat\mu_{n,H},\widehat S_{n,H})$ gives CRPS $0.0513$, and variance-only correction $\mathcal N(\theta_0,\widehat V_{n,H})$ gives $0.0572$, compared with $0.0441$ when both moments are corrected.
Both contributions therefore matter for this finite-horizon approximation.
The amortized endpoint Gaussian remains above the 32-path Gaussian's CRPS $0.0391$, and its nominal 90\% intervals cover 84.1\% of evaluation endpoints.

\begin{table*}[t]
\centering
\caption{
Per-dataset Gaussian distributional results at $n=200$ and $H=128$.
Each dataset contributes 32 fresh evaluation states, with 128 independent evaluation endpoints per state.
Centered denotes $\mathcal N(\theta_0,\widehat S_{n,H})$, Endpoint denotes the learned $\mathcal N(\widehat\mu_{n,H},\widehat V_{n,H})$, and MC32 uses moments from 32 independent reference paths.
CRPS and IS90 are lower-is-better scores, whereas Cover90 is compared with the nominal value $0.9$.
}
\label{tab:tabpfn-endpoint-datasets}
\scriptsize
\setlength{\tabcolsep}{2.5pt}
\renewcommand{\arraystretch}{0.95}
\resizebox{\textwidth}{!}{%
\begin{tabular}{@{}lccc@{\hspace{0.8em}}ccc@{\hspace{0.8em}}ccc@{}}
\toprule
& \multicolumn{3}{c}{CRPS} & \multicolumn{3}{c}{Cover90} & \multicolumn{3}{c}{IS90} \\
\cmidrule(lr){2-4}\cmidrule(lr){5-7}\cmidrule(lr){8-10}
Dataset & Centered & Endpoint & MC32 & Centered & Endpoint & MC32 & Centered & Endpoint & MC32 \\
\midrule
analcatdata\_dmft & 0.0404 & 0.0254 & 0.0200 & 0.997 & 0.929 & 0.895 & 0.445 & 0.214 & 0.167 \\
balance-scale & 0.0455 & 0.0379 & 0.0352 & 0.918 & 0.883 & 0.940 & 0.406 & 0.318 & 0.276 \\
blood-transfusion & 0.0727 & 0.0441 & 0.0344 & 0.980 & 0.904 & 0.881 & 0.657 & 0.338 & 0.263 \\
breast-w & 0.0436 & 0.0356 & 0.0286 & 0.782 & 0.737 & 0.919 & 0.426 & 0.389 & 0.243 \\
car & 0.0701 & 0.0439 & 0.0421 & 0.820 & 0.794 & 0.917 & 0.543 & 0.364 & 0.320 \\
cmc & 0.0732 & 0.0606 & 0.0561 & 0.990 & 0.803 & 0.900 & 0.682 & 0.471 & 0.410 \\
credit-approval & 0.0437 & 0.0392 & 0.0363 & 0.937 & 0.809 & 0.907 & 0.401 & 0.335 & 0.295 \\
credit-g & 0.0690 & 0.0570 & 0.0540 & 0.988 & 0.806 & 0.900 & 0.638 & 0.445 & 0.400 \\
diabetes & 0.0594 & 0.0409 & 0.0372 & 0.961 & 0.890 & 0.888 & 0.560 & 0.322 & 0.282 \\
pc3 & 0.0680 & 0.0472 & 0.0362 & 0.886 & 0.804 & 0.896 & 0.582 & 0.446 & 0.273 \\
pc4 & 0.0443 & 0.0313 & 0.0290 & 0.924 & 0.873 & 0.916 & 0.456 & 0.288 & 0.243 \\
tic-tac-toe & 0.0942 & 0.0658 & 0.0606 & 0.994 & 0.854 & 0.880 & 0.895 & 0.497 & 0.453 \\
\midrule
\textbf{Macro mean} & 0.0603 & 0.0441 & 0.0391 & 0.931 & 0.841 & 0.903 & 0.558 & 0.369 & 0.302 \\
\bottomrule
\end{tabular}%
}
\end{table*}

\begin{table}[!htbp]
\centering
\caption{
Secondary horizon results on the same 384 fresh states.
Entries are dataset-macro CRPS point estimates, and $H=128$ remains the primary horizon.
Comparisons are made within each horizon because the endpoint distributions change with $H$.
}
\label{tab:tabpfn-endpoint-horizons}
\small
\setlength{\tabcolsep}{6pt}
\renewcommand{\arraystretch}{0.97}
\begin{tabular*}{\linewidth}{@{\extracolsep{\fill}}lccc@{}}
\toprule
$H$ & Centered ACE & Amortized endpoint & 32-path endpoint \\
\midrule
8 & .0179 & .0177 & .0175 \\
16 & .0241 & .0234 & .0231 \\
32 & .0316 & .0297 & .0289 \\
64 & .0425 & .0369 & .0350 \\
128 & .0603 & .0441 & .0391 \\
\bottomrule
\end{tabular*}
\end{table}

Table~\ref{tab:tabpfn-endpoint-datasets} reports the per-dataset scores and coverage, and Table~\ref{tab:tabpfn-endpoint-horizons} reports the secondary horizons.
The Gaussian family is motivated by the finite-horizon analysis, but this experiment does not establish its CLT assumptions or terminal martingale-posterior recovery.
It evaluates a fast finite-horizon approximation under the selected continuation law.

\begingroup
\paragraph{Matched direct endpoint-moment regression.}
\label{app:tabpfn-endpoint}
The amortized endpoint model and the direct endpoint-moment regression baseline use the same current response probes and offline rollout trajectories, with matched trainable-parameter counts and hyperparameter-search grids.
The ACE model additionally uses its covariance prediction as an endpoint-variance anchor, trained with supervision from these same trajectories.
Across five training seeds at $H=128$, ACE obtains CRPS $0.04391$ versus $0.04472$ for direct regression, a paired difference of $-0.00081\;[-0.00190,-0.00013]$ (95\% CI), corresponding to approximately $1.8\%$ lower CRPS.
The learned models in \Cref{tab:tabpfn-endpoint-controls} use the primary optimization seed.
We also evaluate shorter horizons on new held-out states with prespecified paired comparisons (\Cref{tab:endpoint-direct-short-horizons}).
At $H=8$, ACE lowers CRPS by $8.2\%$ under limited rollout supervision.
This improvement is consistent across all five training seeds and remains significant after Holm correction for the prespecified comparisons.
At $H=32$, the improvement is smaller, and its paired 95\% confidence interval also excludes zero, as at $H=128$.

\begin{table}[!htbp]
\centering
\caption{Paired CRPS differences between the ACE endpoint model and direct endpoint-moment regression at shorter horizons, evaluated on new held-out states. Negative differences favor ACE.}
\label{tab:endpoint-direct-short-horizons}
\small
\renewcommand{\arraystretch}{1.05}
\begin{tabular}{lcc}
\toprule
Horizon & $\Delta$CRPS (ACE $-$ direct) [95\% CI] & $p$ \\
\midrule
$H=8$ & $-0.00175\;[-0.00247,-0.00112]$ & $0.0004$ \\
$H=32$ & $-0.00071\;[-0.00150,-0.00012]$ & $0.037$ \\
\bottomrule
\end{tabular}
\end{table}

\paragraph{Endpoint moment diagnostics and learned Gaussian calibration.}
To determine why the amortized endpoint Gaussian covers $84.1\%$ of evaluation endpoints at nominal 90\% coverage, we substitute independent reference moments separately and jointly (\Cref{tab:endpoint-diagnosis}).

\begin{table}[!htbp]
\centering
\caption{Nominal 90\% coverage on the endpoint-moment diagnostic panel when learned mean and variance are replaced by independent reference moments. The reference substitutions are diagnostic and do not alter the learned predictor.}
\label{tab:endpoint-diagnosis}
\small
\begin{tabular}{lc}
\toprule
Gaussian mean / variance & Cover90 \\
\midrule
Learned / learned & 0.841 \\
Reference / learned & 0.852 \\
Learned / reference & 0.850 \\
Reference / reference & 0.903 \\
\bottomrule
\end{tabular}
\end{table}

Both learned moments contribute to the observed undercoverage.
With reference moments, the Gaussian intervals cover $90.3\%$ and $94.1\%$ of independent evaluation endpoints at nominal 90\% and 95\% levels.
These rates are comparable to the finite-sample Gaussian benchmarks of $88.5\%$ and $93.7\%$ with 32 paths for moment estimation and 128 for evaluation, which supports the finite-horizon interval adequacy of a moment-matched Gaussian.
Across the evaluated horizons up to $H=128$, the ratio of the realized centered second moment to the accumulated covariance $S_{n,H}$ ranges from $0.963$ to $1.032$, consistent with the finite-horizon identity in \Cref{prop:app-residual-covariance}.
The reference-moment result is complemented by an evaluation that calibrates the \emph{learned} amortized endpoint Gaussian directly.
We select a single standard-deviation multiplier $c=1.25$ on 288 separate validation initial states, leaving the predicted mean unchanged, and fix that scale before evaluating 480 new held-out initial states over 12 datasets ($H=128$, 40 states per dataset).

\begin{table}[!htbp]
\centering
\caption{Post-hoc calibration of the amortized endpoint Gaussian on 480 held-out initial states. Differences are calibrated minus uncalibrated, with 95\% confidence intervals.}
\label{tab:endpoint-calibration}
\small
\setlength{\tabcolsep}{4pt}
\begin{tabular}{lccc}
\toprule
Metric & $c=1$ & $c=1.25$ & Change [95\% CI] \\
\midrule
Cover90 & $0.837\;[0.823,0.850]$ & $0.893\;[0.882,0.903]$ & $+0.0561\;[+0.050,+0.063]$ \\
CRPS $\downarrow$ & $0.044404$ & $0.044506$ & $+0.00010\;[-0.00006,+0.00027]$ \\
IS90 $\downarrow$ & $0.38505$ & $0.38041$ & $-0.0046\;[-0.0108,+0.0014]$ \\
\bottomrule
\end{tabular}
\end{table}

The calibrated predictor achieves approximately nominal aggregate coverage with no statistically significant change in CRPS or IS90 on these held-out states (\Cref{tab:endpoint-calibration}).
The calibration scale is chosen independently of the evaluation states and does not require new future sequential rollouts at inference.
The uncalibrated coverages $0.841$ and $0.837$ refer to distinct evaluation panels.

\paragraph{Matched-quality endpoint rollouts.}
We compare this calibrated amortized endpoint Gaussian with explicit predictive-resampling distributions constructed using different numbers of rollout paths on the same new 480-state test panel.
Each rollout distribution is a Gaussian with the sample mean and variance of its path endpoints, and its 90\% interval uses Student-$t$ quantiles.

\begin{table}[!htbp]
\centering
\caption{Quality--cost comparison of calibrated amortized endpoint uncertainty and explicit predictive-resampling rollouts at $H=128$, evaluated on 480 new held-out states.}
\label{tab:endpoint-rollout-budget}
\small
\setlength{\tabcolsep}{7pt}
\begin{tabular}{lccc}
\toprule
Method & CRPS $\downarrow$ & Cover90 & IS90 $\downarrow$ \\
\midrule
Calibrated amortized endpoint & 0.0445 & 0.893 & 0.380 \\
Explicit rollout, 2 paths & 0.0518 & 0.880 & 0.954 \\
Explicit rollout, 4 paths & 0.0444 & 0.887 & 0.429 \\
Explicit rollout, 6 paths & 0.0421 & 0.896 & 0.371 \\
Explicit rollout, 8 paths & 0.0411 & 0.900 & 0.348 \\
\bottomrule
\end{tabular}
\end{table}

Interpolation over explicit rollout budgets gives CRPS-equivalent performance at approximately $4.0\;[3.5,4.7]$ paths and IS90-equivalent performance at approximately $5.5\;[4.9,6.2]$ paths.
A separate test panel gives analogous equivalences of 4.3 and 6.5 paths.
In the measured implementation, this matched-quality comparison yields approximately $300$--$500$ times lower inference cost for the amortized predictor.
More extensive explicit rollouts can improve CRPS and interval scores when additional computation is available.
\endgroup

\FloatBarrier
\subsection{Computational Cost}
\label{app:tabpfn-computation}

\paragraph{Forecaster evaluations.}
Let $M$ be the number of covariates probed at a context, $K$ the number of labels, and $P$ the number of repaired rollout paths of length $H$.
Candidate responses require at most $MK$ augmented readouts, in addition to current predictions and the finite-dimensional repair.
Once computed, candidate moments or reweighting require no additional forecaster calls.
For fixed-query experiments, one augmented readout is one frozen TabPFN evaluation at the fixed query after appending a candidate pair.

A current probe-and-repair computation therefore uses $O(MK)$ augmented evaluations.
Explicit estimation of $S_{n,H}$ uses $O(PHMK)$, whereas ACE inference uses $O(MK)$ plus the amortizer.
The same rollouts also provide endpoint samples.
For $N$ training states, offline supervision requires $O(NPHMK)$ evaluations, with shorter-horizon labels reusable from path prefixes.
\Cref{tab:tabpfn-computation} summarizes these counts, which exclude independent evaluation paths.

\begin{table}[!htbp]
\centering
\caption{
Forecaster-evaluation counts for one initial state.
$M$ counts probed covariates, $K$ labels, $P$ paths, and $H$ imputation steps.
Counts exclude amortizer training, candidate selection, and numerical moment solves.
Parallel probing reduces latency but not the number of evaluations.
}
\label{tab:tabpfn-computation}
\small
\setlength{\tabcolsep}{4pt}
\renewcommand{\arraystretch}{0.98}
\begin{tabular*}{\linewidth}{@{\extracolsep{\fill}}lcc@{}}
\toprule
Operation & Augmented evaluations & Future sequential depth \\
\midrule
Current probing and repair & $O(MK)$ & 0 \\
ACE or endpoint-moment inference & $O(MK)$ & 0 \\
$P$ repaired paths to horizon $H$ & $O(PHMK)$ & $H$ \\
\bottomrule
\end{tabular*}
\end{table}

\begin{samepage}
\paragraph{Context growth and repair overhead.}
Let $C_{\mathrm F}(m)$ bound an augmented readout at context size $m$, $C_{\mathrm R,t}$ the remaining per-state cost of current predictions, candidate selection, and repair at depth $t$, and $C_{\mathrm{ACE}}$ the amortizer cost.
With bounded $M$ and $K$,
\[
C_{\mathrm{rollout}}
=
O\!\left(P\sum_{t=0}^{H-1}\{MK\,C_{\mathrm F}(n+t+1)+C_{\mathrm R,t}\}\right),\]
\[
C_{\mathrm{inference}}
=
O\!\left(MK\,C_{\mathrm F}(n+1)+C_{\mathrm R,0}+C_{\mathrm{ACE}}\right).
\]
\end{samepage}
These expressions retain context-growth cost rather than treating all forecaster calls as equal.
If the candidate law has $J$ atoms and $p$ is the identifiable moment dimension, each dense Newton iteration costs $O(Jp^2+p^3)$.
This is a per-iteration solver cost, not an iteration-count guarantee.
For a scalar mean-covariance target, $p\le2$, while covariate-subset selection and covariance projection are included in $C_{\mathrm R,t}$.
Sharing the initial response table across paths reduces common first-step work but does not change the $O(PHMK)$ scaling for $H\ge2$.

\paragraph{Measured inference cost.}
In the NVIDIA A100 setting, the endpoint approximation takes $0.74$ seconds per evaluation instance, including current probing and repair.
The 8-path and 32-path references take approximately $500$ and $1{,}693$ seconds at $n=200,H=128$.
These are implementation-specific inference measurements, not hardware-independent speedups or equal-accuracy comparisons.
Rollout supervision and training are offline and excluded from the $0.74$ seconds.
ACE avoids future sequential rollouts at inference, but not current probing or offline rollout supervision.

\begingroup
\paragraph{Amortization break-even and scope of cost comparisons.}
The measured cost--quality advantage of \Cref{tab:endpoint-rollout-budget} concerns repeated inference queries under the same frozen forecaster, rather than a zero-cost amortizer.
Accounting for offline training and inference, the estimated training-cost break-even versus a four-path explicit rollout is approximately $4{,}000$ evaluation queries, ranging from $1{,}402$ to $6{,}540$ across the evaluated cost assumptions.
Relative to 32-path rollouts, the estimated break-even is approximately $185$--$860$ queries.
The calibrated amortized predictor need not outperform larger rollout ensembles in predictive quality, and its unseen-dataset transfer is not established by these within-dataset test panels.
On an additional leave-one-dataset-out evaluation, CRPS values are approximately $0.046$--$0.048$. A probe-only predictor without learned amortization has CRPS $0.0604$ on the corresponding quality analysis.
These results separate the value of repeated cheap inference from the offline supervision and generalization conditions needed to train the amortizer.
\endgroup

\clearpage
\section{LLM Experimental Details and Additional Results}
\label{app:llm}
\label{app:llm-experiments}
\suppressfloats[t]

We provide the protocols, additional results, and computational costs for repaired-law uncertainty and native-law directional prediction.
These experiments use the same local response interface but have distinct prediction targets.

\subsection{Models, Benchmarks, and Continuation Protocol}
\label{app:llm-setup}

\paragraph{Models and benchmarks.}
Following the model setting of \citet{kim2026from}, we use frozen Llama-3.1-8B-Instruct~\citep{grattafiori2024llama} and OLMo-3-7B-Instruct~\citep{olmo2025olmo}.
The benchmarks are CommonsenseQA~\citep[CSQA;][]{talmor2019commonsenseqa}, AI2-ARC-Challenge~\citep[ARC-C;][]{clark2018think}, and MMLU-Pro~\citep{wang2024mmlu}.
The forecaster weights are fixed during probing, continuation, and amortizer training.

\paragraph{Reasoning blocks and the readout.}
A continuation step appends one sampled reasoning block to the current prefix $D_t$.
Following work on intermediate answers from partial reasoning traces~\citep{yang2025dynamic,wang2026entropy}, a separate answer branch supplies the stop-now distribution $\pi_t$ by normalizing the answer-option logits.
The answer branch measures the readout and is not appended to the continuation.
At the initial prefix, we fix $a^\star=\arg\max_a\pi_0(a)$ and track $\theta_t=\pi_t(a^\star)$, even if another option becomes most probable later.

\paragraph{Candidate law and repair.}
At each active step, where the path has not yet produced its final answer, we draw a pool of 16 reasoning blocks from the native continuation law and evaluate the readout after each candidate augmentation.
The base candidate law $q_t$ is the empirical law on this pool.
The selected law $Q_t$ reweights the candidate probabilities to enforce scalar mean repair when exact mean repair is feasible.
Otherwise, the selected process retains its base-pool fallback, and the achieved residual drift is included in the uncertainty calculation.
For the empirical pool, this fallback is uniform over sampled candidate entries.
This fallback is not an exact or KL-regularized repair.
New pools are drawn along the continuation, and the responses and selected law are recomputed at each prefix.
All local moments condition on the realized candidate pool as in Appendix~\ref{app:randomized-candidates}.

\paragraph{Two continuation targets.}
Repaired continuations generate the scalar centered-variation target $S_H$.
Separate native continuations generate the full future mean $\mu_H^P=\E_P[\pi_H\mid D_0]$ used for directional prediction.
In particular, $\mu_H^P$ and $S_H$ are not the mean and variance of a common distribution.
Independent continuation streams are used for Monte Carlo references and evaluation, and learned predictors receive only current-prefix information and current candidate responses at inference.

\subsection{Finite-Horizon Reasoning Uncertainty}
\label{app:llm-uncertainty}
\label{app:llm-ace}

\paragraph{Centered variation and evaluation.}
We set $n=0$ and index the initial prefix by $t=0$, so the step weight is $(t+1)^{-1}$ and the exact block response is $\psi_t(z)=(t+1)\{\Theta(D_t\oplus z)-\theta_t\}$.
Here $t$ counts reasoning blocks, not observations as in the asymptotic theory.
Let $b_t=\E_{Q_t}[\psi_t]$ and $\Gamma_t=\Cov_{Q_t}(\psi_t)$ be the achieved moments, including at fallback steps.
The accumulated residual drift and centered fluctuation are
\[
A_H=\sum_{t=0}^{H-1}\frac{b_t}{t+1},
\qquad
M_H=\theta_H-\theta_0-A_H,
\qquad
S_H=\E_Q\!\left[\sum_{t=0}^{H-1}\frac{\Gamma_t}{(t+1)^2}\,\middle|\,D_0\right].
\]
Here the expectation also averages over candidate-pool draws in the selected continuation process.
Conditional orthogonality gives $\E_Q[M_H^2\mid D_0]=S_H$.
The endpoint variance can additionally contain residual-drift and cross-covariance terms, as detailed in \Cref{prop:app-residual-covariance}.
We score forecasts using $(\widehat S_H-M_H^2)^2$, averaged over independent evaluation continuations.
The target is the centered second moment, not the uncentered displacement $(\theta_H-\theta_0)^2$.

\paragraph{Local and amortized estimators.}
The local baseline uses the current candidate covariance with the horizon factor $r_H^2=\sum_{h=1}^H h^{-2}$, with its scale calibrated on development data.
ACE learns the finite-horizon correction from the current prediction and the same 16-block response information, using rollout-derived $S_H$ targets.
The comparison therefore holds the current probing budget fixed.
Table~\ref{tab:llm-app-uncertainty} gives the scores used in the main comparison.
ACE improves over the local estimator in both model families, indicating that the candidate responses are useful beyond their current covariance alone.

\begin{table}[!htbp]
\centering
\caption{
Finite-horizon uncertainty prediction using one pool of 16 candidate reasoning blocks.
Scores are squared second-moment errors against independent centered fluctuations, with lower values indicating better forecasts.
The $H=4$ ACE prediction transfers the $H=2$ predictor using the horizon rescaling described below.
}
\label{tab:llm-app-uncertainty}
\small
\setlength{\tabcolsep}{9pt}
\renewcommand{\arraystretch}{0.96}
\begin{tabular}{llcc}
\toprule
Model & $H$ & Calibrated local & ACE \\
\midrule
Llama-3.1-8B & 2 & 0.01383 & \textbf{0.01334} \\
             & 4 & 0.01699 & \textbf{0.01630} \\
\midrule
OLMo-3-7B    & 2 & 0.01688 & \textbf{0.01638} \\
             & 4 & 0.01736 & \textbf{0.01659} \\
\bottomrule
\end{tabular}
\end{table}

\paragraph{Transfer to a longer horizon.}
The transferred prediction uses $\widehat S_4=(r_4^2/r_2^2)\widehat S_2$, where
\[
\frac{r_4^2}{r_2^2}
=
\frac{1+1/4+1/9+1/16}{1+1/4}
=
\frac{41}{36}.
\]
This reuses the learned correction without fitting a new $H=4$ head.
It is an empirical transfer rule, not an assumption that every state's true future covariance scales by this factor.
A separate held-out precision evaluation uses 1,656 initial states for Llama and 120 for OLMo.
Table~\ref{tab:llm-app-horizon} gives its paired one-pool and two-pool comparisons, separately from the absolute-score panel in Table~\ref{tab:llm-app-uncertainty}.

\begin{table}[!htbp]
\centering
\caption{
Additional $H=4$ precision evaluation.
Entries are the ACE score minus the calibrated-local score, followed by the reported 95\% confidence interval.
Each pool contains 16 candidate blocks, and each comparison uses the same pool budget for both estimators.
The evaluation contains 1,656 Llama states and 120 OLMo states.
}
\label{tab:llm-app-horizon}
\small
\setlength{\tabcolsep}{6pt}
\renewcommand{\arraystretch}{1.02}
\begin{tabular}{lcc}
\toprule
Model & One pool & Two pools \\
\midrule
Llama-3.1-8B & $-7.06\times10^{-4}$ & $-2.99\times10^{-4}$ \\
95\% CI & $[-8.32,-5.78]\times10^{-4}$ & $[-4.25,-1.77]\times10^{-4}$ \\
\addlinespace[2pt]
OLMo-3-7B & $-5.85\times10^{-4}$ & $-7.3\times10^{-4}$ \\
95\% CI & $[-8.21,-3.52]\times10^{-4}$ & $[-12.5,-2.5]\times10^{-4}$ \\
\bottomrule
\end{tabular}
\end{table}

\paragraph{Moment-identity diagnostics.}
The independent-completion diagnostics give ratios of realized centered second moment to Monte Carlo spread of $0.97/1.00$ for Llama/OLMo at $H=2$ and $1.02/0.94$ at $H=4$.
The reported contributions of steps 3 and 4 to the longer-horizon spread are $16\%/20\%$.
These diagnostics concern the centered-variation identity and nontrivial variation beyond the first two blocks.
They do not by themselves establish a Gaussian endpoint law or the assumptions of the terminal martingale CLT.

\begingroup
\paragraph{Native versus repaired continuation quality.}
We also compare native and repaired continuation laws using the same initial reasoning prefixes, answer branches, and evaluation horizons $H\in\{2,4\}$.
The evaluation uses 2,638 and 1,837 initial prefixes for Llama at $H=2$ and $H=4$, and 1,957 and 881 for OLMo.
For the repaired process, the original $M=16$ candidate pool is used at each active step, and exact mean repair is applied when feasible. Otherwise, the selected law is the uniform base-pool fallback of Appendix~\ref{app:llm-setup}.
In \Cref{tab:llm-repair-quality}, the fallback-path frequency denotes the proportion of paths encountering at least one fallback, not the fraction of active steps requiring fallback.
Exact at final step is the fraction of paths whose last active step admits exact repair.
The squared-drift reduction is computed relative to native continuation using per-prefix conditional mean readout shifts.

\begin{table}[!htbp]
\centering
\caption{Native versus fixed-$M=16$ repaired LLM continuations. The accuracy difference is repaired minus native in percentage points, and bracketed values are 95\% confidence intervals.}
\label{tab:llm-repair-quality}
\small
\setlength{\tabcolsep}{4pt}
\begin{tabular}{llcccc}
\toprule
Model & $H$ & Exact at final step & Paths with fallback & Squared drift reduction & $\Delta$Acc. (pp) [95\% CI] \\
\midrule
Llama & 2 & $49\%$ & $56\%$ & $50\%$ & $-0.3\;[-1.5,+0.9]$ \\
 & 4 & $46\%$ & $69\%$ & $44\%$ & $-0.6\;[-1.8,+0.5]$ \\
OLMo & 2 & $52\%$ & $60\%$ & $33\%$ & $-0.5\;[-1.6,+0.5]$ \\
 & 4 & $37\%$ & $71\%$ & $25\%$ & $-0.8\;[-1.6,+0.1]$ \\
\bottomrule
\end{tabular}
\end{table}

For each method, we average answer-option probabilities over independent continuations before computing true-answer NLL and ECE.
All methods use the same initial reasoning prefixes and number of evaluation paths, without matching generated-token cost.

\begin{table*}[!htbp]
\centering
\caption{Probabilistic answer quality under native and fixed-$M=16$ repaired LLM continuations. Current uses the answer distribution at the initial prefix. Each difference is repaired minus native, computed from unrounded values, with paired 95\% confidence intervals. Lower NLL/ECE is better.}
\label{tab:llm-nll-ece}
\small
\setlength{\tabcolsep}{3pt}
\begin{tabular*}{\linewidth}{@{\extracolsep{\fill}}llcccccccc@{}}
\toprule
& & \multicolumn{4}{c}{NLL} & \multicolumn{4}{c}{ECE} \\
\cmidrule(lr){3-6}\cmidrule(lr){7-10}
Model & $H$ & Current & Native & Repaired & $\Delta$ [95\% CI] & Current & Native & Repaired & $\Delta$ [95\% CI] \\
\midrule
Llama & 2 & 1.17 & 1.05 & 0.91 & $-0.13\;[-0.16,-0.10]$ & 0.150 & 0.108 & 0.075 & $-0.033\;[-0.040,-0.022]$ \\
 & 4 & 1.14 & 1.09 & 0.95 & $-0.14\;[-0.20,-0.09]$ & 0.144 & 0.093 & 0.062 & $-0.031\;[-0.046,-0.022]$ \\
OLMo & 2 & 2.04 & 1.20 & 1.03 & $-0.18\;[-0.23,-0.13]$ & 0.245 & 0.128 & 0.085 & $-0.042\;[-0.053,-0.030]$ \\
 & 4 & 2.07 & 1.39 & 1.14 & $-0.26\;[-0.40,-0.12]$ & 0.259 & 0.115 & 0.085 & $-0.030\;[-0.053,-0.020]$ \\
\bottomrule
\end{tabular*}
\end{table*}

The repaired continuations improve NLL and ECE on both model families and horizons in this evaluated fixed-path-budget comparison, with all displayed paired confidence intervals excluding zero.
Final-answer accuracy differences are not statistically significant.
For initially correct top answers, the observed correct-to-incorrect transition rates at $H=2$ decrease from $13.8\%$ to $10.9\%$ for Llama and from $15.8\%$ to $11.7\%$ for OLMo under repair.
Incorrect-to-correct transitions also decrease, reflecting fewer answer changes in both directions rather than a general guarantee of better final-answer accuracy.
\endgroup

\FloatBarrier
\subsection{Directional Prediction of Native Future Answers}
\label{app:llm-direction}
\label{app:llm-future-mean}

\paragraph{Prediction target and controls.}
For each candidate block $z_j$, the signed-response predictor retains the full vector change $\pi_0^{+z_j}-\pi_0$ rather than only the change in the fixed option $a^\star$.
It predicts $\mu_H^P=\E_P[\pi_H\mid D_0]$ at $H=2$, the native future mean of the stop-now answer distribution.
The native Monte Carlo reference averages endpoint answer probabilities over eight continuations, not sampled answer indicators.
This experiment does not change the native continuation law or reinterpret its future mean as a repaired-law quantity.

We compare with temperature scaling~\citep{guo2017calibration,xie2024calibrating} using two distinct controls.
The adaptive-temperature predictor shares the signed predictor's inputs and trunk but can only rescale the current logits by a positive scalar.
The gold-fit temperature is a global scalar fitted to gold-label negative log likelihood on development data.
Both preserve the current option ranking, whereas the signed-response predictor permits option-specific corrections.
Future-distribution fidelity is compared with adaptive temperature, and accuracy and negative log likelihood (NLL) are compared with gold-fit temperature.

\paragraph{Metrics and benchmark results.}
For a predicted answer distribution $\widehat\pi_H$ and an independent Monte Carlo estimate $\overline\pi_H^P$ of the native future mean, soft cross-entropy is
\[
\mathrm{Soft\text{-}CE}(\overline\pi_H^P,\widehat\pi_H)
=
-\sum_a\overline\pi_H^P(a)\log\widehat\pi_H(a).
\]
Accuracy instead compares the predicted top option with the gold answer, and NLL is the negative log probability assigned to the gold answer.
Thus fidelity to future reasoning and correctness are evaluated against different targets.
Table~\ref{tab:llm-app-direction} reports the differences separately for each benchmark.

\begin{table}[!htbp]
\centering
\caption{
Directional prediction of the native future answer distribution from 16 current candidate blocks.
Each entry is signed-response prediction minus its comparator.
Soft-CE uses adaptive temperature as the comparator, whereas accuracy and NLL use gold-fit temperature.
Negative Soft-CE/NLL and positive accuracy differences favor signed responses.
Accuracy differences are in percentage points.
}
\label{tab:llm-app-direction}
\small
\setlength{\tabcolsep}{5pt}
\renewcommand{\arraystretch}{1.0}
\begin{tabular}{lccc@{\hspace{10pt}}ccc}
\toprule
& \multicolumn{3}{c}{Llama-3.1-8B} & \multicolumn{3}{c}{OLMo-3-7B} \\
\cmidrule(lr){2-4}\cmidrule(lr){5-7}
Benchmark & $\Delta$Soft-CE & $\Delta$Acc. & $\Delta$NLL
& $\Delta$Soft-CE & $\Delta$Acc. & $\Delta$NLL \\
\midrule
CSQA & $-0.052$ & $+1.4$ & $-0.074$ & $-0.103$ & $+1.6$ & $-0.076$ \\
ARC-C & $-0.038$ & $+3.4$ & $-0.077$ & $-0.093$ & $+7.9$ & $-0.096$ \\
MMLU-Pro & $-0.131$ & $+4.5$ & $-0.110$ & $-0.163$ & $+3.5$ & $-0.099$ \\
\bottomrule
\end{tabular}
\end{table}

Signed responses improve future-mean fidelity on each benchmark in both families.
The accuracy improvements cannot come from positive temperature rescaling of the same logits, which preserves their ranking.

\begingroup
\subsection{Extended Horizons, Adaptive Candidate Support, and Residual Drift}
\label{app:llm-evaluations}

\paragraph{Longer-horizon comparison with native continuation.}
Using the same reasoning tasks and scalar readout, we extend the native-versus-repaired evaluation to a maximum horizon of $H=8$.
Under the original fixed $M=16$ rule, the squared conditional mean drift is reduced by $54\%$ for Llama and $24\%$ for OLMo, without statistically significant final-answer accuracy changes (\Cref{tab:llm-h8-native}).

\begin{table}[!htbp]
\centering
\caption{Fixed-$M=16$ repair relative to native continuation at $H=8$. The share of $S_8$ from steps 5--8 quantifies additional centered variation at the longer horizon. Accuracy differences are repaired minus native in percentage points.}
\label{tab:llm-h8-native}
\small
\setlength{\tabcolsep}{5pt}
\begin{tabular}{lccc}
\toprule
Model & Squared drift reduction & Share of $S_8$ from steps 5--8 & $\Delta$Acc. (pp) [95\% CI] \\
\midrule
Llama & $54\%$ & $7.4\%$ & $+0.3\;[-2.9,+3.5]$ \\
OLMo & $24\%$ & $15.2\%$ & $-2.2\;[-5.2,+0.7]$ \\
\bottomrule
\end{tabular}
\end{table}

The $H=2$ ACE predictor transfers to $H=8$ through $\widehat S_8=(r_8^2/r_2^2)\widehat S_2$, the reasoning-horizon rescaling in Appendix~\ref{app:llm-uncertainty}, without retraining.
On independent repaired continuations, ACE outperforms the calibrated local covariance for one-pool Llama, with squared-error difference $-3.8\times10^{-4}$ (95\% CI $[-7.1,-0.6]\times10^{-4}$), and also gives significant gains in the evaluated OLMo comparisons.

\paragraph{Failure mechanism and adaptive expansion.}
All observed fallback steps in the evaluated LLM continuations arise from one-sided candidate influences: the realized candidate pool does not bracket a zero conditional mean increment.
For the original $M=16$ rule, fallback affects approximately $31$--$40\%$ of active steps for Llama and $35$--$45\%$ for OLMo over the evaluated horizons $H=2$--$8$.

At fixed reasoning prefixes, larger candidate pools make exact mean repair feasible more often.
Increasing the pool from 8 to 96 candidate blocks raises the feasibility rate at the initial prefixes from $78\%$ to $98\%$ for Llama and from $65\%$ to $91\%$ for OLMo.
After two reasoning blocks, the corresponding rates rise from $26\%$ to $49\%$ and from $27\%$ to $46\%$.

To examine the effect of additional candidate resources along complete paths, we start with 16 candidates and expand to 32 and then 64 only while exact mean repair remains infeasible.
Expansion stops at the first feasible candidate pool. If the expanded pool remains one-sided, we retain the original base-pool fallback.
The forecaster and repair objective remain unchanged.

\begin{table}[!htbp]
\centering
\caption{Fixed $M=16$ versus adaptive $16\to32\to64$ candidate expansion on LLM continuations ($H=8$). Fallback-step rates average, over initial reasoning prefixes, the fraction of active steps requiring fallback. Squared drift reduction is relative to native continuation. Residual drift ratios and accuracy differences compare adaptive against fixed $M=16$.}
\label{tab:llm-adaptive}
\footnotesize
\setlength{\tabcolsep}{4pt}
\begin{tabular}{p{0.54\linewidth}cc}
\toprule
Metric & Llama & OLMo \\
\midrule
Fallback-step rate (fixed $\to$ adaptive) & $0.400\to0.311$ & $0.448\to0.344$ \\
Fallback steps/path & $1.18\to0.90$ & $1.63\to1.21$ \\
Squared drift reduction (vs. native) & $54\%\to75\%$ & $24\%\to40\%$ \\
Squared mean-drift ratio [95\% CI] & $0.548\;[0.448,0.672]$ & $0.782\;[0.702,0.853]$ \\
Feasibility recovered with 32 candidates & $14.9\%$ & $16.1\%$ \\
Additional recovery with 64 candidates & $11.0\%$ & $12.3\%$ \\
Generated candidates/path & $49.7\to102.2$ & $63.6\to136.0$ \\
Selected candidates/active step & $19.0$ & $19.6$ \\
Accuracy $\Delta$ (pp) [95\% CI] & $-0.8\;[-2.1,+0.5]$ & $-0.8\;[-2.5,+0.8]$ \\
\bottomrule
\end{tabular}
\end{table}

In \Cref{tab:llm-adaptive}, recovery at 32 is calculated among the previously infeasible $M=16$ steps, and the additional 64-candidate recovery is conditional on remaining infeasible with 32.
Adaptive expansion reduces fallback-step rates by 8.9 and 10.4 percentage points and squared mean drift by approximately $45\%$ and $22\%$ relative to fixed $M=16$, for Llama and OLMo, respectively.
Both 95\% confidence intervals for the squared mean-drift ratio exclude one.
Adaptive expansion generates approximately $2.06$ and $2.14$ times as many candidates per path as fixed $M=16$, respectively.
The accuracy differences are not statistically significant.

\paragraph{Distributional diagnostics under residual drift.}
To test whether the improvements extend beyond a squared \emph{mean} shift, we evaluate the pathwise accumulated conditional drift $A_H$ from \Cref{cor:drift-wasserstein} at $H=8$ using 240 initial reasoning prefixes per model.
The conditional mean increment $\delta_t=b_t/(t+1)$ is recorded at each active step, and $A_H=\sum_{t<H}\delta_t$.
This pathwise second moment differs from $\{\E[A_H\mid D_0]\}^2$ because it retains variation in accumulated drift across paths.

\begin{table}[!htbp]
\centering
\caption{Residual-drift diagnostics for fixed $M=16$ and adaptive expansion at $H=8$, based on 240 initial reasoning prefixes per model. Drift moments and Wasserstein distances are estimated within each prefix, while $\rho_H$ is computed from the aggregated drift and centered-variation moments. The $W_1$ and $W_2$ bounds are those of \Cref{prop:drift-wasserstein}.}
\label{tab:llm-drift-distribution}
\footnotesize
\setlength{\tabcolsep}{4pt}
\begin{tabular}{p{0.40\linewidth}cc}
\toprule
Metric & Llama fixed $\to$ adaptive & OLMo fixed $\to$ adaptive \\
\midrule
$\E[A_H^2]$ & $0.0772\to0.0548$ & $0.1816\to0.1473$ \\
$\sqrt{\E[A_H^2]}$ ($W_2$ bound) & $0.278\to0.234$ & $0.426\to0.384$ \\
$\E|A_H|$ ($W_1$ bound) & $0.122\to0.088$ & $0.233\to0.187$ \\
$\sqrt{S_H}$ & $0.245\to0.254$ & $0.260\to0.250$ \\
$\rho_H=\sqrt{\E[A_H^2]/S_H}$ & $1.13\to0.92$ & $1.64\to1.54$ \\
Empirical $W_2$ & $0.162\to0.134$ & $0.280\to0.239$ \\
\bottomrule
\end{tabular}
\end{table}

Adaptive expansion reduces $\E[A_H^2]$ by $29\%$ for Llama and $19\%$ for OLMo, with adaptive-to-fixed ratios $0.71\;\allowbreak[0.65,0.78]$ and $0.81\;[0.76,0.86]$.
The paired differences (adaptive minus fixed) are $-0.0224\;[-0.0303,-0.0150]$ and $-0.0342\;[-0.0458,-0.0242]$, respectively.
The empirical $W_2$ distances to the drift-compensated law decrease alongside the residual-drift bounds (\Cref{tab:llm-drift-distribution}).
The centered-martingale moment ratio $\E[M_H^2]/S_H$ is approximately $0.99$ for Llama under both methods and $0.96/0.98$ for OLMo under fixed/adaptive expansion, respectively, consistent with the centered-variance identity in \Cref{prop:app-residual-covariance}.
\endgroup

\FloatBarrier
\subsection{Computational Cost}
\label{app:llm-computation}
\label{app:llm-cost}

\paragraph{Work per prediction.}
Let $M$ be the number of candidate blocks, $H$ the horizon, and $R$ the number of reference paths.
Current inference generates $M$ blocks and evaluates their $M$ augmented stop-now readouts, in addition to the initial readout.
The uncertainty predictor adds one repair solve and an amortizer evaluation.
The signed-response predictor uses the same response table without future repaired paths.
For block length bounded by $B$, generation uses $O(MB)$ autoregressive decoding steps.
Computing scalar local moments or the full response table requires $O(M)$ or $O(MK)$ arithmetic operations beyond the forecaster calls, where $K$ is the number of answer options.

A repaired reference rebuilds the candidate pool at every visited prefix, requiring up to $O(RHM)$ block generations and readouts and $O(RH)$ repair solves.
A native reference instead requires $O(RH)$ block generations and $O(R)$ endpoint readouts.
For $N$ training states, repaired-law supervision requires $O(NRHM)$ candidate generations and readouts, plus amortizer training.
These counts distinguish the costs of the two reference laws and the offline cost retained by amortization.

\paragraph{Context length and latency.}
Each forecaster call depends on prefix length and generated tokens, so the preceding orders are work counts rather than context-independent FLOPs or wall-clock time.
Candidates at a common prefix can run in parallel, but each reference path has up to $H$ sequentially dependent steps.
Early termination can reduce the realized work.
Table~\ref{tab:llm-app-cost} reports the measured latency on an NVIDIA A100 GPU.

\begin{table}[!htbp]
\centering
\caption{
Measured inference latency in the matched A100 setting.
The comparison is between the shared current probe and eight native two-block rollouts, not the repaired reference that rebuilds candidate pools at each step.
}
\label{tab:llm-app-cost}
\small
\setlength{\tabcolsep}{8pt}
\renewcommand{\arraystretch}{1.0}
\begin{tabular}{lcc}
\toprule
Computation & Llama-3.1-8B & OLMo-3-7B \\
\midrule
Current 16-block probe & 8.96 s & 9.04 s \\
Eight native two-block rollouts & 16.47 s & 17.15 s \\
\bottomrule
\end{tabular}
\end{table}

Both configurations generate 16 blocks, but their sequential structure and answer-readout work differ.
Lower latency does not by itself imply equivalent prediction quality.
The local probe instead supplies estimates of future centered variation or native answer movement without the corresponding future sequential rollouts at each new evaluation instance.
\FloatBarrier

\begingroup
\paragraph{Adaptive candidate resources versus answer-prediction cost.}
The matched-path native-versus-repaired NLL/ECE comparisons of \Cref{tab:llm-nll-ece} and the adaptive drift comparisons of \Cref{tab:llm-adaptive} address different questions and cost budgets.
In particular, adaptive candidate expansion is an optional mechanism to reduce residual drift. It increases candidate generation and augmented-context readout costs rather than accelerating native answer generation.
ACE avoids \emph{future sequential repaired rollouts} when estimating centered variation from a current candidate pool, but still requires generating and reading out that pool, as well as offline amortizer training.
\endgroup

\end{document}